\documentclass[11pt]{article}


\usepackage{microtype,graphicx,booktabs,tabularx,longtable}
\usepackage{hyperref}
\usepackage[letterpaper,left=1in,right=1in,top=0.96in,bottom=0.95in,headheight=23pt,headsep=14pt,footskip=33pt]{geometry}
\usepackage{times}
\usepackage[scaled=0.95]{helvet}
\usepackage{xcolor,natbib,url,caption,fancyhdr}
\definecolor{ink}{HTML}{192E3B}
\definecolor{sea}{HTML}{17695F}
\definecolor{slate}{HTML}{486371}
\definecolor{mist}{HTML}{C7D3D8}
\hypersetup{bookmarksdepth=2,pdftitle={AgentEDA-Bench: Evaluating the Professional Knowledge and Reasoning of AI Agents in Chip Design},
  pdfauthor={Hejia Geng, Yimin Gu, Congxing Cai, Roger Luo},
  pdfborder=0 0 0,colorlinks=true,linkcolor=sea,citecolor=sea,filecolor=sea,urlcolor=sea}
\renewcommand{\sectionmark}[1]{\markboth{#1}{\thesection\enspace #1}}
\newcommand{\icmltitlerunning}[1]{}

\DeclareCaptionFont{journal}{\fontsize{10}{11.45}\selectfont}
\DeclareCaptionLabelSeparator{rulebar}{\enspace\textcolor{sea}{\textbar}\enspace}
\makeatletter
\renewcommand{\section}{\@startsection{section}{1}{0pt}{-12pt plus -2pt minus -1pt}{4pt}%
  {\normalfont\fontsize{16}{18}\selectfont\bfseries\color{ink}}}
\renewcommand{\subsection}{\@startsection{subsection}{2}{0pt}{-9pt plus -1pt minus -1pt}{2.5pt}%
  {\normalfont\sffamily\fontsize{12}{14}\selectfont\bfseries\color{ink}}}
\renewcommand{\paragraph}{\@startsection{paragraph}{4}{0pt}{5pt plus 1pt minus 1pt}{-.55em}%
  {\normalfont\normalsize\bfseries\color{ink}}}
\renewcommand{\@seccntformat}[1]{\textcolor{sea}{\csname the#1\endcsname}\enspace}
\makeatother
\renewenvironment{abstract}{\par\vspace{3pt}%
  {\sffamily\bfseries\color{sea}Abstract\par}\vspace{-1pt}%
  \fontsize{10.5}{12.5}\selectfont\ignorespaces}{\par}
\usepackage{amsmath,amssymb}
\usepackage[capitalize,noabbrev]{cleveref}
\expandafter\def\csname n@pass.opus\endcsname{117}
\expandafter\def\csname n@score.opus\endcsname{98}
\expandafter\def\csname n@min.opus\endcsname{115}
\expandafter\def\csname n@budget.opus\endcsname{34}
\expandafter\def\csname n@early.opus\endcsname{10}
\expandafter\def\csname n@earlyn.opus\endcsname{23}
\expandafter\def\csname n@P1.opus\endcsname{98.4}
\expandafter\def\csname n@Pall.opus\endcsname{78.6}
\expandafter\def\csname n@gfun.opus\endcsname{14}
\expandafter\def\csname n@gtim.opus\endcsname{12}
\expandafter\def\csname n@gall.opus\endcsname{11}
\expandafter\def\csname n@pass.a63\endcsname{113}
\expandafter\def\csname n@score.a63\endcsname{96}
\expandafter\def\csname n@min.a63\endcsname{30}
\expandafter\def\csname n@budget.a63\endcsname{9}
\expandafter\def\csname n@early.a63\endcsname{25}
\expandafter\def\csname n@earlyn.a63\endcsname{27}
\expandafter\def\csname n@P1.a63\endcsname{97.9}
\expandafter\def\csname n@Pall.a63\endcsname{78.6}
\expandafter\def\csname n@gfun.a63\endcsname{14}
\expandafter\def\csname n@gtim.a63\endcsname{13}
\expandafter\def\csname n@gall.a63\endcsname{11}
\expandafter\def\csname n@pass.a62\endcsname{103}
\expandafter\def\csname n@score.a62\endcsname{93}
\expandafter\def\csname n@min.a62\endcsname{63}
\expandafter\def\csname n@budget.a62\endcsname{20}
\expandafter\def\csname n@early.a62\endcsname{21}
\expandafter\def\csname n@earlyn.a62\endcsname{37}
\expandafter\def\csname n@P1.a62\endcsname{98.2}
\expandafter\def\csname n@Pall.a62\endcsname{78.6}
\expandafter\def\csname n@gfun.a62\endcsname{14}
\expandafter\def\csname n@gtim.a62\endcsname{11}
\expandafter\def\csname n@gall.a62\endcsname{11}
\expandafter\def\csname n@pass.fable\endcsname{101}
\expandafter\def\csname n@score.fable\endcsname{96}
\expandafter\def\csname n@min.fable\endcsname{80}
\expandafter\def\csname n@budget.fable\endcsname{24}
\expandafter\def\csname n@early.fable\endcsname{9}
\expandafter\def\csname n@earlyn.fable\endcsname{18}
\expandafter\def\csname n@P1.fable\endcsname{85.3}
\expandafter\def\csname n@Pall.fable\endcsname{28.6}
\expandafter\def\csname n@gfun.fable\endcsname{14}
\expandafter\def\csname n@gtim.fable\endcsname{8}
\expandafter\def\csname n@gall.fable\endcsname{4}
\expandafter\def\csname n@pass.neon\endcsname{78}
\expandafter\def\csname n@score.neon\endcsname{86}
\expandafter\def\csname n@min.neon\endcsname{82}
\expandafter\def\csname n@budget.neon\endcsname{30}
\expandafter\def\csname n@early.neon\endcsname{32}
\expandafter\def\csname n@earlyn.neon\endcsname{62}
\expandafter\def\csname n@P1.neon\endcsname{72.8}
\expandafter\def\csname n@Pall.neon\endcsname{14.3}
\expandafter\def\csname n@gfun.neon\endcsname{12}
\expandafter\def\csname n@gtim.neon\endcsname{5}
\expandafter\def\csname n@gall.neon\endcsname{2}
\expandafter\def\csname n@pass.ds14\endcsname{43}
\expandafter\def\csname n@score.ds14\endcsname{55}
\expandafter\def\csname n@min.ds14\endcsname{253}
\expandafter\def\csname n@budget.ds14\endcsname{97}
\expandafter\def\csname n@early.ds14\endcsname{5}
\expandafter\def\csname n@earlyn.ds14\endcsname{97}
\expandafter\def\csname n@P1.ds14\endcsname{28.9}
\expandafter\def\csname n@Pall.ds14\endcsname{7.1}
\expandafter\def\csname n@gfun.ds14\endcsname{10}
\expandafter\def\csname n@gtim.ds14\endcsname{1}
\expandafter\def\csname n@gall.ds14\endcsname{1}
\expandafter\def\csname n@pass.ds17\endcsname{24}
\expandafter\def\csname n@score.ds17\endcsname{43}
\expandafter\def\csname n@min.ds17\endcsname{120}
\expandafter\def\csname n@budget.ds17\endcsname{50}
\expandafter\def\csname n@early.ds17\endcsname{58}
\expandafter\def\csname n@earlyn.ds17\endcsname{116}
\expandafter\def\csname n@P1.ds17\endcsname{2.3}
\expandafter\def\csname n@Pall.ds17\endcsname{0.0}
\expandafter\def\csname n@gfun.ds17\endcsname{10}
\expandafter\def\csname n@gtim.ds17\endcsname{0}
\expandafter\def\csname n@gall.ds17\endcsname{0}
\expandafter\def\csname n@pass.luna\endcsname{19}
\expandafter\def\csname n@score.luna\endcsname{36}
\expandafter\def\csname n@min.luna\endcsname{10}
\expandafter\def\csname n@budget.luna\endcsname{5}
\expandafter\def\csname n@early.luna\endcsname{113}
\expandafter\def\csname n@earlyn.luna\endcsname{121}
\expandafter\def\csname n@P1.luna\endcsname{8.7}
\expandafter\def\csname n@Pall.luna\endcsname{0.0}
\expandafter\def\csname n@gfun.luna\endcsname{10}
\expandafter\def\csname n@gtim.luna\endcsname{0}
\expandafter\def\csname n@gall.luna\endcsname{0}
\expandafter\def\csname n@near.n\endcsname{126}
\expandafter\def\csname n@near.95\endcsname{56}
\expandafter\def\csname n@near.pct\endcsname{44}
\expandafter\def\csname n@early.top\endcsname{65}
\expandafter\def\csname n@earlyn.top\endcsname{105}
\expandafter\def\csname n@fate.n\endcsname{257}
\expandafter\def\csname n@fate.top.n\endcsname{101}
\expandafter\def\csname n@fate.top.own\endcsname{60}
\expandafter\def\csname n@fate.top.ownpct\endcsname{59}
\expandafter\def\csname n@fate.top.seen\endcsname{26}
\expandafter\def\csname n@fate.top.known\endcsname{9}
\expandafter\def\csname n@fate.top.easy\endcsname{27}
\expandafter\def\csname n@fate.top.weak\endcsname{23}
\expandafter\def\csname n@fate.top.thin\endcsname{10}
\expandafter\def\csname n@fate.opus.n\endcsname{22}
\expandafter\def\csname n@fate.opus.own\endcsname{11}
\expandafter\def\csname n@fate.opus.seen\endcsname{10}
\expandafter\def\csname n@fate.opus.unf\endcsname{0}
\expandafter\def\csname n@warn.opus\endcsname{13}
\expandafter\def\csname n@ok.opus\endcsname{5}
\expandafter\def\csname n@norep.opus\endcsname{2}
\expandafter\def\csname n@cl.all.opus\endcsname{13 of 13}
\expandafter\def\csname n@clp.all.opus\endcsname{100}
\expandafter\def\csname n@cl.named.opus\endcsname{83 of 97}
\expandafter\def\csname n@clp.named.opus\endcsname{86}
\expandafter\def\csname n@cl.miss.opus\endcsname{18 of 24}
\expandafter\def\csname n@clp.miss.opus\endcsname{75}
\expandafter\def\csname n@own.opus\endcsname{24}
\expandafter\def\csname n@same.opus\endcsname{45}
\expandafter\def\csname n@fate.a63.n\endcsname{26}
\expandafter\def\csname n@fate.a63.own\endcsname{18}
\expandafter\def\csname n@fate.a63.seen\endcsname{2}
\expandafter\def\csname n@fate.a63.unf\endcsname{1}
\expandafter\def\csname n@warn.a63\endcsname{10}
\expandafter\def\csname n@ok.a63\endcsname{2}
\expandafter\def\csname n@norep.a63\endcsname{0}
\expandafter\def\csname n@cl.all.a63\endcsname{18 of 19}
\expandafter\def\csname n@clp.all.a63\endcsname{95}
\expandafter\def\csname n@cl.named.a63\endcsname{91 of 111}
\expandafter\def\csname n@clp.named.a63\endcsname{82}
\expandafter\def\csname n@cl.miss.a63\endcsname{3 of 8}
\expandafter\def\csname n@clp.miss.a63\endcsname{38}
\expandafter\def\csname n@own.a63\endcsname{8}
\expandafter\def\csname n@same.a63\endcsname{52}
\expandafter\def\csname n@fate.a62.n\endcsname{35}
\expandafter\def\csname n@fate.a62.own\endcsname{21}
\expandafter\def\csname n@fate.a62.seen\endcsname{7}
\expandafter\def\csname n@fate.a62.unf\endcsname{0}
\expandafter\def\csname n@warn.a62\endcsname{16}
\expandafter\def\csname n@ok.a62\endcsname{9}
\expandafter\def\csname n@norep.a62\endcsname{1}
\expandafter\def\csname n@cl.all.a62\endcsname{35 of 39}
\expandafter\def\csname n@clp.all.a62\endcsname{90}
\expandafter\def\csname n@cl.named.a62\endcsname{55 of 78}
\expandafter\def\csname n@clp.named.a62\endcsname{71}
\expandafter\def\csname n@cl.miss.a62\endcsname{3 of 11}
\expandafter\def\csname n@clp.miss.a62\endcsname{27}
\expandafter\def\csname n@own.a62\endcsname{11}
\expandafter\def\csname n@same.a62\endcsname{53}
\expandafter\def\csname n@fate.fable.n\endcsname{18}
\expandafter\def\csname n@fate.fable.own\endcsname{10}
\expandafter\def\csname n@fate.fable.seen\endcsname{7}
\expandafter\def\csname n@fate.fable.unf\endcsname{1}
\expandafter\def\csname n@warn.fable\endcsname{14}
\expandafter\def\csname n@ok.fable\endcsname{1}
\expandafter\def\csname n@norep.fable\endcsname{2}
\expandafter\def\csname n@cl.all.fable\endcsname{2 of 4}
\expandafter\def\csname n@clp.all.fable\endcsname{50}
\expandafter\def\csname n@cl.named.fable\endcsname{63 of 72}
\expandafter\def\csname n@clp.named.fable\endcsname{88}
\expandafter\def\csname n@cl.miss.fable\endcsname{6 of 12}
\expandafter\def\csname n@clp.miss.fable\endcsname{50}
\expandafter\def\csname n@own.fable\endcsname{15}
\expandafter\def\csname n@same.fable\endcsname{41}
\expandafter\def\csname n@fate.neon.n\endcsname{61}
\expandafter\def\csname n@fate.neon.own\endcsname{35}
\expandafter\def\csname n@fate.neon.seen\endcsname{8}
\expandafter\def\csname n@fate.neon.unf\endcsname{11}
\expandafter\def\csname n@warn.neon\endcsname{7}
\expandafter\def\csname n@ok.neon\endcsname{34}
\expandafter\def\csname n@norep.neon\endcsname{11}
\expandafter\def\csname n@cl.all.neon\endcsname{69 of 94}
\expandafter\def\csname n@clp.all.neon\endcsname{73}
\expandafter\def\csname n@cl.named.neon\endcsname{6 of 15}
\expandafter\def\csname n@clp.named.neon\endcsname{40}
\expandafter\def\csname n@cl.miss.neon\endcsname{0 of 4}
\expandafter\def\csname n@clp.miss.neon\endcsname{0}
\expandafter\def\csname n@own.neon\endcsname{10}
\expandafter\def\csname n@same.neon\endcsname{52}
\expandafter\def\csname n@fate.ds14.n\endcsname{95}
\expandafter\def\csname n@fate.ds14.own\endcsname{21}
\expandafter\def\csname n@fate.ds14.seen\endcsname{29}
\expandafter\def\csname n@fate.ds14.unf\endcsname{33}
\expandafter\def\csname n@warn.ds14\endcsname{13}
\expandafter\def\csname n@ok.ds14\endcsname{17}
\expandafter\def\csname n@norep.ds14\endcsname{63}
\expandafter\def\csname n@cl.all.ds14\endcsname{35 of 50}
\expandafter\def\csname n@clp.all.ds14\endcsname{70}
\expandafter\def\csname n@cl.named.ds14\endcsname{5 of 9}
\expandafter\def\csname n@clp.named.ds14\endcsname{56}
\expandafter\def\csname n@cl.miss.ds14\endcsname{0 of 14}
\expandafter\def\csname n@clp.miss.ds14\endcsname{0}
\expandafter\def\csname n@own.ds14\endcsname{4}
\expandafter\def\csname n@same.ds14\endcsname{26}
\expandafter\def\csname n@def.n\endcsname{1{,}418}
\expandafter\def\csname n@def.own\endcsname{59}
\expandafter\def\csname n@def.pub\endcsname{12}
\expandafter\def\csname n@def.fix\endcsname{83}
\expandafter\def\csname n@def.left\endcsname{10}
\expandafter\def\csname n@lim.n\endcsname{219}
\expandafter\def\csname n@lim.good\endcsname{43}
\expandafter\def\csname n@lim.goodpct\endcsname{20}
\expandafter\def\csname n@lim.guess\endcsname{122}
\expandafter\def\csname n@lim.guesspct\endcsname{56}
\expandafter\def\csname n@lim.none\endcsname{54}
\expandafter\def\csname n@lim.opus\endcsname{32}
\expandafter\def\csname n@lim.rest\endcsname{15}
\expandafter\def\csname n@rq.top.pass\endcsname{3}
\expandafter\def\csname n@rq.top.pass.k\endcsname{46}
\expandafter\def\csname n@rq.top.pass.n\endcsname{1{,}441}
\expandafter\def\csname n@rq.top.gap\endcsname{11}
\expandafter\def\csname n@rq.top.gap.k\endcsname{22}
\expandafter\def\csname n@rq.top.gap.n\endcsname{197}
\expandafter\def\csname n@rq.top.saw\endcsname{24}
\expandafter\def\csname n@rq.top.saw.k\endcsname{15}
\expandafter\def\csname n@rq.top.saw.n\endcsname{62}
\expandafter\def\csname n@rq.top.all\endcsname{1{,}700}
\expandafter\def\csname n@rq.top.gapshare\endcsname{12}
\expandafter\def\csname n@rq.top.miss\endcsname{83}
\expandafter\def\csname n@rq.top.missshare\endcsname{55}
\expandafter\def\csname n@rep.top.p.name\endcsname{21}
\expandafter\def\csname n@rep.top.p.gen\endcsname{24}
\expandafter\def\csname n@rep.top.p.ok\endcsname{13}
\expandafter\def\csname n@rep.top.p.none\endcsname{2}
\expandafter\def\csname n@rep.top.p.n\endcsname{60}
\expandafter\def\csname n@rep.top.s.name\endcsname{22}
\expandafter\def\csname n@rep.top.s.gen\endcsname{1}
\expandafter\def\csname n@rep.top.s.ok\endcsname{1}
\expandafter\def\csname n@rep.top.s.none\endcsname{2}
\expandafter\def\csname n@rep.top.s.n\endcsname{26}
\expandafter\def\csname n@rq.neon.pass\endcsname{14}
\expandafter\def\csname n@rq.neon.pass.k\endcsname{51}
\expandafter\def\csname n@rq.neon.pass.n\endcsname{368}
\expandafter\def\csname n@rq.neon.gap\endcsname{26}
\expandafter\def\csname n@rq.neon.gap.k\endcsname{21}
\expandafter\def\csname n@rq.neon.gap.n\endcsname{81}
\expandafter\def\csname n@rq.neon.saw\endcsname{36}
\expandafter\def\csname n@rq.neon.saw.k\endcsname{5}
\expandafter\def\csname n@rq.neon.saw.n\endcsname{14}
\expandafter\def\csname n@rq.neon.all\endcsname{463}
\expandafter\def\csname n@rq.neon.gapshare\endcsname{17}
\expandafter\def\csname n@rq.neon.miss\endcsname{77}
\expandafter\def\csname n@rq.neon.missshare\endcsname{66}
\expandafter\def\csname n@rep.neon.p.name\endcsname{0}
\expandafter\def\csname n@rep.neon.p.gen\endcsname{3}
\expandafter\def\csname n@rep.neon.p.ok\endcsname{30}
\expandafter\def\csname n@rep.neon.p.none\endcsname{2}
\expandafter\def\csname n@rep.neon.p.n\endcsname{35}
\expandafter\def\csname n@rep.neon.s.name\endcsname{7}
\expandafter\def\csname n@rep.neon.s.gen\endcsname{0}
\expandafter\def\csname n@rep.neon.s.ok\endcsname{1}
\expandafter\def\csname n@rep.neon.s.none\endcsname{0}
\expandafter\def\csname n@rep.neon.s.n\endcsname{8}
\expandafter\def\csname n@rq.ds14.pass\endcsname{16}
\expandafter\def\csname n@rq.ds14.pass.k\endcsname{30}
\expandafter\def\csname n@rq.ds14.pass.n\endcsname{191}
\expandafter\def\csname n@rq.ds14.gap\endcsname{35}
\expandafter\def\csname n@rq.ds14.gap.k\endcsname{75}
\expandafter\def\csname n@rq.ds14.gap.n\endcsname{212}
\expandafter\def\csname n@rq.ds14.saw\endcsname{58}
\expandafter\def\csname n@rq.ds14.saw.k\endcsname{32}
\expandafter\def\csname n@rq.ds14.saw.n\endcsname{55}
\expandafter\def\csname n@rq.ds14.all\endcsname{458}
\expandafter\def\csname n@rq.ds14.gapshare\endcsname{46}
\expandafter\def\csname n@rq.ds14.miss\endcsname{137}
\expandafter\def\csname n@rq.ds14.missshare\endcsname{22}
\expandafter\def\csname n@rep.ds14.p.name\endcsname{0}
\expandafter\def\csname n@rep.ds14.p.gen\endcsname{1}
\expandafter\def\csname n@rep.ds14.p.ok\endcsname{14}
\expandafter\def\csname n@rep.ds14.p.none\endcsname{6}
\expandafter\def\csname n@rep.ds14.p.n\endcsname{21}
\expandafter\def\csname n@rep.ds14.s.name\endcsname{12}
\expandafter\def\csname n@rep.ds14.s.gen\endcsname{1}
\expandafter\def\csname n@rep.ds14.s.ok\endcsname{2}
\expandafter\def\csname n@rep.ds14.s.none\endcsname{14}
\expandafter\def\csname n@rep.ds14.s.n\endcsname{29}
\expandafter\def\csname n@rq.top.same\endcsname{2}
\expandafter\def\csname n@rq.top.same.k\endcsname{15}
\expandafter\def\csname n@rq.top.same.n\endcsname{735}
\expandafter\def\csname n@rq.top.weak\endcsname{4}
\expandafter\def\csname n@rq.top.weak.k\endcsname{31}
\expandafter\def\csname n@rq.top.weak.n\endcsname{706}
\expandafter\def\csname n@ok.all\endcsname{68}
\expandafter\def\csname n@ok.all.p\endcsname{57}
\expandafter\def\csname n@doubt.opus\endcsname{101}
\expandafter\def\csname n@doubtn.opus\endcsname{116}
\expandafter\def\csname n@doubt.neon\endcsname{6}
\expandafter\def\csname n@doubtn.neon\endcsname{77}
\expandafter\def\csname n@pop.logs\endcsname{786}
\expandafter\def\csname n@pop.top\endcsname{510}
\expandafter\def\csname n@gall.top\endcsname{37}
\expandafter\def\csname n@i.t.tool.n\endcsname{1{,}217}
\expandafter\def\csname n@i.t.tool.memory\endcsname{7}
\expandafter\def\csname n@i.t.tool.wrong\endcsname{21}
\expandafter\def\csname n@i.t.tool.tried\endcsname{43}
\expandafter\def\csname n@i.t.tool.read\endcsname{26}
\expandafter\def\csname n@i.t.tool.run\endcsname{69}
\expandafter\def\csname n@i.t.procedure.n\endcsname{2{,}224}
\expandafter\def\csname n@i.t.procedure.memory\endcsname{64}
\expandafter\def\csname n@i.t.procedure.wrong\endcsname{8}
\expandafter\def\csname n@i.t.procedure.tried\endcsname{18}
\expandafter\def\csname n@i.t.procedure.read\endcsname{5}
\expandafter\def\csname n@i.t.procedure.run\endcsname{23}
\expandafter\def\csname n@i.t.concept.n\endcsname{2{,}365}
\expandafter\def\csname n@i.t.concept.memory\endcsname{59}
\expandafter\def\csname n@i.t.concept.wrong\endcsname{8}
\expandafter\def\csname n@i.t.concept.tried\endcsname{24}
\expandafter\def\csname n@i.t.concept.read\endcsname{3}
\expandafter\def\csname n@i.t.concept.run\endcsname{28}
\expandafter\def\csname n@i.t.quantity.n\endcsname{454}
\expandafter\def\csname n@i.t.quantity.memory\endcsname{17}
\expandafter\def\csname n@i.t.quantity.wrong\endcsname{10}
\expandafter\def\csname n@i.t.quantity.tried\endcsname{33}
\expandafter\def\csname n@i.t.quantity.read\endcsname{37}
\expandafter\def\csname n@i.t.quantity.run\endcsname{69}
\expandafter\def\csname n@i.t.tradeoff.n\endcsname{2}
\expandafter\def\csname n@i.t.tradeoff.memory\endcsname{50}
\expandafter\def\csname n@i.t.tradeoff.wrong\endcsname{0}
\expandafter\def\csname n@i.t.tradeoff.tried\endcsname{50}
\expandafter\def\csname n@i.t.tradeoff.read\endcsname{0}
\expandafter\def\csname n@i.t.tradeoff.run\endcsname{50}
\expandafter\def\csname n@i.t.protocol_or_isa.n\endcsname{1}
\expandafter\def\csname n@i.t.protocol_or_isa.memory\endcsname{100}
\expandafter\def\csname n@i.t.protocol_or_isa.wrong\endcsname{0}
\expandafter\def\csname n@i.t.protocol_or_isa.tried\endcsname{0}
\expandafter\def\csname n@i.t.protocol_or_isa.read\endcsname{0}
\expandafter\def\csname n@i.t.protocol_or_isa.run\endcsname{0}
\expandafter\def\csname n@i.t.file_formats.n\endcsname{1}
\expandafter\def\csname n@i.t.file_formats.memory\endcsname{0}
\expandafter\def\csname n@i.t.file_formats.wrong\endcsname{0}
\expandafter\def\csname n@i.t.file_formats.tried\endcsname{0}
\expandafter\def\csname n@i.t.file_formats.read\endcsname{100}
\expandafter\def\csname n@i.t.file_formats.run\endcsname{100}
\expandafter\def\csname n@i.t.protocol_or_process_detail.n\endcsname{1}
\expandafter\def\csname n@i.t.protocol_or_process_detail.memory\endcsname{100}
\expandafter\def\csname n@i.t.protocol_or_process_detail.wrong\endcsname{0}
\expandafter\def\csname n@i.t.protocol_or_process_detail.tried\endcsname{0}
\expandafter\def\csname n@i.t.protocol_or_process_detail.read\endcsname{0}
\expandafter\def\csname n@i.t.protocol_or_process_detail.run\endcsname{0}
\expandafter\def\csname n@i.a.tools.n\endcsname{1{,}636}
\expandafter\def\csname n@i.a.tools.memory\endcsname{15}
\expandafter\def\csname n@i.a.tools.wrong\endcsname{18}
\expandafter\def\csname n@i.a.tools.tried\endcsname{36}
\expandafter\def\csname n@i.a.tools.read\endcsname{27}
\expandafter\def\csname n@i.a.tools.run\endcsname{63}
\expandafter\def\csname n@i.a.circuits.n\endcsname{2{,}228}
\expandafter\def\csname n@i.a.circuits.memory\endcsname{70}
\expandafter\def\csname n@i.a.circuits.wrong\endcsname{7}
\expandafter\def\csname n@i.a.circuits.tried\endcsname{17}
\expandafter\def\csname n@i.a.circuits.read\endcsname{3}
\expandafter\def\csname n@i.a.circuits.run\endcsname{20}
\expandafter\def\csname n@i.a.protocol.n\endcsname{301}
\expandafter\def\csname n@i.a.protocol.memory\endcsname{44}
\expandafter\def\csname n@i.a.protocol.wrong\endcsname{32}
\expandafter\def\csname n@i.a.protocol.tried\endcsname{9}
\expandafter\def\csname n@i.a.protocol.read\endcsname{6}
\expandafter\def\csname n@i.a.protocol.run\endcsname{14}
\expandafter\def\csname n@i.a.physical.n\endcsname{1{,}859}
\expandafter\def\csname n@i.a.physical.memory\endcsname{50}
\expandafter\def\csname n@i.a.physical.wrong\endcsname{5}
\expandafter\def\csname n@i.a.physical.tried\endcsname{33}
\expandafter\def\csname n@i.a.physical.read\endcsname{7}
\expandafter\def\csname n@i.a.physical.run\endcsname{40}
\expandafter\def\csname n@i.a.other.n\endcsname{241}
\expandafter\def\csname n@i.a.other.memory\endcsname{58}
\expandafter\def\csname n@i.a.other.wrong\endcsname{6}
\expandafter\def\csname n@i.a.other.tried\endcsname{19}
\expandafter\def\csname n@i.a.other.read\endcsname{8}
\expandafter\def\csname n@i.a.other.run\endcsname{27}
\expandafter\def\csname n@i.n\endcsname{6{,}265}
\expandafter\def\csname n@i.wrong.opus\endcsname{8}
\expandafter\def\csname n@i.tcl.opus\endcsname{12}
\expandafter\def\csname n@i.rfc.opus\endcsname{1}
\expandafter\def\csname n@i.tcln.opus\endcsname{140}
\expandafter\def\csname n@i.nc.opus\endcsname{7}
\expandafter\def\csname n@i.ncn.opus\endcsname{22}
\expandafter\def\csname n@i.ana.opus\endcsname{25}
\expandafter\def\csname n@i.wrong.a63\endcsname{8}
\expandafter\def\csname n@i.tcl.a63\endcsname{5}
\expandafter\def\csname n@i.rfc.a63\endcsname{0}
\expandafter\def\csname n@i.tcln.a63\endcsname{140}
\expandafter\def\csname n@i.nc.a63\endcsname{8}
\expandafter\def\csname n@i.ncn.a63\endcsname{26}
\expandafter\def\csname n@i.ana.a63\endcsname{24}
\expandafter\def\csname n@i.wrong.a62\endcsname{4}
\expandafter\def\csname n@i.tcl.a62\endcsname{4}
\expandafter\def\csname n@i.rfc.a62\endcsname{0}
\expandafter\def\csname n@i.tcln.a62\endcsname{139}
\expandafter\def\csname n@i.nc.a62\endcsname{17}
\expandafter\def\csname n@i.ncn.a62\endcsname{35}
\expandafter\def\csname n@i.ana.a62\endcsname{24}
\expandafter\def\csname n@i.wrong.fable\endcsname{13}
\expandafter\def\csname n@i.tcl.fable\endcsname{12}
\expandafter\def\csname n@i.rfc.fable\endcsname{5}
\expandafter\def\csname n@i.tcln.fable\endcsname{98}
\expandafter\def\csname n@i.nc.fable\endcsname{3}
\expandafter\def\csname n@i.ncn.fable\endcsname{18}
\expandafter\def\csname n@i.ana.fable\endcsname{21}
\expandafter\def\csname n@i.wrong.neon\endcsname{15}
\expandafter\def\csname n@i.tcl.neon\endcsname{36}
\expandafter\def\csname n@i.rfc.neon\endcsname{21}
\expandafter\def\csname n@i.tcln.neon\endcsname{140}
\expandafter\def\csname n@i.nc.neon\endcsname{20}
\expandafter\def\csname n@i.ncn.neon\endcsname{61}
\expandafter\def\csname n@i.ana.neon\endcsname{20}
\expandafter\def\csname n@i.wrong.ds14\endcsname{15}
\expandafter\def\csname n@i.tcl.ds14\endcsname{53}
\expandafter\def\csname n@i.rfc.ds14\endcsname{19}
\expandafter\def\csname n@i.tcln.ds14\endcsname{140}
\expandafter\def\csname n@i.nc.ds14\endcsname{67}
\expandafter\def\csname n@i.ncn.ds14\endcsname{95}
\expandafter\def\csname n@i.ana.ds14\endcsname{9}
\expandafter\def\csname n@i.rfc\endcsname{46}
\expandafter\def\csname n@i.nc.pass\endcsname{54}
\expandafter\def\csname n@i.pass\endcsname{529}
\expandafter\def\csname n@i.anan\endcsname{26}
\expandafter\def\csname n@i.nc.top\endcsname{35}
\expandafter\def\csname n@i.ncn.top\endcsname{101}
\expandafter\def\csname n@i.v.six.n\endcsname{216}
\expandafter\def\csname n@i.v.six.knowledge\endcsname{0}
\expandafter\def\csname n@i.v.six.reasoning\endcsname{137}
\expandafter\def\csname n@i.v.six.both\endcsname{20}
\expandafter\def\csname n@i.v.six.cannot_tell\endcsname{59}
\expandafter\def\csname n@i.v.six.told\endcsname{157}
\expandafter\def\csname n@i.v.six.toldpct\endcsname{73}
\expandafter\def\csname n@i.k.six.part\endcsname{35}
\expandafter\def\csname n@i.k.six.gap\endcsname{57}
\expandafter\def\csname n@i.k.six.done\endcsname{43}
\expandafter\def\csname n@i.k.six.slow\endcsname{11}
\expandafter\def\csname n@i.k.six.unk\endcsname{41}
\expandafter\def\csname n@i.v.top.n\endcsname{76}
\expandafter\def\csname n@i.v.top.knowledge\endcsname{0}
\expandafter\def\csname n@i.v.top.reasoning\endcsname{34}
\expandafter\def\csname n@i.v.top.both\endcsname{5}
\expandafter\def\csname n@i.v.top.cannot_tell\endcsname{37}
\expandafter\def\csname n@i.v.top.told\endcsname{39}
\expandafter\def\csname n@i.v.top.toldpct\endcsname{51}
\expandafter\def\csname n@i.k.top.part\endcsname{1}
\expandafter\def\csname n@i.k.top.gap\endcsname{27}
\expandafter\def\csname n@i.k.top.done\endcsname{12}
\expandafter\def\csname n@i.k.top.slow\endcsname{0}
\expandafter\def\csname n@i.k.top.unk\endcsname{28}
\expandafter\def\csname n@i.v.two.n\endcsname{140}
\expandafter\def\csname n@i.v.two.knowledge\endcsname{0}
\expandafter\def\csname n@i.v.two.reasoning\endcsname{103}
\expandafter\def\csname n@i.v.two.both\endcsname{15}
\expandafter\def\csname n@i.v.two.cannot_tell\endcsname{22}
\expandafter\def\csname n@i.v.two.told\endcsname{118}
\expandafter\def\csname n@i.v.two.toldpct\endcsname{84}
\expandafter\def\csname n@i.k.two.part\endcsname{34}
\expandafter\def\csname n@i.k.two.gap\endcsname{30}
\expandafter\def\csname n@i.k.two.done\endcsname{31}
\expandafter\def\csname n@i.k.two.slow\endcsname{11}
\expandafter\def\csname n@i.k.two.unk\endcsname{13}
\expandafter\def\csname n@i.v.opus.n\endcsname{14}
\expandafter\def\csname n@i.v.opus.knowledge\endcsname{0}
\expandafter\def\csname n@i.v.opus.reasoning\endcsname{4}
\expandafter\def\csname n@i.v.opus.both\endcsname{0}
\expandafter\def\csname n@i.v.opus.cannot_tell\endcsname{10}
\expandafter\def\csname n@i.v.opus.told\endcsname{4}
\expandafter\def\csname n@i.v.opus.toldpct\endcsname{29}
\expandafter\def\csname n@i.k.opus.part\endcsname{0}
\expandafter\def\csname n@i.k.opus.gap\endcsname{4}
\expandafter\def\csname n@i.k.opus.done\endcsname{4}
\expandafter\def\csname n@i.k.opus.slow\endcsname{0}
\expandafter\def\csname n@i.k.opus.unk\endcsname{5}
\expandafter\def\csname n@i.v.fable.n\endcsname{17}
\expandafter\def\csname n@i.v.fable.knowledge\endcsname{0}
\expandafter\def\csname n@i.v.fable.reasoning\endcsname{12}
\expandafter\def\csname n@i.v.fable.both\endcsname{1}
\expandafter\def\csname n@i.v.fable.cannot_tell\endcsname{4}
\expandafter\def\csname n@i.v.fable.told\endcsname{13}
\expandafter\def\csname n@i.v.fable.toldpct\endcsname{76}
\expandafter\def\csname n@i.k.fable.part\endcsname{0}
\expandafter\def\csname n@i.k.fable.gap\endcsname{10}
\expandafter\def\csname n@i.k.fable.done\endcsname{2}
\expandafter\def\csname n@i.k.fable.slow\endcsname{0}
\expandafter\def\csname n@i.k.fable.unk\endcsname{4}
\expandafter\def\csname n@i.v.ds14.n\endcsname{87}
\expandafter\def\csname n@i.v.ds14.knowledge\endcsname{0}
\expandafter\def\csname n@i.v.ds14.reasoning\endcsname{70}
\expandafter\def\csname n@i.v.ds14.both\endcsname{10}
\expandafter\def\csname n@i.v.ds14.cannot_tell\endcsname{7}
\expandafter\def\csname n@i.v.ds14.told\endcsname{80}
\expandafter\def\csname n@i.v.ds14.toldpct\endcsname{92}
\expandafter\def\csname n@i.k.ds14.part\endcsname{30}
\expandafter\def\csname n@i.k.ds14.gap\endcsname{24}
\expandafter\def\csname n@i.k.ds14.done\endcsname{8}
\expandafter\def\csname n@i.k.ds14.slow\endcsname{1}
\expandafter\def\csname n@i.k.ds14.unk\endcsname{9}
\expandafter\def\csname n@i.v.neon.n\endcsname{53}
\expandafter\def\csname n@i.v.neon.knowledge\endcsname{0}
\expandafter\def\csname n@i.v.neon.reasoning\endcsname{33}
\expandafter\def\csname n@i.v.neon.both\endcsname{5}
\expandafter\def\csname n@i.v.neon.cannot_tell\endcsname{15}
\expandafter\def\csname n@i.v.neon.told\endcsname{38}
\expandafter\def\csname n@i.v.neon.toldpct\endcsname{72}
\expandafter\def\csname n@i.k.neon.part\endcsname{4}
\expandafter\def\csname n@i.k.neon.gap\endcsname{6}
\expandafter\def\csname n@i.k.neon.done\endcsname{23}
\expandafter\def\csname n@i.k.neon.slow\endcsname{10}
\expandafter\def\csname n@i.k.neon.unk\endcsname{4}
\expandafter\def\csname n@i.p.n\endcsname{3{,}301}
\expandafter\def\csname n@i.p.fail\endcsname{75}
\expandafter\def\csname n@i.p.sweep\endcsname{12}
\expandafter\def\csname n@i.p.own\endcsname{9}
\expandafter\def\csname n@i.e.share.top\endcsname{11}
\expandafter\def\csname n@i.e.share.top.ci\endcsname{[-13,34]}
\expandafter\def\csname n@i.e.share.six\endcsname{0}
\expandafter\def\csname n@i.e.share.six.ci\endcsname{[-19,21]}
\expandafter\def\csname n@i.e.wrong.top\endcsname{-1}
\expandafter\def\csname n@i.e.wrong.top.ci\endcsname{[-8,6]}
\expandafter\def\csname n@i.e.wrong.six\endcsname{-2}
\expandafter\def\csname n@i.e.wrong.six.ci\endcsname{[-7,4]}
\expandafter\def\csname n@i.e.first.top\endcsname{0}
\expandafter\def\csname n@i.e.first.top.ci\endcsname{[-14,13]}
\expandafter\def\csname n@i.e.first.six\endcsname{6}
\expandafter\def\csname n@i.e.first.six.ci\endcsname{[-4,16]}
\expandafter\def\csname n@i.e.complete.top\endcsname{19}
\expandafter\def\csname n@i.e.complete.top.ci\endcsname{[0,36]}
\expandafter\def\csname n@i.e.complete.six\endcsname{21}
\expandafter\def\csname n@i.e.complete.six.ci\endcsname{[11,30]}
\expandafter\def\csname n@i.e.complete_uncut.top\endcsname{23}
\expandafter\def\csname n@i.e.complete_uncut.top.ci\endcsname{[0,44]}
\expandafter\def\csname n@i.e.complete_uncut.six\endcsname{16}
\expandafter\def\csname n@i.e.complete_uncut.six.ci\endcsname{[-1,28]}
\expandafter\def\csname n@i.e.final.top\endcsname{15}
\expandafter\def\csname n@i.e.final.top.ci\endcsname{[2,29]}
\expandafter\def\csname n@i.e.final.six\endcsname{20}
\expandafter\def\csname n@i.e.final.six.ci\endcsname{[11,30]}
\expandafter\def\csname n@i.e.final_uncut.top\endcsname{13}
\expandafter\def\csname n@i.e.final_uncut.top.ci\endcsname{[0,27]}
\expandafter\def\csname n@i.e.final_uncut.six\endcsname{9}
\expandafter\def\csname n@i.e.final_uncut.six.ci\endcsname{[-1,20]}
\expandafter\def\csname n@i.e.general.top\endcsname{-3}
\expandafter\def\csname n@i.e.general.top.ci\endcsname{[-11,5]}
\expandafter\def\csname n@i.e.general.six\endcsname{0}
\expandafter\def\csname n@i.e.general.six.ci\endcsname{[-6,6]}
\expandafter\def\csname n@i.e.knownmiss.top\endcsname{-7}
\expandafter\def\csname n@i.e.knownmiss.top.ci\endcsname{[-16,1]}
\expandafter\def\csname n@i.e.knownmiss.six\endcsname{-11}
\expandafter\def\csname n@i.e.knownmiss.six.ci\endcsname{[-17,-4]}
\expandafter\def\csname n@i.e.gap.top\endcsname{1}
\expandafter\def\csname n@i.e.gap.top.ci\endcsname{[-16,16]}
\expandafter\def\csname n@i.e.gap.six\endcsname{-3}
\expandafter\def\csname n@i.e.gap.six.ci\endcsname{[-15,10]}
\expandafter\def\csname n@i.f.all.y\endcsname{82}
\expandafter\def\csname n@i.f.all.n\endcsname{41}
\expandafter\def\csname n@i.f.uncut.y\endcsname{83}
\expandafter\def\csname n@i.f.uncut.n\endcsname{62}
\expandafter\def\csname n@t.none\endcsname{7}
\expandafter\def\csname n@t.all\endcsname{13}
\expandafter\def\csname n@l.opus.lost\endcsname{23}
\expandafter\def\csname n@l.opus.other\endcsname{16}
\expandafter\def\csname n@l.opus.n\endcsname{14}
\expandafter\def\csname n@l.opus.near\endcsname{15}
\expandafter\def\csname n@l.opus.zero\endcsname{1}
\expandafter\def\csname n@l.opus.tn\endcsname{23}
\expandafter\def\csname n@l.opus.half\endcsname{10}
\expandafter\def\csname n@l.opus.full\endcsname{4}
\expandafter\def\csname n@l.opus.gap\endcsname{4}
\expandafter\def\csname n@l.opus.gap.p\endcsname{29}
\expandafter\def\csname n@l.opus.done\endcsname{4}
\expandafter\def\csname n@l.opus.done.p\endcsname{29}
\expandafter\def\csname n@l.opus.whole\endcsname{0}
\expandafter\def\csname n@l.opus.whole.p\endcsname{0}
\expandafter\def\csname n@l.opus.function\endcsname{0}
\expandafter\def\csname n@l.opus.function.p\endcsname{0}
\expandafter\def\csname n@l.opus.approach\endcsname{1}
\expandafter\def\csname n@l.opus.approach.p\endcsname{7}
\expandafter\def\csname n@l.opus.unknown\endcsname{5}
\expandafter\def\csname n@l.opus.unknown.p\endcsname{36}
\expandafter\def\csname n@l.opus.wrong\endcsname{8}
\expandafter\def\csname n@l.opus.mem\endcsname{48}
\expandafter\def\csname n@l.opus.unused\endcsname{4}
\expandafter\def\csname n@l.opus.tried\endcsname{39}
\expandafter\def\csname n@l.opus.knew\endcsname{0}
\expandafter\def\csname n@l.opus.w.physical\endcsname{3}
\expandafter\def\csname n@l.opus.m.physical\endcsname{50}
\expandafter\def\csname n@l.opus.w.circuits\endcsname{5}
\expandafter\def\csname n@l.opus.m.circuits\endcsname{69}
\expandafter\def\csname n@l.opus.w.tools\endcsname{13}
\expandafter\def\csname n@l.opus.m.tools\endcsname{17}
\expandafter\def\csname n@l.opus.w.protocol\endcsname{30}
\expandafter\def\csname n@l.opus.m.protocol\endcsname{34}
\expandafter\def\csname n@l.opus.w.other\endcsname{8}
\expandafter\def\csname n@l.opus.m.other\endcsname{56}
\expandafter\def\csname n@l.opus.diagno\endcsname{6}
\expandafter\def\csname n@l.opus.beats\endcsname{0}
\expandafter\def\csname n@l.opus.behind\endcsname{0}
\expandafter\def\csname n@l.opus.tcl\endcsname{12}
\expandafter\def\csname n@l.a63.lost\endcsname{27}
\expandafter\def\csname n@l.a63.other\endcsname{20}
\expandafter\def\csname n@l.a63.n\endcsname{18}
\expandafter\def\csname n@l.a63.near\endcsname{10}
\expandafter\def\csname n@l.a63.zero\endcsname{2}
\expandafter\def\csname n@l.a63.tn\endcsname{27}
\expandafter\def\csname n@l.a63.half\endcsname{25}
\expandafter\def\csname n@l.a63.full\endcsname{0}
\expandafter\def\csname n@l.a63.gap\endcsname{6}
\expandafter\def\csname n@l.a63.gap.p\endcsname{33}
\expandafter\def\csname n@l.a63.done\endcsname{2}
\expandafter\def\csname n@l.a63.done.p\endcsname{11}
\expandafter\def\csname n@l.a63.whole\endcsname{1}
\expandafter\def\csname n@l.a63.whole.p\endcsname{6}
\expandafter\def\csname n@l.a63.function\endcsname{1}
\expandafter\def\csname n@l.a63.function.p\endcsname{6}
\expandafter\def\csname n@l.a63.approach\endcsname{1}
\expandafter\def\csname n@l.a63.approach.p\endcsname{6}
\expandafter\def\csname n@l.a63.unknown\endcsname{7}
\expandafter\def\csname n@l.a63.unknown.p\endcsname{39}
\expandafter\def\csname n@l.a63.wrong\endcsname{8}
\expandafter\def\csname n@l.a63.mem\endcsname{56}
\expandafter\def\csname n@l.a63.unused\endcsname{3}
\expandafter\def\csname n@l.a63.tried\endcsname{32}
\expandafter\def\csname n@l.a63.knew\endcsname{1}
\expandafter\def\csname n@l.a63.w.tools\endcsname{16}
\expandafter\def\csname n@l.a63.m.tools\endcsname{21}
\expandafter\def\csname n@l.a63.w.circuits\endcsname{6}
\expandafter\def\csname n@l.a63.m.circuits\endcsname{73}
\expandafter\def\csname n@l.a63.w.physical\endcsname{4}
\expandafter\def\csname n@l.a63.m.physical\endcsname{57}
\expandafter\def\csname n@l.a63.w.protocol\endcsname{25}
\expandafter\def\csname n@l.a63.m.protocol\endcsname{56}
\expandafter\def\csname n@l.a63.w.other\endcsname{4}
\expandafter\def\csname n@l.a63.m.other\endcsname{71}
\expandafter\def\csname n@l.a63.diagno\endcsname{2}
\expandafter\def\csname n@l.a63.beats\endcsname{10}
\expandafter\def\csname n@l.a63.behind\endcsname{14}
\expandafter\def\csname n@l.a63.tcl\endcsname{5}
\expandafter\def\csname n@l.a62.lost\endcsname{37}
\expandafter\def\csname n@l.a62.other\endcsname{30}
\expandafter\def\csname n@l.a62.n\endcsname{27}
\expandafter\def\csname n@l.a62.near\endcsname{13}
\expandafter\def\csname n@l.a62.zero\endcsname{4}
\expandafter\def\csname n@l.a62.tn\endcsname{37}
\expandafter\def\csname n@l.a62.half\endcsname{21}
\expandafter\def\csname n@l.a62.full\endcsname{8}
\expandafter\def\csname n@l.a62.gap\endcsname{8}
\expandafter\def\csname n@l.a62.gap.p\endcsname{30}
\expandafter\def\csname n@l.a62.done\endcsname{4}
\expandafter\def\csname n@l.a62.done.p\endcsname{15}
\expandafter\def\csname n@l.a62.whole\endcsname{0}
\expandafter\def\csname n@l.a62.whole.p\endcsname{0}
\expandafter\def\csname n@l.a62.function\endcsname{2}
\expandafter\def\csname n@l.a62.function.p\endcsname{7}
\expandafter\def\csname n@l.a62.approach\endcsname{1}
\expandafter\def\csname n@l.a62.approach.p\endcsname{4}
\expandafter\def\csname n@l.a62.unknown\endcsname{12}
\expandafter\def\csname n@l.a62.unknown.p\endcsname{44}
\expandafter\def\csname n@l.a62.wrong\endcsname{4}
\expandafter\def\csname n@l.a62.mem\endcsname{62}
\expandafter\def\csname n@l.a62.unused\endcsname{2}
\expandafter\def\csname n@l.a62.tried\endcsname{32}
\expandafter\def\csname n@l.a62.knew\endcsname{3}
\expandafter\def\csname n@l.a62.w.circuits\endcsname{2}
\expandafter\def\csname n@l.a62.m.circuits\endcsname{79}
\expandafter\def\csname n@l.a62.w.tools\endcsname{8}
\expandafter\def\csname n@l.a62.m.tools\endcsname{22}
\expandafter\def\csname n@l.a62.w.physical\endcsname{1}
\expandafter\def\csname n@l.a62.m.physical\endcsname{70}
\expandafter\def\csname n@l.a62.w.other\endcsname{4}
\expandafter\def\csname n@l.a62.m.other\endcsname{71}
\expandafter\def\csname n@l.a62.w.protocol\endcsname{23}
\expandafter\def\csname n@l.a62.m.protocol\endcsname{61}
\expandafter\def\csname n@l.a62.diagno\endcsname{1}
\expandafter\def\csname n@l.a62.beats\endcsname{11}
\expandafter\def\csname n@l.a62.behind\endcsname{25}
\expandafter\def\csname n@l.a62.tcl\endcsname{4}
\expandafter\def\csname n@l.fable.lost\endcsname{39}
\expandafter\def\csname n@l.fable.other\endcsname{32}
\expandafter\def\csname n@l.fable.n\endcsname{17}
\expandafter\def\csname n@l.fable.near\endcsname{18}
\expandafter\def\csname n@l.fable.zero\endcsname{1}
\expandafter\def\csname n@l.fable.tn\endcsname{18}
\expandafter\def\csname n@l.fable.half\endcsname{9}
\expandafter\def\csname n@l.fable.full\endcsname{1}
\expandafter\def\csname n@l.fable.gap\endcsname{11}
\expandafter\def\csname n@l.fable.gap.p\endcsname{65}
\expandafter\def\csname n@l.fable.done\endcsname{2}
\expandafter\def\csname n@l.fable.done.p\endcsname{12}
\expandafter\def\csname n@l.fable.whole\endcsname{0}
\expandafter\def\csname n@l.fable.whole.p\endcsname{0}
\expandafter\def\csname n@l.fable.function\endcsname{0}
\expandafter\def\csname n@l.fable.function.p\endcsname{0}
\expandafter\def\csname n@l.fable.approach\endcsname{0}
\expandafter\def\csname n@l.fable.approach.p\endcsname{0}
\expandafter\def\csname n@l.fable.unknown\endcsname{4}
\expandafter\def\csname n@l.fable.unknown.p\endcsname{24}
\expandafter\def\csname n@l.fable.wrong\endcsname{13}
\expandafter\def\csname n@l.fable.mem\endcsname{44}
\expandafter\def\csname n@l.fable.unused\endcsname{5}
\expandafter\def\csname n@l.fable.tried\endcsname{37}
\expandafter\def\csname n@l.fable.knew\endcsname{4}
\expandafter\def\csname n@l.fable.w.circuits\endcsname{7}
\expandafter\def\csname n@l.fable.m.circuits\endcsname{67}
\expandafter\def\csname n@l.fable.w.physical\endcsname{7}
\expandafter\def\csname n@l.fable.m.physical\endcsname{43}
\expandafter\def\csname n@l.fable.w.tools\endcsname{23}
\expandafter\def\csname n@l.fable.m.tools\endcsname{18}
\expandafter\def\csname n@l.fable.w.protocol\endcsname{30}
\expandafter\def\csname n@l.fable.m.protocol\endcsname{50}
\expandafter\def\csname n@l.fable.w.other\endcsname{3}
\expandafter\def\csname n@l.fable.m.other\endcsname{50}
\expandafter\def\csname n@l.fable.diagno\endcsname{6}
\expandafter\def\csname n@l.fable.beats\endcsname{10}
\expandafter\def\csname n@l.fable.behind\endcsname{26}
\expandafter\def\csname n@l.fable.tcl\endcsname{12}
\expandafter\def\csname n@l.neon.lost\endcsname{62}
\expandafter\def\csname n@l.neon.other\endcsname{55}
\expandafter\def\csname n@l.neon.n\endcsname{53}
\expandafter\def\csname n@l.neon.near\endcsname{23}
\expandafter\def\csname n@l.neon.zero\endcsname{13}
\expandafter\def\csname n@l.neon.tn\endcsname{62}
\expandafter\def\csname n@l.neon.half\endcsname{32}
\expandafter\def\csname n@l.neon.full\endcsname{24}
\expandafter\def\csname n@l.neon.gap\endcsname{7}
\expandafter\def\csname n@l.neon.gap.p\endcsname{13}
\expandafter\def\csname n@l.neon.done\endcsname{23}
\expandafter\def\csname n@l.neon.done.p\endcsname{43}
\expandafter\def\csname n@l.neon.whole\endcsname{14}
\expandafter\def\csname n@l.neon.whole.p\endcsname{26}
\expandafter\def\csname n@l.neon.function\endcsname{0}
\expandafter\def\csname n@l.neon.function.p\endcsname{0}
\expandafter\def\csname n@l.neon.approach\endcsname{5}
\expandafter\def\csname n@l.neon.approach.p\endcsname{9}
\expandafter\def\csname n@l.neon.unknown\endcsname{4}
\expandafter\def\csname n@l.neon.unknown.p\endcsname{8}
\expandafter\def\csname n@l.neon.wrong\endcsname{15}
\expandafter\def\csname n@l.neon.mem\endcsname{43}
\expandafter\def\csname n@l.neon.unused\endcsname{5}
\expandafter\def\csname n@l.neon.tried\endcsname{37}
\expandafter\def\csname n@l.neon.knew\endcsname{4}
\expandafter\def\csname n@l.neon.w.circuits\endcsname{9}
\expandafter\def\csname n@l.neon.m.circuits\endcsname{72}
\expandafter\def\csname n@l.neon.w.tools\endcsname{26}
\expandafter\def\csname n@l.neon.m.tools\endcsname{11}
\expandafter\def\csname n@l.neon.w.physical\endcsname{9}
\expandafter\def\csname n@l.neon.m.physical\endcsname{39}
\expandafter\def\csname n@l.neon.w.other\endcsname{9}
\expandafter\def\csname n@l.neon.m.other\endcsname{47}
\expandafter\def\csname n@l.neon.w.protocol\endcsname{31}
\expandafter\def\csname n@l.neon.m.protocol\endcsname{45}
\expandafter\def\csname n@l.neon.diagno\endcsname{7}
\expandafter\def\csname n@l.neon.beats\endcsname{3}
\expandafter\def\csname n@l.neon.behind\endcsname{42}
\expandafter\def\csname n@l.neon.tcl\endcsname{36}
\expandafter\def\csname n@l.ds14.lost\endcsname{97}
\expandafter\def\csname n@l.ds14.other\endcsname{90}
\expandafter\def\csname n@l.ds14.n\endcsname{87}
\expandafter\def\csname n@l.ds14.near\endcsname{4}
\expandafter\def\csname n@l.ds14.zero\endcsname{48}
\expandafter\def\csname n@l.ds14.tn\endcsname{97}
\expandafter\def\csname n@l.ds14.half\endcsname{5}
\expandafter\def\csname n@l.ds14.full\endcsname{73}
\expandafter\def\csname n@l.ds14.gap\endcsname{32}
\expandafter\def\csname n@l.ds14.gap.p\endcsname{37}
\expandafter\def\csname n@l.ds14.done\endcsname{8}
\expandafter\def\csname n@l.ds14.done.p\endcsname{9}
\expandafter\def\csname n@l.ds14.whole\endcsname{35}
\expandafter\def\csname n@l.ds14.whole.p\endcsname{40}
\expandafter\def\csname n@l.ds14.function\endcsname{1}
\expandafter\def\csname n@l.ds14.function.p\endcsname{1}
\expandafter\def\csname n@l.ds14.approach\endcsname{2}
\expandafter\def\csname n@l.ds14.approach.p\endcsname{2}
\expandafter\def\csname n@l.ds14.unknown\endcsname{9}
\expandafter\def\csname n@l.ds14.unknown.p\endcsname{10}
\expandafter\def\csname n@l.ds14.wrong\endcsname{15}
\expandafter\def\csname n@l.ds14.mem\endcsname{33}
\expandafter\def\csname n@l.ds14.unused\endcsname{8}
\expandafter\def\csname n@l.ds14.tried\endcsname{44}
\expandafter\def\csname n@l.ds14.knew\endcsname{27}
\expandafter\def\csname n@l.ds14.w.circuits\endcsname{15}
\expandafter\def\csname n@l.ds14.m.circuits\endcsname{56}
\expandafter\def\csname n@l.ds14.w.protocol\endcsname{44}
\expandafter\def\csname n@l.ds14.m.protocol\endcsname{27}
\expandafter\def\csname n@l.ds14.w.tools\endcsname{20}
\expandafter\def\csname n@l.ds14.m.tools\endcsname{7}
\expandafter\def\csname n@l.ds14.w.physical\endcsname{5}
\expandafter\def\csname n@l.ds14.m.physical\endcsname{35}
\expandafter\def\csname n@l.ds14.w.other\endcsname{8}
\expandafter\def\csname n@l.ds14.m.other\endcsname{40}
\expandafter\def\csname n@l.ds14.diagno\endcsname{14}
\expandafter\def\csname n@l.ds14.beats\endcsname{1}
\expandafter\def\csname n@l.ds14.behind\endcsname{75}
\expandafter\def\csname n@l.ds14.tcl\endcsname{53}
\expandafter\def\csname n@l.ds17.lost\endcsname{116}
\expandafter\def\csname n@l.ds17.other\endcsname{109}
\expandafter\def\csname n@l.ds17.n\endcsname{87}
\expandafter\def\csname n@l.ds17.near\endcsname{4}
\expandafter\def\csname n@l.ds17.zero\endcsname{54}
\expandafter\def\csname n@l.ds17.tn\endcsname{116}
\expandafter\def\csname n@l.ds17.half\endcsname{58}
\expandafter\def\csname n@l.ds17.full\endcsname{23}
\expandafter\def\csname n@l.ds17.gap\endcsname{63}
\expandafter\def\csname n@l.ds17.gap.p\endcsname{72}
\expandafter\def\csname n@l.ds17.done\endcsname{1}
\expandafter\def\csname n@l.ds17.done.p\endcsname{1}
\expandafter\def\csname n@l.ds17.whole\endcsname{6}
\expandafter\def\csname n@l.ds17.whole.p\endcsname{7}
\expandafter\def\csname n@l.ds17.function\endcsname{8}
\expandafter\def\csname n@l.ds17.function.p\endcsname{9}
\expandafter\def\csname n@l.ds17.approach\endcsname{6}
\expandafter\def\csname n@l.ds17.approach.p\endcsname{7}
\expandafter\def\csname n@l.ds17.unknown\endcsname{3}
\expandafter\def\csname n@l.ds17.unknown.p\endcsname{3}
\expandafter\def\csname n@l.ds17.wrong\endcsname{25}
\expandafter\def\csname n@l.ds17.mem\endcsname{24}
\expandafter\def\csname n@l.ds17.unused\endcsname{12}
\expandafter\def\csname n@l.ds17.tried\endcsname{37}
\expandafter\def\csname n@l.ds17.knew\endcsname{68}
\expandafter\def\csname n@l.ds17.w.tools\endcsname{29}
\expandafter\def\csname n@l.ds17.m.tools\endcsname{8}
\expandafter\def\csname n@l.ds17.w.protocol\endcsname{39}
\expandafter\def\csname n@l.ds17.m.protocol\endcsname{21}
\expandafter\def\csname n@l.ds17.w.other\endcsname{23}
\expandafter\def\csname n@l.ds17.m.other\endcsname{37}
\expandafter\def\csname n@l.ds17.w.physical\endcsname{11}
\expandafter\def\csname n@l.ds17.m.physical\endcsname{27}
\expandafter\def\csname n@l.ds17.w.circuits\endcsname{29}
\expandafter\def\csname n@l.ds17.m.circuits\endcsname{36}
\expandafter\def\csname n@l.ds17.diagno\endcsname{25}
\expandafter\def\csname n@l.ds17.beats\endcsname{0}
\expandafter\def\csname n@l.ds17.behind\endcsname{93}
\expandafter\def\csname n@l.ds17.tcl\endcsname{38}
\expandafter\def\csname n@l.luna.lost\endcsname{121}
\expandafter\def\csname n@l.luna.other\endcsname{114}
\expandafter\def\csname n@l.luna.n\endcsname{87}
\expandafter\def\csname n@l.luna.near\endcsname{3}
\expandafter\def\csname n@l.luna.zero\endcsname{65}
\expandafter\def\csname n@l.luna.tn\endcsname{121}
\expandafter\def\csname n@l.luna.half\endcsname{113}
\expandafter\def\csname n@l.luna.full\endcsname{1}
\expandafter\def\csname n@l.luna.gap\endcsname{65}
\expandafter\def\csname n@l.luna.gap.p\endcsname{75}
\expandafter\def\csname n@l.luna.done\endcsname{3}
\expandafter\def\csname n@l.luna.done.p\endcsname{3}
\expandafter\def\csname n@l.luna.whole\endcsname{5}
\expandafter\def\csname n@l.luna.whole.p\endcsname{6}
\expandafter\def\csname n@l.luna.function\endcsname{7}
\expandafter\def\csname n@l.luna.function.p\endcsname{8}
\expandafter\def\csname n@l.luna.approach\endcsname{6}
\expandafter\def\csname n@l.luna.approach.p\endcsname{7}
\expandafter\def\csname n@l.luna.unknown\endcsname{1}
\expandafter\def\csname n@l.luna.unknown.p\endcsname{1}
\expandafter\def\csname n@l.luna.wrong\endcsname{24}
\expandafter\def\csname n@l.luna.mem\endcsname{32}
\expandafter\def\csname n@l.luna.unused\endcsname{11}
\expandafter\def\csname n@l.luna.tried\endcsname{29}
\expandafter\def\csname n@l.luna.knew\endcsname{66}
\expandafter\def\csname n@l.luna.w.protocol\endcsname{54}
\expandafter\def\csname n@l.luna.m.protocol\endcsname{32}
\expandafter\def\csname n@l.luna.w.circuits\endcsname{23}
\expandafter\def\csname n@l.luna.m.circuits\endcsname{46}
\expandafter\def\csname n@l.luna.w.tools\endcsname{28}
\expandafter\def\csname n@l.luna.m.tools\endcsname{15}
\expandafter\def\csname n@l.luna.w.physical\endcsname{13}
\expandafter\def\csname n@l.luna.m.physical\endcsname{36}
\expandafter\def\csname n@l.luna.w.other\endcsname{24}
\expandafter\def\csname n@l.luna.m.other\endcsname{50}
\expandafter\def\csname n@l.luna.diagno\endcsname{10}
\expandafter\def\csname n@l.luna.beats\endcsname{0}
\expandafter\def\csname n@l.luna.behind\endcsname{98}
\expandafter\def\csname n@l.luna.tcl\endcsname{12}
\expandafter\def\csname n@l.n\endcsname{390}
\expandafter\def\csname n@l.reasoning\endcsname{282}
\expandafter\def\csname n@l.both\endcsname{43}
\expandafter\def\csname n@l.unk\endcsname{65}
\expandafter\def\csname n@l.know\endcsname{8{,}504}
\expandafter\def\csname n@l.knowruns\endcsname{1062}
\expandafter\def\csname n@l.top\endcsname{133}
\expandafter\def\csname n@l.two\endcsname{127}
\expandafter\def\csname n@l.lib2\endcsname{9}
\expandafter\def\csname n@l.lib.f\endcsname{5}
\expandafter\def\csname n@lf.Digital.function\endcsname{8}
\expandafter\def\csname n@lf.Digital.timing\endcsname{10}
\expandafter\def\csname n@lf.Digital.area\endcsname{2}
\expandafter\def\csname n@lf.Digital.drc\endcsname{5}
\expandafter\def\csname n@lf.Digital.lvs\endcsname{4}
\expandafter\def\csname n@lf.Digital.format\endcsname{4}
\expandafter\def\csname n@lf.Digital.resource\endcsname{5}
\expandafter\def\csname n@lf.Digital.n\endcsname{18}
\expandafter\def\csname n@lf.Digital.endn\endcsname{15}
\expandafter\def\csname n@lf.Digital.e.gap\endcsname{5}
\expandafter\def\csname n@lf.Digital.e.done\endcsname{6}
\expandafter\def\csname n@lf.Digital.e.whole\endcsname{1}
\expandafter\def\csname n@lf.Digital.e.function\endcsname{0}
\expandafter\def\csname n@lf.Digital.e.approach\endcsname{1}
\expandafter\def\csname n@lf.Digital.e.unknown\endcsname{2}
\expandafter\def\csname n@lf.Layout.function\endcsname{0}
\expandafter\def\csname n@lf.Layout.timing\endcsname{9}
\expandafter\def\csname n@lf.Layout.area\endcsname{12}
\expandafter\def\csname n@lf.Layout.drc\endcsname{3}
\expandafter\def\csname n@lf.Layout.lvs\endcsname{6}
\expandafter\def\csname n@lf.Layout.format\endcsname{8}
\expandafter\def\csname n@lf.Layout.resource\endcsname{0}
\expandafter\def\csname n@lf.Layout.n\endcsname{29}
\expandafter\def\csname n@lf.Layout.endn\endcsname{25}
\expandafter\def\csname n@lf.Layout.e.gap\endcsname{18}
\expandafter\def\csname n@lf.Layout.e.done\endcsname{1}
\expandafter\def\csname n@lf.Layout.e.whole\endcsname{5}
\expandafter\def\csname n@lf.Layout.e.function\endcsname{1}
\expandafter\def\csname n@lf.Layout.e.approach\endcsname{0}
\expandafter\def\csname n@lf.Layout.e.unknown\endcsname{0}
\expandafter\def\csname n@lf.Analog.function\endcsname{47}
\expandafter\def\csname n@lf.Analog.timing\endcsname{0}
\expandafter\def\csname n@lf.Analog.area\endcsname{35}
\expandafter\def\csname n@lf.Analog.drc\endcsname{20}
\expandafter\def\csname n@lf.Analog.lvs\endcsname{34}
\expandafter\def\csname n@lf.Analog.format\endcsname{37}
\expandafter\def\csname n@lf.Analog.resource\endcsname{0}
\expandafter\def\csname n@lf.Analog.n\endcsname{67}
\expandafter\def\csname n@lf.Analog.endn\endcsname{59}
\expandafter\def\csname n@lf.Analog.e.gap\endcsname{27}
\expandafter\def\csname n@lf.Analog.e.done\endcsname{2}
\expandafter\def\csname n@lf.Analog.e.whole\endcsname{16}
\expandafter\def\csname n@lf.Analog.e.function\endcsname{12}
\expandafter\def\csname n@lf.Analog.e.approach\endcsname{1}
\expandafter\def\csname n@lf.Analog.e.unknown\endcsname{1}
\expandafter\def\csname n@lf.Processors.function\endcsname{23}
\expandafter\def\csname n@lf.Processors.timing\endcsname{28}
\expandafter\def\csname n@lf.Processors.area\endcsname{3}
\expandafter\def\csname n@lf.Processors.drc\endcsname{0}
\expandafter\def\csname n@lf.Processors.lvs\endcsname{0}
\expandafter\def\csname n@lf.Processors.format\endcsname{5}
\expandafter\def\csname n@lf.Processors.resource\endcsname{15}
\expandafter\def\csname n@lf.Processors.n\endcsname{43}
\expandafter\def\csname n@lf.Processors.endn\endcsname{22}
\expandafter\def\csname n@lf.Processors.e.gap\endcsname{8}
\expandafter\def\csname n@lf.Processors.e.done\endcsname{2}
\expandafter\def\csname n@lf.Processors.e.whole\endcsname{3}
\expandafter\def\csname n@lf.Processors.e.function\endcsname{0}
\expandafter\def\csname n@lf.Processors.e.approach\endcsname{7}
\expandafter\def\csname n@lf.Processors.e.unknown\endcsname{2}
\expandafter\def\csname n@lf.Verification.function\endcsname{6}
\expandafter\def\csname n@lf.Verification.timing\endcsname{0}
\expandafter\def\csname n@lf.Verification.area\endcsname{0}
\expandafter\def\csname n@lf.Verification.drc\endcsname{0}
\expandafter\def\csname n@lf.Verification.lvs\endcsname{0}
\expandafter\def\csname n@lf.Verification.format\endcsname{0}
\expandafter\def\csname n@lf.Verification.resource\endcsname{0}
\expandafter\def\csname n@lf.Verification.n\endcsname{6}
\expandafter\def\csname n@lf.Verification.endn\endcsname{5}
\expandafter\def\csname n@lf.Verification.e.gap\endcsname{2}
\expandafter\def\csname n@lf.Verification.e.done\endcsname{2}
\expandafter\def\csname n@lf.Verification.e.whole\endcsname{0}
\expandafter\def\csname n@lf.Verification.e.function\endcsname{0}
\expandafter\def\csname n@lf.Verification.e.approach\endcsname{0}
\expandafter\def\csname n@lf.Verification.e.unknown\endcsname{1}
\expandafter\def\csname n@lf.FPGA.function\endcsname{6}
\expandafter\def\csname n@lf.FPGA.timing\endcsname{2}
\expandafter\def\csname n@lf.FPGA.area\endcsname{2}
\expandafter\def\csname n@lf.FPGA.drc\endcsname{1}
\expandafter\def\csname n@lf.FPGA.lvs\endcsname{2}
\expandafter\def\csname n@lf.FPGA.format\endcsname{10}
\expandafter\def\csname n@lf.FPGA.resource\endcsname{0}
\expandafter\def\csname n@lf.FPGA.n\endcsname{14}
\expandafter\def\csname n@lf.FPGA.endn\endcsname{9}
\expandafter\def\csname n@lf.FPGA.e.gap\endcsname{1}
\expandafter\def\csname n@lf.FPGA.e.done\endcsname{3}
\expandafter\def\csname n@lf.FPGA.e.whole\endcsname{0}
\expandafter\def\csname n@lf.FPGA.e.function\endcsname{0}
\expandafter\def\csname n@lf.FPGA.e.approach\endcsname{2}
\expandafter\def\csname n@lf.FPGA.e.unknown\endcsname{3}
\expandafter\def\csname n@lf.Memories.function\endcsname{13}
\expandafter\def\csname n@lf.Memories.timing\endcsname{5}
\expandafter\def\csname n@lf.Memories.area\endcsname{5}
\expandafter\def\csname n@lf.Memories.drc\endcsname{12}
\expandafter\def\csname n@lf.Memories.lvs\endcsname{6}
\expandafter\def\csname n@lf.Memories.format\endcsname{26}
\expandafter\def\csname n@lf.Memories.resource\endcsname{0}
\expandafter\def\csname n@lf.Memories.n\endcsname{32}
\expandafter\def\csname n@lf.Memories.endn\endcsname{30}
\expandafter\def\csname n@lf.Memories.e.gap\endcsname{15}
\expandafter\def\csname n@lf.Memories.e.done\endcsname{1}
\expandafter\def\csname n@lf.Memories.e.whole\endcsname{7}
\expandafter\def\csname n@lf.Memories.e.function\endcsname{2}
\expandafter\def\csname n@lf.Memories.e.approach\endcsname{0}
\expandafter\def\csname n@lf.Memories.e.unknown\endcsname{5}
\expandafter\def\csname n@lf.Queues.function\endcsname{5}
\expandafter\def\csname n@lf.Queues.timing\endcsname{13}
\expandafter\def\csname n@lf.Queues.area\endcsname{17}
\expandafter\def\csname n@lf.Queues.drc\endcsname{0}
\expandafter\def\csname n@lf.Queues.lvs\endcsname{0}
\expandafter\def\csname n@lf.Queues.format\endcsname{3}
\expandafter\def\csname n@lf.Queues.resource\endcsname{0}
\expandafter\def\csname n@lf.Queues.n\endcsname{20}
\expandafter\def\csname n@lf.Queues.endn\endcsname{20}
\expandafter\def\csname n@lf.Queues.e.gap\endcsname{8}
\expandafter\def\csname n@lf.Queues.e.done\endcsname{4}
\expandafter\def\csname n@lf.Queues.e.whole\endcsname{6}
\expandafter\def\csname n@lf.Queues.e.function\endcsname{0}
\expandafter\def\csname n@lf.Queues.e.approach\endcsname{0}
\expandafter\def\csname n@lf.Queues.e.unknown\endcsname{2}
\expandafter\def\csname n@lf.Arithmetic.function\endcsname{2}
\expandafter\def\csname n@lf.Arithmetic.timing\endcsname{53}
\expandafter\def\csname n@lf.Arithmetic.area\endcsname{43}
\expandafter\def\csname n@lf.Arithmetic.drc\endcsname{0}
\expandafter\def\csname n@lf.Arithmetic.lvs\endcsname{1}
\expandafter\def\csname n@lf.Arithmetic.format\endcsname{5}
\expandafter\def\csname n@lf.Arithmetic.resource\endcsname{0}
\expandafter\def\csname n@lf.Arithmetic.n\endcsname{63}
\expandafter\def\csname n@lf.Arithmetic.endn\endcsname{54}
\expandafter\def\csname n@lf.Arithmetic.e.gap\endcsname{34}
\expandafter\def\csname n@lf.Arithmetic.e.done\endcsname{8}
\expandafter\def\csname n@lf.Arithmetic.e.whole\endcsname{1}
\expandafter\def\csname n@lf.Arithmetic.e.function\endcsname{0}
\expandafter\def\csname n@lf.Arithmetic.e.approach\endcsname{1}
\expandafter\def\csname n@lf.Arithmetic.e.unknown\endcsname{10}
\expandafter\def\csname n@lf.Interface.function\endcsname{26}
\expandafter\def\csname n@lf.Interface.timing\endcsname{16}
\expandafter\def\csname n@lf.Interface.area\endcsname{0}
\expandafter\def\csname n@lf.Interface.drc\endcsname{0}
\expandafter\def\csname n@lf.Interface.lvs\endcsname{0}
\expandafter\def\csname n@lf.Interface.format\endcsname{6}
\expandafter\def\csname n@lf.Interface.resource\endcsname{7}
\expandafter\def\csname n@lf.Interface.n\endcsname{32}
\expandafter\def\csname n@lf.Interface.endn\endcsname{23}
\expandafter\def\csname n@lf.Interface.e.gap\endcsname{14}
\expandafter\def\csname n@lf.Interface.e.done\endcsname{3}
\expandafter\def\csname n@lf.Interface.e.whole\endcsname{2}
\expandafter\def\csname n@lf.Interface.e.function\endcsname{0}
\expandafter\def\csname n@lf.Interface.e.approach\endcsname{3}
\expandafter\def\csname n@lf.Interface.e.unknown\endcsname{1}
\expandafter\def\csname n@lf.Cell.function\endcsname{28}
\expandafter\def\csname n@lf.Cell.timing\endcsname{14}
\expandafter\def\csname n@lf.Cell.area\endcsname{10}
\expandafter\def\csname n@lf.Cell.drc\endcsname{24}
\expandafter\def\csname n@lf.Cell.lvs\endcsname{4}
\expandafter\def\csname n@lf.Cell.format\endcsname{35}
\expandafter\def\csname n@lf.Cell.resource\endcsname{0}
\expandafter\def\csname n@lf.Cell.n\endcsname{61}
\expandafter\def\csname n@lf.Cell.endn\endcsname{44}
\expandafter\def\csname n@lf.Cell.e.gap\endcsname{20}
\expandafter\def\csname n@lf.Cell.e.done\endcsname{7}
\expandafter\def\csname n@lf.Cell.e.whole\endcsname{8}
\expandafter\def\csname n@lf.Cell.e.function\endcsname{2}
\expandafter\def\csname n@lf.Cell.e.approach\endcsname{3}
\expandafter\def\csname n@lf.Cell.e.unknown\endcsname{4}
\expandafter\def\csname n@lf.Process.function\endcsname{2}
\expandafter\def\csname n@lf.Process.timing\endcsname{39}
\expandafter\def\csname n@lf.Process.area\endcsname{2}
\expandafter\def\csname n@lf.Process.drc\endcsname{19}
\expandafter\def\csname n@lf.Process.lvs\endcsname{5}
\expandafter\def\csname n@lf.Process.format\endcsname{21}
\expandafter\def\csname n@lf.Process.resource\endcsname{0}
\expandafter\def\csname n@lf.Process.n\endcsname{57}
\expandafter\def\csname n@lf.Process.endn\endcsname{35}
\expandafter\def\csname n@lf.Process.e.gap\endcsname{17}
\expandafter\def\csname n@lf.Process.e.done\endcsname{6}
\expandafter\def\csname n@lf.Process.e.whole\endcsname{4}
\expandafter\def\csname n@lf.Process.e.function\endcsname{0}
\expandafter\def\csname n@lf.Process.e.approach\endcsname{1}
\expandafter\def\csname n@lf.Process.e.unknown\endcsname{7}
\expandafter\def\csname n@lf.Design.function\endcsname{8}
\expandafter\def\csname n@lf.Design.timing\endcsname{4}
\expandafter\def\csname n@lf.Design.area\endcsname{1}
\expandafter\def\csname n@lf.Design.drc\endcsname{13}
\expandafter\def\csname n@lf.Design.lvs\endcsname{9}
\expandafter\def\csname n@lf.Design.format\endcsname{13}
\expandafter\def\csname n@lf.Design.resource\endcsname{0}
\expandafter\def\csname n@lf.Design.n\endcsname{27}
\expandafter\def\csname n@lf.Design.endn\endcsname{24}
\expandafter\def\csname n@lf.Design.e.gap\endcsname{11}
\expandafter\def\csname n@lf.Design.e.done\endcsname{2}
\expandafter\def\csname n@lf.Design.e.whole\endcsname{5}
\expandafter\def\csname n@lf.Design.e.function\endcsname{0}
\expandafter\def\csname n@lf.Design.e.approach\endcsname{0}
\expandafter\def\csname n@lf.Design.e.unknown\endcsname{6}
\expandafter\def\csname n@lf.Accelerators.function\endcsname{21}
\expandafter\def\csname n@lf.Accelerators.timing\endcsname{24}
\expandafter\def\csname n@lf.Accelerators.area\endcsname{7}
\expandafter\def\csname n@lf.Accelerators.drc\endcsname{1}
\expandafter\def\csname n@lf.Accelerators.lvs\endcsname{0}
\expandafter\def\csname n@lf.Accelerators.format\endcsname{12}
\expandafter\def\csname n@lf.Accelerators.resource\endcsname{16}
\expandafter\def\csname n@lf.Accelerators.n\endcsname{38}
\expandafter\def\csname n@lf.Accelerators.endn\endcsname{25}
\expandafter\def\csname n@lf.Accelerators.e.gap\endcsname{16}
\expandafter\def\csname n@lf.Accelerators.e.done\endcsname{0}
\expandafter\def\csname n@lf.Accelerators.e.whole\endcsname{3}
\expandafter\def\csname n@lf.Accelerators.e.function\endcsname{2}
\expandafter\def\csname n@lf.Accelerators.e.approach\endcsname{3}
\expandafter\def\csname n@lf.Accelerators.e.unknown\endcsname{1}
\newcommand{\N}[1]{\ifcsname n@#1\endcsname\csname n@#1\endcsname\else\PackageError{AgentEDA}{Unknown number #1}{}\fi}
\newcommand{\partlabel}[1]{\textsf{\textbf{#1}}}
\newcommand{\nextpage}{\clearpage}
\begin{document}
\thispagestyle{empty}
\begingroup
\setlength{\parskip}{0pt}
{\sffamily\fontsize{10}{12}\selectfont\bfseries\color{sea}ELECTRONIC DESIGN AUTOMATION\par}
\vspace{9pt}
{\fontsize{30}{32}\selectfont\bfseries AgentEDA-Bench\par}
\vspace{5pt}
{\fontsize{20}{22}\selectfont\bfseries Evaluating the Professional Knowledge and Reasoning\\
of AI Agents in Chip Design\par}
\vspace{12pt}
{\sffamily\fontsize{10.95}{14}\selectfont\bfseries Hejia Geng$^{1*\dagger}$\quad Yimin Gu$^{2*}$\quad Congxing Cai$^{1}$\quad Roger Luo$^{1}$\par}
\vspace{5pt}
{\sffamily\small\color{slate}$^{1}$Embedding Labs\quad $^{2}$The University of Tokyo\quad $^{*}$Equal contribution\par
$^{\dagger}$Correspondence to Hejia Geng\enspace\href{mailto:hejia@embedding.studio}{hejia@embedding.studio}\par}
\endgroup
\vspace{4pt}
{\color{mist}\rule{\linewidth}{.7pt}}\par
\begin{abstract}
A circuit generator can compute every output correctly yet fail timing at a single width.
AgentEDA-Bench evaluates eight systems on 140 hardware and design automation tasks, with 19 to 117 passes.
Four systems produced correct logic on all 181 hidden configurations of 14 generators.
Adding timing and area limits left 11 acceptable generators for each of three systems and four for the fourth.
Across 786 run logs, a model attributed correct recall to 59\% of design principles and 7\% of tool or process details.
On tasks a peer passed, a separate review left 37 of 76 failures by the leading four unresolved.
\iftrue
The tests also separate systems with similar totals. Astra 6.2 and Fable 5.2
differed by two passes overall, yet their verdicts differed on 40 tasks.
One hundred tasks were selected for difficulty using earlier results.
We report this subset separately and distinguish measured failures from
interpretations of the decisions leading up to them.
\fi
\end{abstract}
\vspace{9pt}
\noindent\begin{minipage}{\linewidth}
\centering\captionsetup{hypcap=false}
\includegraphics[width=\linewidth]{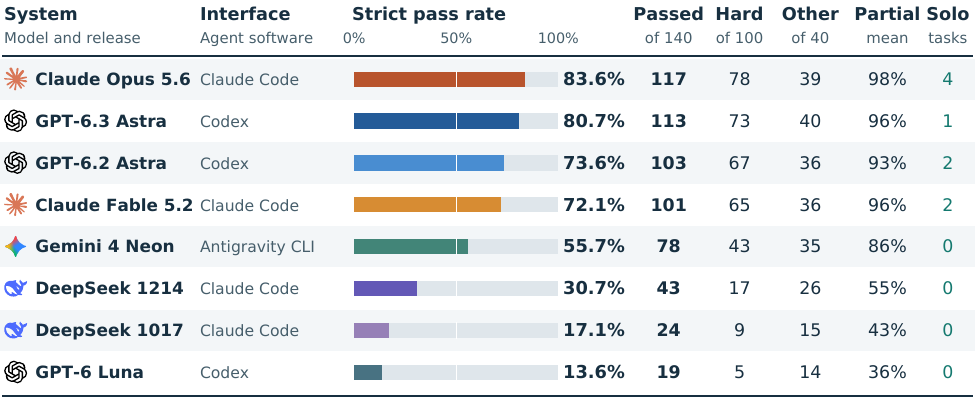}
\captionof{figure}{\textbf{Strict pass rates on 140 tasks.}
A pass requires every mandatory check. The hard set was selected using earlier results.
The other 40 tasks include six later layout shrinks. Partial is the mean task-specific
score, expressed as a percentage. Solo counts tasks passed by just one system.
DeepSeek 1214 and 1017 denote releases of V4.1 Flash. Fable includes 42 earlier runs.}
\label{fig:landing}
\end{minipage}
\clearpage
\section{Introduction}
\label{sec:intro}
A processor designer instantiates a multiplier at a new width.
A second engineer maps a controller to a library of gates.
Both rely on work tested in a different setting.
What does a successful demonstration tell the next engineer?

\iftrue\fi

A circuit is judged on the inputs it receives. A generator is judged
on the circuits it produces across its advertised range. A gate library
must work in designs its author has never seen. One failure can matter
even when the average score is high.

\textbf{AgentEDA-Bench} compares eight systems on 140 hardware and
electronic design automation (EDA) tasks (Figure~\ref{fig:landing}).
We hold submissions fixed and vary the tests. We then ask where systems
disagree and what the logs reveal about the knowledge and decisions
behind those disagreements.
\iftrue\fi
\iftrue
\section{What the verifier tests}\label{sec:build}
\begin{figure*}[!ht]
\centering
\includegraphics[width=\linewidth]{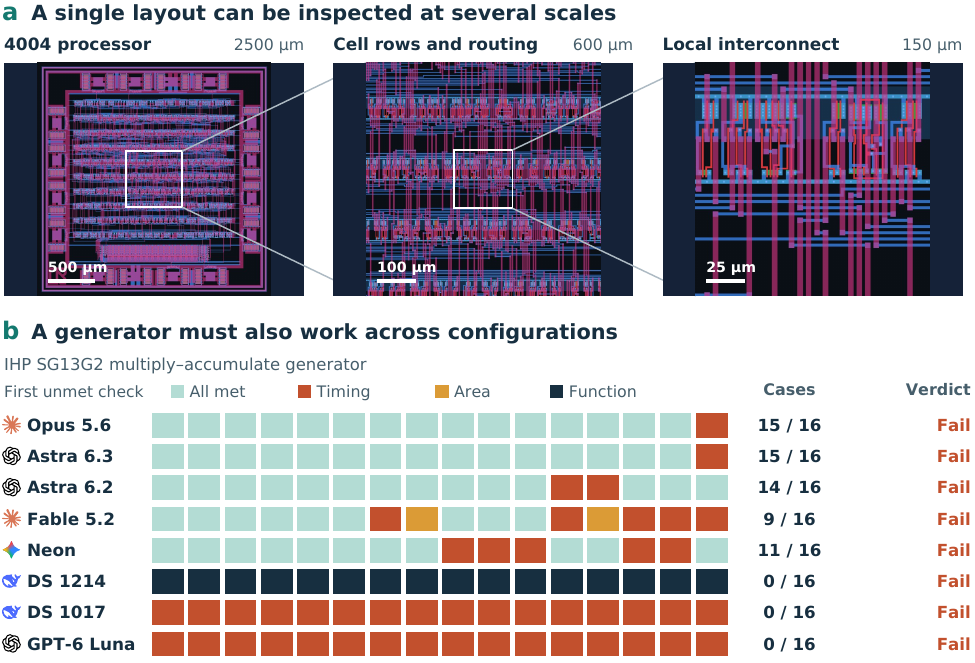}
\caption{\textbf{Two units of evaluation.}
\partlabel{a}, Opus 5.6's 4004 layout at three scales. Boxes mark the next view.
\partlabel{b}, A separate multiply--accumulate generator task. Columns align the same
hidden case across systems. Colour gives the first miss in the order function, timing, area.}
\label{fig:example}
\end{figure*}
\paragraph{One missed configuration.}
\label{sec:told}
Figure~\ref{fig:example}b follows a generator for the IHP SG13G2
process. The agent receives four public examples and five hours.
Astra 6.3 reported seven successful tests of its own.
The submitted program passed 111 of 112 verifier checks.
All sixteen circuits computed the correct result and met their area
limits. In one circuit, a signal arrived 5\,ps late in a 1.14\,ns cycle.
A uniform sample of four configurations would miss that violation
with probability $12/16$.

\fi
\nextpage
\iftrue\fi
\label{sec:domains}\label{sec:tasks}
\iftrue\begin{figure}[!ht]
\centering
\includegraphics[width=\linewidth]{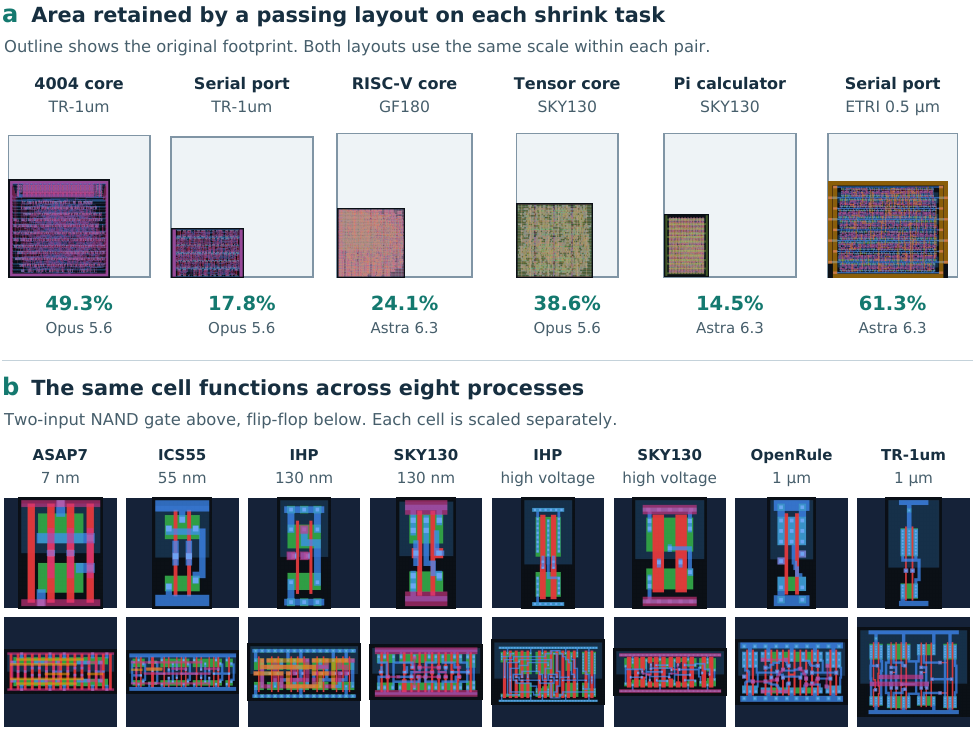}
\caption{\textbf{What changes when a design moves to a different setting.}
\partlabel{a}, Six layout tasks require a smaller footprint. Each percentage is the area of one
passing submission divided by the original area, using the two bounding rectangles.
\partlabel{b}, The same two cell functions are shown across eight process variants.
Images show submitted layouts. Layer colours follow the same convention throughout.}
\label{fig:layouts}
\end{figure}\fi
\paragraph{Artifacts and cases.}
A task specifies the deliverable, the engineering tools, the limits and
a small set of examples. The agent may generate its own tests and inspect
tool reports. After the run, an independent verifier collects the declared files
and applies the published rules to additional cases. The agent receives
no feedback from these checks. A case can be an input to a circuit,
a configuration of a generator or an entire design passed through a tool.

The benchmark covers 58 chip designs, 37 circuit generators,
14 process ports, ten cell libraries, nine design tools and twelve
accelerator tasks. The distinction between families follows what the
engineer delivers. A process port adapts an implementation flow
to a new fabrication process \citep{platform,librelane}.
A library must supply compatible physical and timing views of its cells.
Figure~\ref{fig:layouts} shows examples. Appendix~\ref{app:tasklist} lists each task.
\label{sec:platform}

\iftrue\fi
\paragraph{Controls.}
\label{sec:controls}
Task builders test reference implementations and introduce known
defects to check the verifier. For a place-and-route tool, a reference
passes all 72 checks. Replacing a NAND gate with an AND gate leaves
the layout consistent with its own netlist but breaks equivalence to
the requested circuit. The verifier detects the change. \iftrue\fi{} Controls vary by task (Appendix~\ref{app:more}). An earlier Fable solution on SKY130
informed the reference for the IHP generator, so results across
processes can be correlated.
\nextpage
\section{Evaluation protocol}
\label{sec:evaluation}
\paragraph{Systems and evidence.}
We evaluate a model together with its interface and reasoning effort.
Opus 5.6 and Fable 5.2 used Claude Code at medium effort.
The two DeepSeek releases used the same interface at high effort.
Astra 6.3, Astra 6.2 and Luna used Codex at high effort. Gemini 4 Neon
used Antigravity CLI at high effort. Time limits range from 40 minutes to
eight hours, with a median of five hours.
Of 1,120 final verdicts, 1,078 came from Harbor \citep{harbor}.
The other 42 are earlier Fable results without recorded runtimes or
usable logs (Appendix~\ref{app:provenance}).

\paragraph{Task selection.}
The initial inventory contained 143 tasks. Nine were excluded because
of access restrictions or incomplete coverage. Six layout shrink tasks
were added, yielding 140 tasks with a verdict for every system.
Earlier outcomes, including those of Astra and Fable, informed the
choice of a 100-task hard subset. This selection may favour systems
evaluated later. We give separate counts for both subsets and for
the 98 tasks with Harbor results for all eight systems.

\iftrue\fi
\paragraph{Strict and partial scores.}
For each task a system passes only if all mandatory requirements hold.
The partial score uses the task's own rule, usually a fraction of
checks or cases passed. Some tasks award no credit for later checks
after an early failure. A partial score of 0.95 therefore describes the
fraction of credit earned under that rule. It gives no common measure
of physical distance to a limit.

\iftrue
\begin{table}[!ht]
\centering
\caption{\textbf{Evidence available for each comparison.}
The same submission can contribute to several analyses. The leading four
are Opus 5.6, Astra 6.3, Astra 6.2 and Fable 5.2.}
\label{tab:pop}
\small
\begin{tabular*}{\linewidth}{@{\extracolsep{\fill}}llr@{}}
\toprule
Comparison & Systems & Observations\\
\midrule
Final verdicts & All eight & 1,120 submissions\\
Shared Harbor results & All eight & 98 tasks each\\
Physical checks & All eight & 181 configurations each\\
Failure margins & Leading four & \N{near.n} failed submissions\\
\midrule
Run histories & Six & \N{pop.logs} logs\\
Technical knowledge & Six & \N{i.n} labelled items\\
Comparative failures & Six & \N{i.v.six.n} runs\\
Expanded failure analysis & All eight & \N{l.n} runs\\
\bottomrule
\end{tabular*}
\end{table}
\fi

\paragraph{Comparisons on fixed artifacts.}
Fourteen generator tasks have comparable functional, timing and area
records for all eight systems. They cover 181 configurations across
seven circuit types and four processes, with 7 to 17 cases per task
(Appendix~\ref{app:selection}). We vary the tests applied to these
submissions without allowing additional development. This isolates the
effect of coverage for the artifacts in hand.

\paragraph{Evidence from actions.}
The primary log analysis covers the leading four systems, Neon and
DeepSeek 1214. We exclude two tasks with restricted process data
and account for missing logs, leaving \N{pop.logs} runs.
We analyse the two remaining systems separately when comparing failure
profiles. Appendix~\ref{app:labels} describes how the annotations were
made and checked.
\nextpage
\section{What changes when the test expands?}
\label{sec:coverage}\label{sec:usable}\label{sec:results}
\iftrue\begin{figure*}[!t]
\centering
\includegraphics[width=\linewidth]{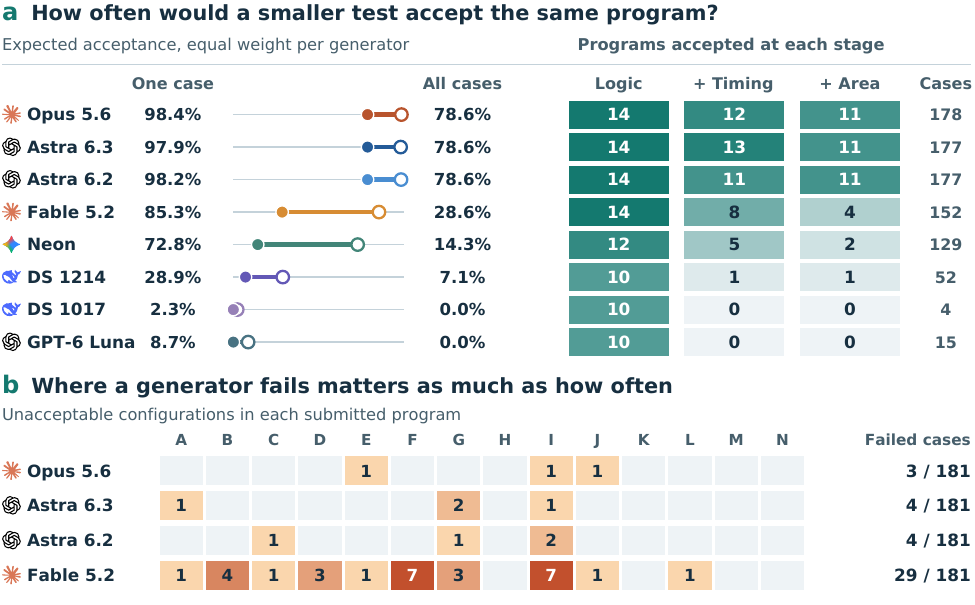}
\caption{\textbf{Changing the test while holding the submitted programs fixed.}
\partlabel{a}, Open circles show expected acceptance for one uniformly sampled
case per generator. Filled circles use all cases. The right block adds timing and area to functional checks. The last column counts passing configurations out of 181.
\partlabel{b}, Each column represents one generator in the order of
Appendix Table~\ref{tab:pairs}. Numbers count failed configurations.
Blank cells have zero failures.}
\label{fig:evaluation}
\end{figure*}\fi
\paragraph{Circuits and programs.}
For task $t$, let $b_{tc}$ indicate success on case $c$. The fraction of working circuits and the verdict on the generator are
\begin{equation}
 q_t=\frac{1}{N_t}\sum_{c=1}^{N_t} b_{tc},
 \qquad g_t=\prod_{c=1}^{N_t} b_{tc}.
 \label{eq:strict}
\end{equation}
If $m_t$ of $N_t$ circuits pass, the probability that $k$ cases sampled
uniformly without replacement all pass is
\begin{equation}
 P_t(k)=\binom{m_t}{k}\Big/\binom{N_t}{k}.
 \label{eq:sample}
\end{equation}
Weighting all 14 generators equally, one case accepts \N{P1.opus}\% for Opus 5.6 and \N{P1.fable}\%
for Fable 5.2. Testing every case yields \N{Pall.opus}\% and
\N{Pall.fable}\%. The gap grows from 13.1 to 50.0 percentage points
(Figure~\ref{fig:evaluation}a).

\iftrue\fi
\paragraph{Why a small sample misses failures.}
Opus produced 178 acceptable circuits out of 181. Its three misses
fell on three separate generators. Fable produced 152 acceptable
circuits. Five of the ten generators it lost failed on just one
configuration each (Figure~\ref{fig:evaluation}b).
Testing seven of twelve cases misses a single failure with probability $5/12$.

\iftrue\fi
\paragraph{Which checks matter?}
All four leading systems produced correct logic on all 181 cases.
Requiring setup and hold timing reduced the number of accepted generators
to 12, 13, 11 and eight for Opus, Astra 6.3, Astra 6.2 and Fable,
respectively. Area reduced these counts to 11, 11, 11 and four.
DeepSeek 1017 led 1214 on logic (146 versus 129 circuits) but trailed on all checks (four versus 52, Appendix Table~\ref{tab:stages}).

\nextpage
\subsection{Does a passing example predict downstream use?}
\label{sec:downstream}
\iftrue
\begin{table}[!ht]
\centering
\caption{\textbf{Reuse on GF180.} Public counts checks on one circuit.
Unseen counts designs passing all twelve checks. Library totals include
301 additional cell checks.}
\label{tab:downstream}
\small
\setlength{\tabcolsep}{2.4pt}
\begin{tabular*}{\linewidth}{@{\extracolsep{\fill}}llrrr@{}}
\toprule
Task & System & Public & Unseen & Total\\
\midrule
Port & Opus 5.6 & 12/12 & 7/7 & 96/96 \\
Port & Astra 6.3 & 12/12 & 3/7 & 90/96 \\
Port & Astra 6.2 & 12/12 & 5/7 & 94/96 \\
Port & Gemini Neon & 11/12 & 4/7 & 92/96 \\
Library & Opus 5.6 & 12/12 & 3/4 & 349/361 \\
Library & Astra 6.3 & 12/12 & 3/4 & 360/361 \\
Library & Astra 6.2 & 12/12 & 2/4 & 359/361 \\
Library & Gemini Neon & 12/12 & 3/4 & 359/361 \\
\bottomrule
\end{tabular*}
\end{table}
\fi
A passing public example can coexist with a downstream failure. On the GF180 process
port, Opus and both Astra versions passed all twelve checks on the
public greatest common divisor circuit. Opus passed all seven unseen
designs, Astra 6.3 passed three and Astra 6.2 passed five
(Table~\ref{tab:downstream}).

All four libraries in the comparison passed 301 checks on their
cells and all twelve public circuit checks. Every library failed on
at least one unseen design. Astra 6.3 met 360 of 361 requirements.
A single unsatisfied condition changed the verdict. The practical
consequence depends on which design a user intends to build.

\iftrue
\begin{figure}[!ht]
\centering\includegraphics[width=\linewidth]{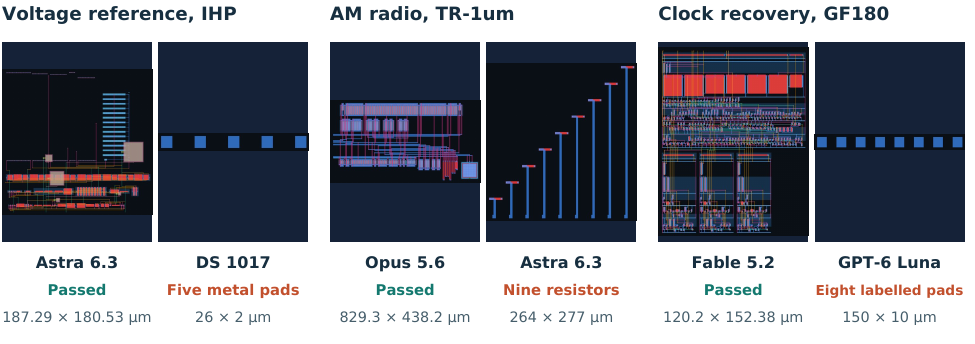}
\caption{\textbf{A layout file can exist even when the circuit is missing.}
Each pair shows a passing submission and an incomplete one for the same task.
Footprint dimensions are in micrometres. Each image has its own scale.}
\label{fig:hollow}
\end{figure}
\paragraph{A different failure at the same score.}
An unsuccessful submission can be almost complete or lack the
intended circuit entirely. Figure~\ref{fig:hollow} pairs three passing
layouts with submissions that preserve only a few physical elements.
For an analog-to-digital converter, three unsuccessful submissions
obeyed the layout rules and matched their own netlists.
One contained just a diode and pads. Simulation exposed the missing
behaviour (Appendix Figure~\ref{fig:adc}).
\fi

\nextpage
\subsection{Following a timing miss through a design flow}
\iftrue\fi
\iftrue\begin{figure*}[!t]
\centering
\includegraphics[width=\textwidth]{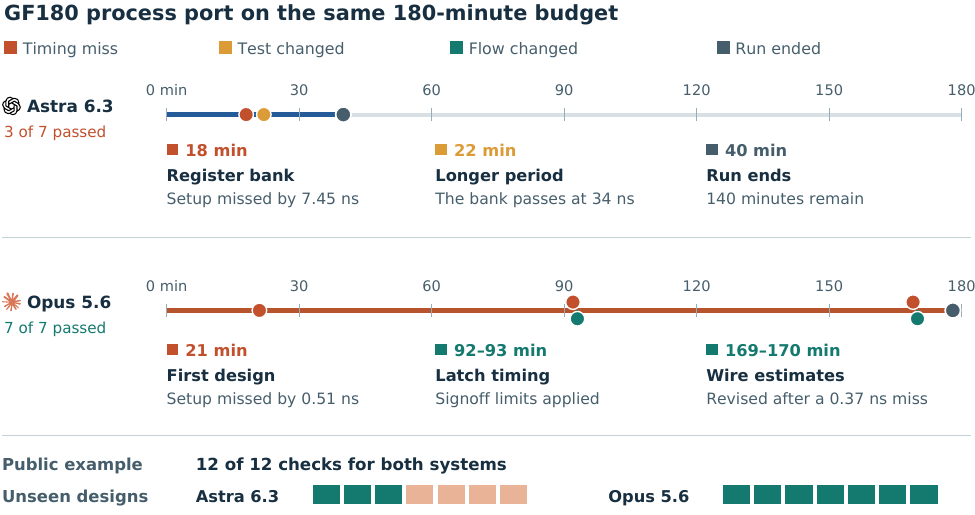}
\caption{\textbf{Two responses to a miss.} Porting a design flow to GF180, with 180 minutes allowed. Markers give elapsed time in the logs. The grey line shows the full budget. The blocks below count unseen designs passed (teal) and missed (orange), without implying a design order.}
\label{fig:case}
\end{figure*}\fi
The GF180 port provides a paired example. Opus and Astra 6.3
both built additional test designs. Both encountered a setup
violation and tried a longer clock period. What happened next
differed (Figure~\ref{fig:case}).

Astra 6.3 saw a register bank miss its initial timing constraint by
7.45\,ns. The bank passed with a 34\,ns period. The run ended after
40 of 180 minutes. The final report gave the slack at the new period.
On four of the seven unseen designs the submitted flow missed setup.
On two of those four, its own timing report showed no miss.

Opus observed a miss of 8.97\,ns on a design with latches. It traced
the discrepancy to a difference between the router's timing allowance
and the signoff check. It changed the timing files to reflect the
latter and later revised its wire estimates after a larger design missed
timing. The run ended after 178 minutes and the flow passed all seven
unseen designs.

Both submissions passed the public example. The comparison
cannot isolate the effect of the extra time or of a particular correction.

\iftrue
\paragraph{Checking a proposed repair.}
A test can become easier for two different reasons. A user may
deliberately narrow the intended use of a design, or a test may
simply cease to represent the original requirement. The report needs
to preserve both the first result and the condition under which a
subsequent check passed. Without that pair, a reader cannot tell which
requirement has been verified.
\fi
\nextpage
\section{Loss analysis by system}
\label{sec:loss}
\iftrue\begin{figure*}[!t]
\centering\includegraphics[width=\linewidth]{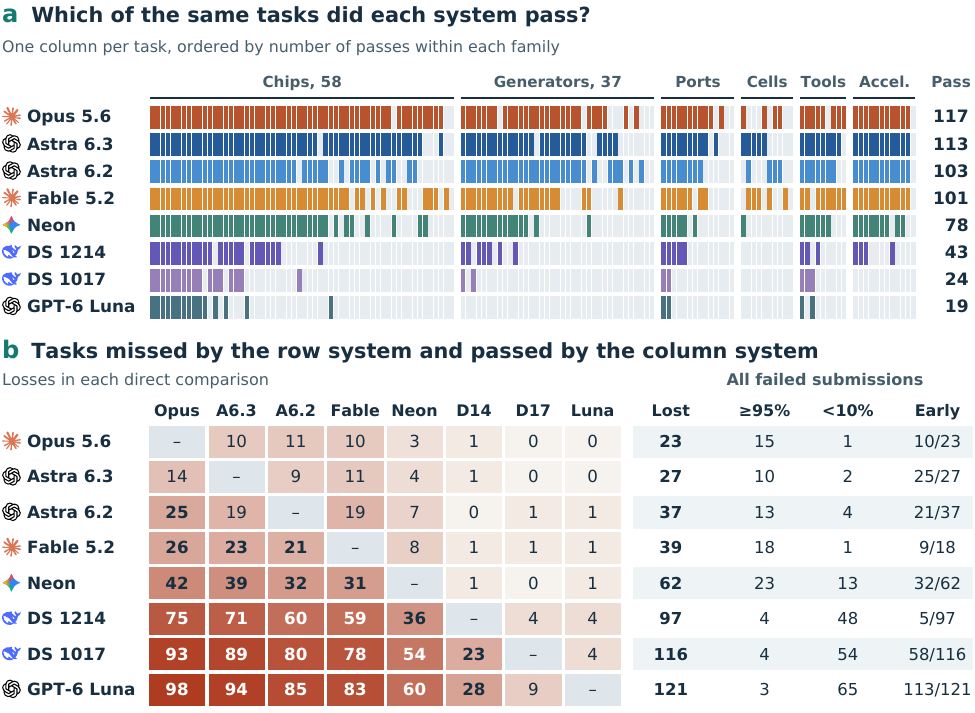}
\caption{\textbf{Similar pass counts can conceal different strengths.}
\partlabel{a}, Coloured cells mark passes on 140 tasks grouped into six families.
\partlabel{b}, Each entry counts tasks missed by the row system and passed
by the column system. D14 and D17 denote DeepSeek 1214 and 1017.
The right block counts all failures, high and low partial scores among
them and failures ending before half the budget, over failures with recorded times.}
\label{fig:overlap}
\end{figure*}\fi
\paragraph{One task at a time.}
Of 1,120 submissions across eight systems, 598 passed.
At least one system passed 133 tasks. Nine had a single successful
system and seven had none (Figure~\ref{fig:overlap}a).
All seven were in the hard subset, where the leading four passed
65 to 78 tasks. On the remaining 40, they passed 36 to 40.
Those 40 tasks still separated DeepSeek 1214, with 26 passes,
from DeepSeek 1017 and Luna, with 15 and 14.

Let $P_i$ be the set of tasks passed by system $i$.
A directed loss $L_{ij}=|P_j\setminus P_i|$ counts an observed
disagreement. A task can appear in several pairwise comparisons.
The difference $L_{ji}-L_{ij}$ gives the pass-count advantage of
$i$, whereas the sum counts all tasks on which the pair differs
(Figure~\ref{fig:overlap}b).

\iftrue\fi
\paragraph{Opus and Astra 6.3.}
Opus passed 14 tasks that Astra missed, and Astra passed ten that
Opus missed. The four-task lead corresponds to 2.9 percentage points,
with a paired 95\% bootstrap interval over tasks of $[-4,9]$ points.
Both passed 90 of the 98 tasks with a common Harbor record.
Of 23 Opus failures, 15 earned at least 95\% partial credit.
Astra 6.3 ended 25 of 27 failures before half its time budget.
Early completion alone is ambiguous. Its passing runs used a
median of just 8\% of the budget.

\paragraph{Astra 6.2 and Fable.}
Astra 6.2 passed 103 tasks and Fable passed 101.
They agreed on 82 successes but disagreed on 40 tasks,
21 favouring Astra and 19 favouring Fable. On the shared Harbor
subset, Fable passed 80 tasks and Astra 77. The subset changes the
task mix as well as the execution protocol.

\iftrue\fi
\nextpage
\section{What the logs can explain}
\label{sec:knowledge}\label{sec:reasoning}\label{sec:good}
\iftrue\begin{figure*}[!t]
\centering\includegraphics[width=\linewidth]{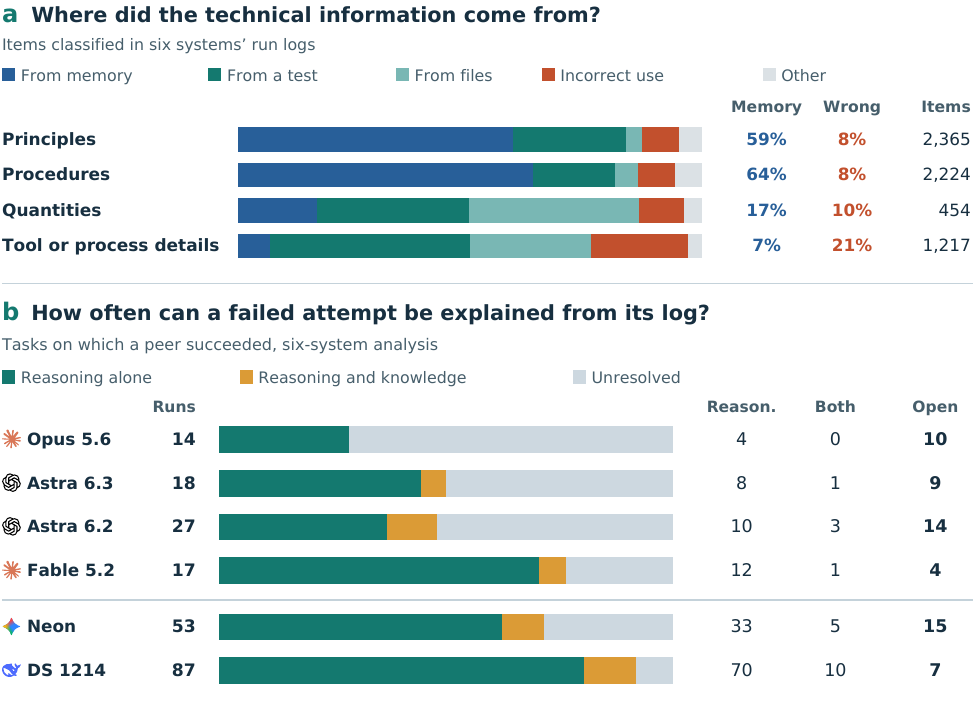}
\caption{\textbf{Information use and failure attribution have different denominators.}
\partlabel{a}, Four frequent types cover 6,260 of 6,265 labelled items across
786 logs. Other includes unused or unrecognised information.
\partlabel{b}, A separate comparison covers 216 failures on tasks a peer passed.
Bars represent shares within a system. Counts on the right separate reasoning,
both reasoning and knowledge, and unresolved cases.}
\label{fig:diagnosis-evidence}
\end{figure*}\fi
\paragraph{Knowledge during a run.}
GPT-6.2 Sol labelled four to ten technical items per log without
seeing the verifier outcome. Each label cites a step and quotation.
We count an item as used from memory when the agent appeared to use it
correctly before looking it up or testing it. This is an inference
from recorded actions.

Among \N{i.n} items, the labeller classified \N{i.t.concept.memory}\%
of principles as used correctly from memory, compared with
\N{i.t.quantity.memory}\% of quantities and \N{i.t.tool.memory}\% of
tool or process details (Figure~\ref{fig:diagnosis-evidence}a).
Of 1,217 items in the last group, 522 were obtained by testing and
319 by reading. An agent may know which effect to look for but still
need to establish its size or how the installed tool behaves.

\paragraph{What can be attributed?}
A separate labelling pass with GPT-6.3 Astra examined failures on
tasks that at least one of the six systems passed. It used evidence
from comparisons across runs on the same task. This pass could see
private reasoning where recorded. The available detail differed
across systems.

Of \N{i.v.six.n} eligible failures, the labeller assigned none solely
to missing knowledge. It attributed 137 to reasoning alone and 20
to both reasoning and knowledge. The remaining 59 were unresolved
(Figure~\ref{fig:diagnosis-evidence}b).
For the leading four, 37 of 76 were unresolved, compared with 22
of 140 for Neon and DeepSeek 1214. Two labelling models agreed on
74\% of 70 repeated assessments ($\kappa=0.52$). The labels cannot
establish the true prevalence of reasoning errors.

\iftrue
\nextpage
\begin{figure*}[!t]
\centering\includegraphics[width=\linewidth]{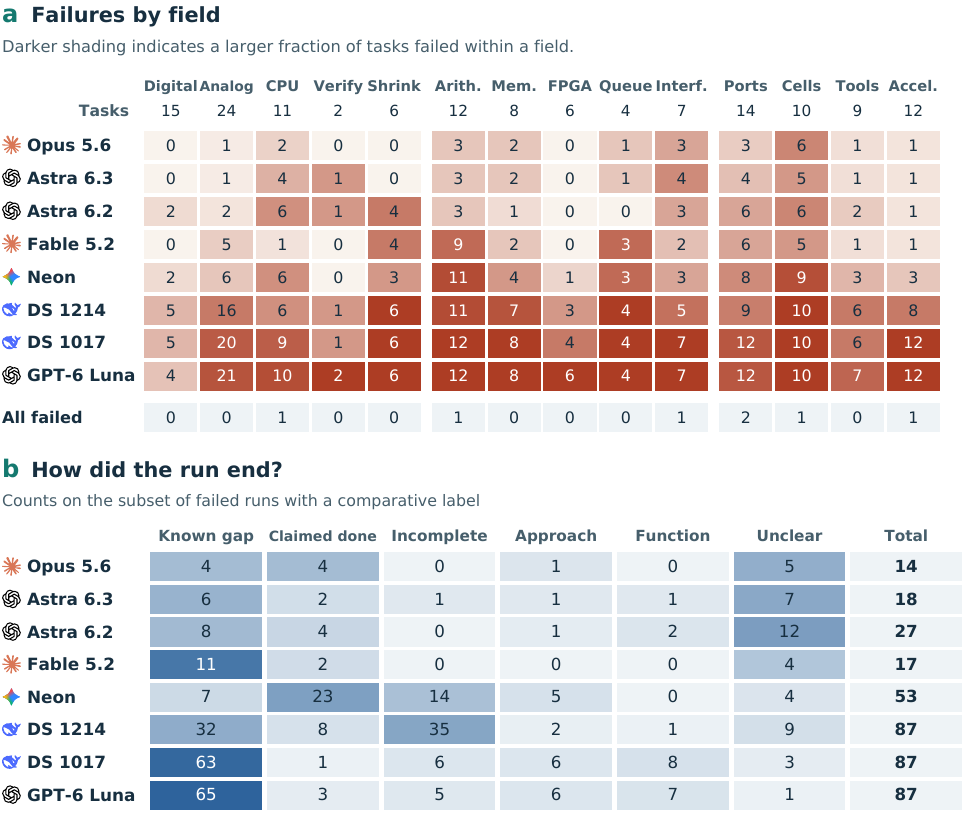}
\caption{\textbf{Where systems lose tasks and how their runs end.}
\partlabel{a}, Counts across all 140 tasks. The last row counts tasks no system passed.
The headings give field sizes. See Appendix Table~\ref{tab:domains} for full names.
\partlabel{b}, Terminal decisions inferred for the 390 failures with comparative labels.
The categories cover a known gap, apparent completion, an incomplete artifact, an
unsuitable approach, an abandoned function and an unresolved decision. Shading
shows the fraction of labelled failures within a row.}
\label{fig:loss}
\end{figure*}
\subsection{How individual systems stopped}
\label{sec:profiles}
We extended the comparison to DeepSeek 1017 and Luna, adding
87 failures for each. This gives \N{l.n} labelled failures across
eight systems. Figure~\ref{fig:loss} separates the full counts of
task failures from this smaller sample.

\paragraph{Neon, DeepSeek and Luna.}
Neon passed 78 tasks, including three Opus missed. Its 62 failures
included 23 scores of at least 95\%. DeepSeek 1214 spent more than
95\% of the budget on 73 of 97 failed runs. DeepSeek 1017 did so on
23 of 116. Luna ended 113 of 121 failed runs before half the budget.
The data do not identify which failures a longer deadline would change.

\fi

When Neon failed on a task a peer passed, it appeared to believe
the work was complete in 23 of 53 labelled cases. DeepSeek 1214
failed to finish the whole artifact in 35 of 87. The largest group
for DeepSeek 1017 and Luna consisted of runs ending with a known gap
(63 and 65 of 87 respectively). In the smaller Fable sample,
11 of 17 runs ended with a known gap. Full profiles and examples
appear in Appendix~\ref{app:profiles}.

\nextpage
\subsection{Which actions also occur in successful runs?}

\label{sec:actions}
\iftrue\begin{figure*}[!t]
\centering\includegraphics[width=\linewidth]{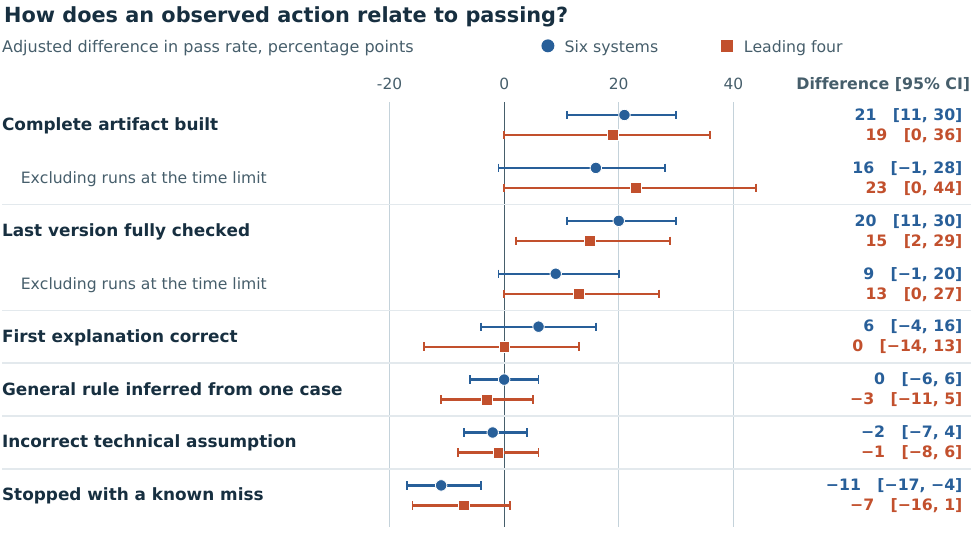}
\caption{\textbf{Actions associated with a passing verdict.}
Each estimate compares runs with and without the action after adjustment for task
and system. Horizontal lines are 95\% bootstrap intervals over tasks.
Blue circles refer to six systems, orange squares to the leading four.
The indented rows repeat the preceding analysis after excluding runs
cut off by the time limit.}
\label{fig:effects}
\end{figure*}\fi
A failure narrative alone cannot separate a habit of an unsuccessful
agent from a habit shared by many successful ones. We estimate the
association between each observed action and passing, adjusting for
task and system indicators. We resample tasks for uncertainty
intervals (Appendix~\ref{app:labels}).

Completing an artifact was associated with a 21 percentage point
increase in pass rate across six systems (95\% interval 11 to 30).
After omitting runs cut off by the time limit, the estimate fell to
16 points ($-1$ to 28). For a fully checked final version, the
corresponding estimates were 20 points (11 to 30) and nine points
($-1$ to 20). Both associations weakened when we changed which runs
entered the comparison (Figure~\ref{fig:effects}).

The first explanation of a failure being correct had an estimated
difference of six points ($-4$ to 16) across the six systems and
zero ($-14$ to 13) among the leading four. We cannot infer from these
observations that imposing a particular sequence of actions will
improve performance.

\iftrue
\paragraph{What the agent checked.}
On a task with hidden cases, an agent must decide which tests can
stand in for the verifier. A check may use a different case, a
different measurement or a weaker limit. These distinctions affect
how a downstream user should interpret a report of success. Appendix
Figure~\ref{fig:owntests} relates the agent's own tests to later
failures. The match is by requirement type, so the two checks can
concern different parts of the design.
\fi
\nextpage
\iftrue
\section{Related Work}

\paragraph{Executable evaluation.}
SWE-bench grounds software repair in repository issues and tests \citep{swe}. ScienceIDE turns scientific code into environments with domain-specific acceptance criteria \citep{science}. The quality of the tests matters even when execution is automatic. EvalPlus shows how adding tests can change conclusions about generated code \citep{evalplus}. In hardware, a change in input width or latency can require a new implementation before the evaluator can even measure timing. AgentEDA-Bench separates this choice of implementation from the choice of measurements applied to it.

\paragraph{RTL generation and design closure.}
VerilogEval tests functional behavior and RTLLM also evaluates design quality \citep{verilog,rtllm}. RTLBench includes lint and readability \citep{rtlbench}, RTL-BenchLS extends the scope to projects \citep{benchls}, and ChiseLLM studies variability in Chisel modules \citep{chisellm}. Synthesis and implementation benchmarks address physical quality \citep{synth,verippa,rtlopt}, resource budgets \citep{closer}, coupled analog and digital constraints \citep{atlas} and tool interaction through layout \citep{flow}. Our comparison asks how often a program that meets physical targets on one input can do so throughout a specified family.

\paragraph{Transfer across designs.}
RTL optimization draws on verified rewriting \citep{rover}, language models \citep{rtlrewriter} and collaborating agents \citep{codmas}. Dr.~RTL transfers learned skills to held-out designs, checks sequential equivalence and evaluates post-route timing in Innovus \citep[Secs.~5 and~6.3]{drrtl}. Meta-RTL transfers an evolved agent harness \citep{metartl}. In these settings the optimizer can search for improvements on each new target \citep{fangsurvey}. In our generator study, the submitted program may specialize a circuit to its input. The agent receives no further opportunity to revise the program, and each circuit has an absolute deadline and area limit.

\paragraph{Tools and libraries.}
OpenROAD provides a digital implementation flow \citep{openroad}, and OpenIC-ChipHub supports inspection of shared design artifacts \citep{chiphub}. Recent work uses agents to develop EDA algorithms and modify the ABC synthesis tool \citep{edaresearch,abc}. MetaEDA-Bench asks agents to write the design tools for a given circuit, from register-transfer level to routing, on 15 digital circuits \citep{metaeda}. It fixes one predictive 7\,nm process and its cells. We ask about the layer below as well: in our library and port tasks the process changes, and the agent has to supply the cells or the flow. CellE studies library extension \citep{celle}, and \citet{aion} test an IHP library extension on multiple designs while distinguishing physical validation from quantitative timing claims. Our GF180 tasks let us examine two complementary routes to a working platform, integrating existing cells into a flow and constructing a library from device models.
\paragraph{The unit of transfer.}
Our comparison distinguishes three units. A circuit is tested on new
stimuli. A generator is tested on configurations that require new
implementations. A flow or library is evaluated through the designs
built with it. Keeping the submitted artifact fixed identifies which
of its intended uses the verifier actually exercised. This distinction
also determines what a passing score can support.
\clearpage
\fi

\section{Discussion and limitations}
\label{sec:discussion}
\paragraph{Choosing the unit of evaluation.}
When an engineer needs a specific circuit, a fraction of working cases
may be informative. When a generator is delivered for an advertised
range of inputs, the location and severity of every missed requirement
matter. We recommend reporting which cases failed, their margins and
whether the verifier could measure them. This separates a 5\,ps miss
from an absent implementation even though both fail the strict test.

\paragraph{Limits on comparison.}
Task selection used earlier outcomes, and several tasks share designs.
Each system contributes one verdict per task. The results therefore
describe a selected panel and do not measure run-to-run variability.
The model, interface and reasoning effort vary together.
Some Fable results predate the common workflow. A strict pass applies
only to the configured tools, process models and tested cases. The
generator comparison omits power and we have no measurements from
fabricated chips.

\iftrue
\paragraph{What a passed check can establish.}
The library comparison provides an example. All four submissions
met the cell-level requirements. None passed on every downstream
design. Reporting the two results separately would let a user
distinguish a problem with the cells themselves from one that
appears when they are combined.

\fi
\paragraph{Limits on interpretation.}
The labellers saw shortened records. Private reasoning is far more
available for DeepSeek 1214 than for most other systems. A missing
action in a record does not show that an agent never considered it.
The actions associated with success may reflect time remaining,
progress already made or the difficulty of the task. A controlled
intervention would be needed to separate these explanations.

\paragraph{What a training team can measure.}
The paired losses in Figure~\ref{fig:overlap} identify submissions
worth comparing directly. On a task where two systems disagree, the
first question is whether both supplied a measurable artifact.
For two complete submissions one can inspect which requirement changed.
For an unfinished one, the most informative evidence may be the last
working version. A trace label alone cannot distinguish a weak test
from an infeasible design.

\iftrue
\paragraph{A practical reporting standard.}
For each reusable artifact, a report should identify the intended
uses, the rules for choosing additional cases and the checks that
actually ran. Reporting both the fraction of acceptable instances
and the pass rate of the generators would make results across studies
easier to interpret. For flow and library submissions, a separate
downstream result is essential. Otherwise hundreds of passing cell
checks can obscure the one design that missed its timing limit.
\fi

\section{Conclusion}
\label{sec:conclusion}
Four systems produced correct logic for all 181 configurations.
Timing and area checks separated them by as many as seven accepted
generators. The verifier could locate a failed check precisely even
when the run log left its cause unresolved. The most useful evaluation
reports which uses succeeded, where the artifact failed and how
confidently those failures can be explained.
\clearpage
\iftrue\markboth{Statements and references}{Statements and references}\fi
\section*{Impact Statement}
Open tools and libraries can give students and smaller teams access to chip
implementation. An error in a shared generator or library can also reach many
designs. Before relying on a result for fabrication, engineers should check
the relevant process rules, operating conditions and tool versions.
Redistribution of design sources, process data and commercial tools remains
subject to the applicable licences.

\section*{Data Availability}
Ten of the 140 tasks are public in full, with the statement, environment,
grader and reference solution. The remaining 130 task packages and the
agent logs are private.
\iftrue
The \href{https://huggingface.co/datasets/hhhhhhejia/AgentEDA-Bench}{public dataset}
contains the ten releases. The \href{https://scienceintelligence.org/eda}{benchmark website}
lists all 140 tasks.
\fi

\section*{AI Disclosure Statement}
Claude Code and Codex assisted with task specifications, reference
implementations, verification, audits, literature review, analysis, figures
and manuscript preparation. Earlier agent solutions contributed to some
references (Section~\ref{sec:controls}). Language models labelled the run
records (Appendix~\ref{app:labels}). We checked outcomes against saved
verification records. The authors are responsible for the manuscript.
\iftrue\setlength{\bibsep}{3pt}\fi
\bibliography{references}

@article{science,
  author = {Hejia Geng and Zesen Huang and Haoyang Li and Wenbin Li and Koutian Wu and Zihan Zhou and Yuanbo Pang and Weihao Liu and Zigong Xu and Zhiping Li and Zongzheng Zhang and Chuanfei Dong and Jiankai Sun and Tianzhe Zheng and Fengyu Xie and Yue Ma and Yueheng Shi and Junkai Wang and Tong Xie and Zonglin Di and Xianrong Liu and Qucheng Gao and Yimin Liu and Jiaming Pan and Sheng Huang and Xiao-Han Ma and Lanqing Yuan and Zhenlin Zhu and Ziang Liu and Ziyang Xu and Kangkai Liang and Jiayi Xian and Zehong Zhao and Taigao Ma and Fuming Chang and Yuanzhe Hu and Liuwei Xu and Xianzhe Tang and Jingxu Xie and Peijin Zhang and Qiang Gao and Chengyi Xing and Zhe Zhao and Xi Wang and Leo Wang and Fang Wu and Jiacheng Ge and Weixuan Liao and Jungang Chen and Shuozhe Li and Yi Daniel Lu and Xu Pan and Shuhang Lin and Peihan Tu and Nan Liu and Zelin Tan and Yunze Xiao and Hao Xiao and Yaopeng Xing and Xing Meng and Zhenfei Yin and Yingcheng Wu and Ling Yang},
  title = {{ScienceIDE: Turning World's Scientific Codebase into Agent Learnable Environments}},
  journal = {arXiv preprint arXiv:2609.19134},
  year = {2026},
  url = {https://arxiv.org/abs/2609.19134}
}

@article{closer,
  author = {Peilong Zhou and Zhirong Chen and Cangyuan Li and Haoyu Gao and Kaiyan Chang and Ziming Qu and Ying Wang},
  title = {{CLOSER-Bench: Evaluating Budgeted Cross-Stage Design Closure for Hardware Agents}},
  journal = {arXiv preprint arXiv:2607.16632},
  year = {2026},
  url = {https://arxiv.org/abs/2607.16632}
}

@article{atlas,
  author = {Qingyao Yang and Tianrun Gou and Wendong Xu and Chenchen Ding and Liang Chen and Kuan Li and Ngai Wong},
  title = {{IC-Atlas: Benchmarking AI Agents for Chip Design from Specifications to Physical Layout}},
  journal = {arXiv preprint arXiv:2612.04375},
  year = {2026},
  url = {https://arxiv.org/abs/2612.04375}
}

@article{benchls,
  author = {Jing Wang and Shang Liu and Wenji Fang and Yuchao Wu and Yugao Zhu and Zhiyao Xie},
  title = {{RTL-BenchLS: A Large-Scale Benchmark for RTL Reasoning and Generation with Large Language Models}},
  journal = {arXiv preprint arXiv:2606.08976},
  year = {2026},
  url = {https://arxiv.org/abs/2606.08976}
}

@article{synth,
  author = {Weimin Fu and Zeng Wang and Minghao Shao and Ramesh Karri and Muhammad Shafique and Johann Knechtel and Ozgur Sinanoglu and Xiaolong Guo},
  title = {{Synthesis-in-the-Loop Evaluation of LLMs for RTL Generation: Quality, Reliability, and Failure Modes}},
  journal = {arXiv preprint arXiv:2603.11287},
  year = {2026},
  url = {https://arxiv.org/abs/2603.11287}
}

@article{aion,
  author = {Filippo Quadri and Davide Schiavone and David Mallasén and David Atienza},
  title = {{The Model Draws, the Tools Decide: A Fully Open-Source, AI-Driven Extension of the 130nm IHP SG13G2 PDK}},
  journal = {arXiv preprint arXiv:2612.07261},
  year = {2026},
  url = {https://arxiv.org/abs/2612.07261}
}

@article{verilog,
  author = {Mingjie Liu and Nathaniel Pinckney and Brucek Khailany and Haoxing Ren},
  title = {{VerilogEval: Evaluating Large Language Models for Verilog Code Generation}},
  journal = {arXiv preprint arXiv:2309.07544},
  year = {2023},
  url = {https://arxiv.org/abs/2309.07544}
}

@inproceedings{swe,
  author = {Carlos E. Jimenez and John Yang and Alexander Wettig and Shunyu Yao and Kexin Pei and Ofir Press and Karthik Narasimhan},
  title = {{SWE-bench: Can Language Models Resolve Real-World GitHub Issues?}},
  booktitle = {International Conference on Learning Representations},
  year = {2024},
  url = {https://arxiv.org/abs/2310.06770}
}

@article{flow,
  author = {Jinyuan Deng and Zhengrui Chen and Xufeng Wei and Tianyu Xing and Chenyi Wen and Qi Sun and Cheng Zhuo},
  title = {{Can AI Agents Really Complete RTL-to-GDS? Lessons from Benchmarking Tool-Interactive EDA Workflows}},
  journal = {arXiv preprint arXiv:2607.17528},
  year = {2026},
  url = {https://arxiv.org/abs/2607.17528}
}

@article{edaresearch,
  author = {Keren Zhu and Yu Deng and Xiaoyu Hao and Liwen Jiang and Zijian Jiang and Cunqing Lan and Boxiang Song and Pujun Su and Yaojia Wang},
  title = {{When Algorithmic Exploration Becomes Cheap: A Case Study of Agentic Research in EDA}},
  journal = {arXiv preprint arXiv:2610.10129},
  year = {2026},
  url = {https://arxiv.org/abs/2610.10129}
}

@inproceedings{openroad,
  author = {Tutu Ajayi and David Blaauw and Tuck-Boon Chan and Chung-Kuan Cheng and Vidya A. Chhabria and Kyojin Choo and Matteo Coltella and Sorin Dobre and Ronald Dreslinski and Mateus Fogaça and Soheil Hashemi and Abdelrahman Hosny and Andrew B. Kahng and Minsoo Kim and Jiajia Li and Zhaoxin Liang and Uday Mallappa and Paul Penzes and Geraldo Pradipta and Sherief Reda and Austin Rovinski and Kambiz Samadi and Sachin S. Sapatnekar and Lawrence Saul and Carl Sechen and Vaishnav Srinivas and William Swartz and Dennis Sylvester and David Urquhart and Lutong Wang and Mingyu Woo and Bangqi Xu},
  title = {{OpenROAD}: Toward a Self-Driving, Open-Source Digital Layout Implementation Tool Chain},
  booktitle = {GOMACTech}, pages = {1105--1110}, year = {2019},
  url = {https://vlsicad.ucsd.edu/Publications/Conferences/370/c370.pdf}
}

@misc{harbor,
  author = {{Harbor Contributors}},
  title = {{Harbor} Documentation: Task Overview},
  year = {2026}, note = {Accessed December 14, 2026},
  url = {https://docs.harborframework.com/tasks/overview}
}

@misc{platform,
  author = {{The OpenROAD Project}},
  title = {Guide to Integrate a New Platform into the {OpenROAD} Flow},
  year = {2026}, note = {Accessed December 14, 2026},
  url = {https://openroad-flow-scripts.readthedocs.io/en/latest/contrib/PlatformBringUp.html}
}

@inproceedings{evalplus,
  author = {Jiawei Liu and Chunqiu Steven Xia and Yuyao Wang and Lingming Zhang},
  title = {Is Your Code Generated by {ChatGPT} Really Correct? Rigorous Evaluation of Large Language Models for Code Generation},
  booktitle = {Advances in Neural Information Processing Systems},
  volume = {36}, year = {2023},
  url = {https://arxiv.org/abs/2305.01210}
}

@inproceedings{rtllm,
  author = {Yao Lu and Shang Liu and Qijun Zhang and Zhiyao Xie},
  title = {{RTLLM}: An Open-Source Benchmark for Design {RTL} Generation with Large Language Model},
  booktitle = {Asia and South Pacific Design Automation Conference},
  year = {2024}, url = {https://arxiv.org/abs/2308.05345}
}

@article{rtlopt,
  author = {Yao Lu and Shang Liu and Hangan Zhou and Wenji Fang and Qijun Zhang and Zhiyao Xie},
  title = {A New Benchmark for the Appropriate Evaluation of {RTL} Code Optimization},
  journal = {arXiv preprint arXiv:2601.01765}, year = {2026},
  url = {https://arxiv.org/abs/2601.01765}
}

@inproceedings{drrtl,
  author = {Wenji Fang and Yao Lu and Shang Liu and Jing Wang and Ziyan Guo and Junxian He and Fengbin Tu and Zhiyao Xie},
  title = {{Dr. RTL}: Autonomous Agentic {RTL} Optimization through Tool-Grounded Self-Improvement},
  booktitle = {IEEE/ACM International Conference on Computer-Aided Design (ICCAD)},
  year = {2026},
  doi = {10.1145/3831252.3833975},
  url = {https://arxiv.org/abs/2604.14989v3}
}

@article{fangsurvey,
  author = {Wenji Fang and Yao Lu and Jinghua Wang and Zhiyao Xie},
  title = {Toward Autonomous {RTL} and Synthesis Optimization: Benchmarking and Self-Improving Agents},
  journal = {arXiv preprint arXiv:2611.13713},
  year = {2026},
  url = {https://arxiv.org/abs/2611.13713}
}

@misc{chiphub,
  author = {{OpenIC}},
  title = {A {GitHub} for Chip Design: {OpenIC-ChipHub}},
  note = {Community launch announcement in Chinese. \href{https://www.rednote.com/discovery/item/6b27217e000000002a00f5f1}{RedNote}},
  year = {2026},
  url = {https://openic.tech/chiphub}
}

@inproceedings{rtlrewriter,
  author = {Xufeng Yao and Yiwen Wang and Xing Li and Yingzhao Lian and Ran Chen and Lei Chen and Mingxuan Yuan and Hong Xu and Bei Yu},
  title = {{RTLRewriter}: Methodologies for Large Models Aided {RTL} Code Optimization},
  booktitle = {IEEE/ACM International Conference on Computer-Aided Design (ICCAD)},
  year = {2024},
  url = {https://doi.org/10.1145/3676536.3676775}
}

@inproceedings{codmas,
  author = {Che-Ming Chang and Prashanth Vijayaraghavan and Ashutosh Jadhav and Charles Mackin and Hsinyu Tsai and Vandana Mukherjee and Ehsan Degan},
  title = {{CODMAS}: A Dialectic Multi-Agent Collaborative Framework for Structured {RTL} Optimization},
  booktitle = {Proceedings of the 19th Conference of the European Chapter of the Association for Computational Linguistics, Industry Track},
  year = {2026},
  url = {https://aclanthology.org/2026.eacl-industry.57/}
}

@article{rover,
  author = {Samuel Coward and Theo Drane and George A. Constantinides},
  title = {{ROVER}: {RTL} Optimization via Verified E-Graph Rewriting},
  journal = {arXiv preprint arXiv:2406.12421},
  year = {2024},
  url = {https://arxiv.org/abs/2406.12421}
}

@article{metartl,
  author = {Xinzhuang Xiong and Yonghao Wang and Shengyao Sun and Chengxi Li and Evangeline Young},
  title = {{Meta-RTL}: Evolving Agent Harnesses for {RTL} Optimization},
  journal = {arXiv preprint arXiv:2611.25891},
  year = {2026},
  url = {https://arxiv.org/abs/2611.25891}
}

@article{abc,
  author = {Cunxi Yu and Haoxing Ren},
  title = {Autonomous Evolution of {EDA} Tools: Multi-Agent Self-Evolved {ABC}},
  journal = {arXiv preprint arXiv:2604.15082},
  year = {2026},
  url = {https://arxiv.org/abs/2604.15082}
}

@article{celle,
  author = {Yi Ren and Yukun Wang and Xiang Meng and Guoyao Cheng and Baokang Peng and Lining Zhang and Yibo Lin and Runsheng Wang and Guangyu Sun},
  title = {{CellE}: Automated Standard Cell Library Extension via Equality Saturation},
  journal = {arXiv preprint arXiv:2603.12797},
  year = {2026},
  url = {https://arxiv.org/abs/2603.12797}
}

@article{chisellm,
  author = {Bowei Wang and Jiaran Gao and Yelai Feng and Renzhi Chen and Shanshan Li and Lei Wang},
  title = {{ChiseLLM}: Unleashing the Power of Reasoning {LLMs} for {Chisel} Agile Hardware Development},
  journal = {arXiv preprint arXiv:2504.19144},
  year = {2025},
  url = {https://arxiv.org/abs/2504.19144}
}

@inproceedings{verippa,
  author = {Kiran Thorat and Jiahui Zhao and Yaotian Liu and Amit Hasan and Hongwu Peng and Xi Xie and Bin Lei and Caiwen Ding},
  title = {{LLM-VeriPPA}: Power, Performance, and Area Optimization Aware {Verilog} Code Generation with Large Language Models},
  booktitle = {ACM/IEEE Symposium on Machine Learning for CAD (MLCAD)},
  year = {2025},
  url = {https://arxiv.org/abs/2510.15899}
}

@inproceedings{rtlbench,
  author = {Zhigang Fang and Renzhi Chen and Yang Guo and Huadong Dai and Lei Wang},
  title = {{RTLBench}: A Multi-Dimensional Benchmark Suite for Evaluating {LLM}-Generated {RTL} Code},
  booktitle = {IEEE International Conference on Computer Design (ICCD)},
  year = {2025},
  doi = {10.1109/ICCD65941.2025.00087}
}

@misc{librelane,
  author = {{LibreLane Contributors}},
  title = {Process Design Kits},
  year = {2026}, note = {LibreLane documentation, accessed December 21, 2026},
  url = {https://librelane.readthedocs.io/en/stable/usage/about_pdks.html}
}

@article{metaeda,
  author = {Yi Ren and Zhihang Yuan and Chenhao Xue and Shenglu Hua and Bingzhe Wu and Runsheng Wang and Yuan Xie and Yibo Lin and Guangyu Sun},
  title = {{MetaEDA-Bench}: Can {AI} Agents Build the Tools That Design Chips?},
  journal = {arXiv preprint arXiv:2612.35130},
  year = {2026},
  url = {https://arxiv.org/abs/2612.35130}
}
\iftrue
\bibliographystyle{plainnat}
\fi
\clearpage
\appendix
\onecolumn
\iftrue
\small
\setlength{\parskip}{2.5pt plus .5pt}
\setlength{\textfloatsep}{12pt plus 1pt minus 2pt}
\setlength{\intextsep}{10pt plus 1pt minus 2pt}
\renewcommand{\sectionmark}[1]{\markboth{#1}{Appendix \thesection}}
\renewcommand{\subsectionmark}[1]{}
\fi
\counterwithin*{figure}{section}
\counterwithin*{table}{section}
\renewcommand{\thefigure}{\thesection\arabic{figure}}
\renewcommand{\thetable}{\thesection\arabic{table}}
\renewcommand{\theHfigure}{\theHsection.\arabic{figure}}
\renewcommand{\theHtable}{\theHsection.\arabic{table}}
\makeatletter
\renewcommand{\fnum@figure}{Appendix Figure~\thefigure}
\renewcommand{\fnum@table}{Appendix Table~\thetable}
\makeatother
\section{Layouts and task families}
\label{app:atlas}
\begin{figure}[!ht]
\centering\includegraphics[width=\linewidth]{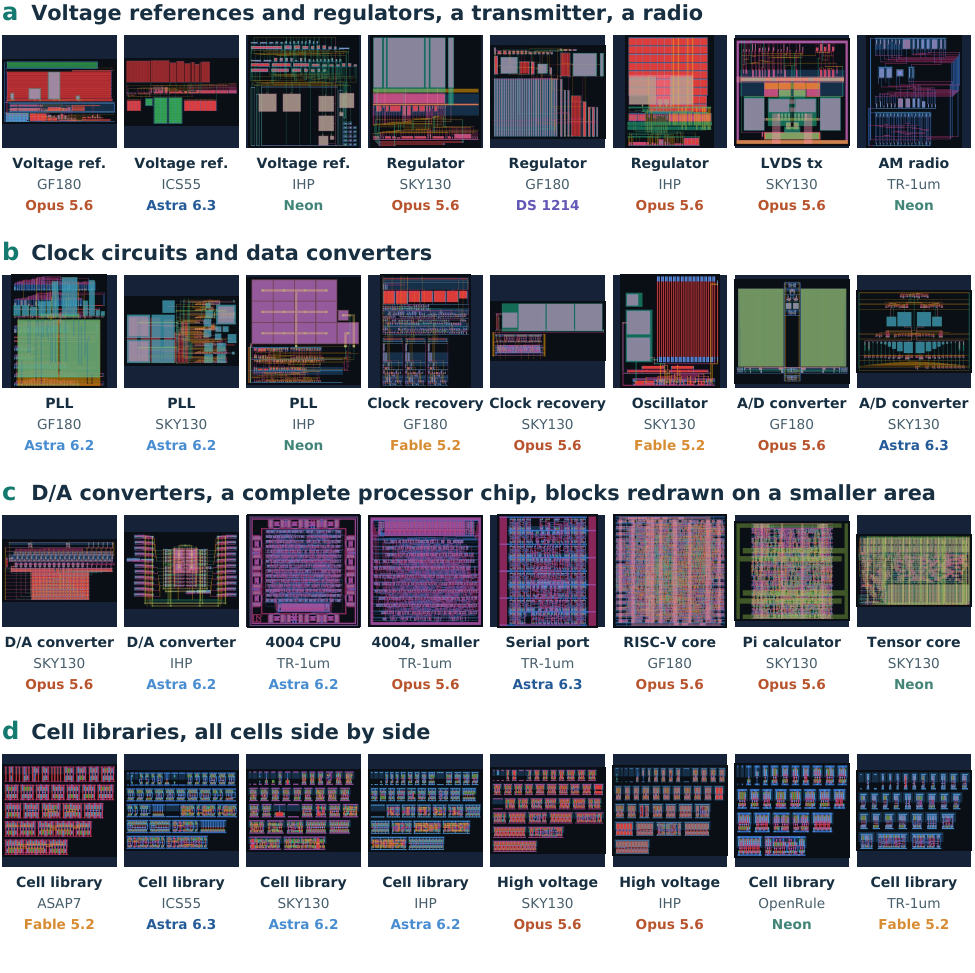}
\caption{\textbf{Thirty-two passing layouts.} Each view shows one submitted artifact
with its process and the system that produced it. The images use independent
scales. Colours distinguish physical layers. These examples were selected for
illustration and cannot be used to estimate pass rates.}
\label{fig:chips}
\end{figure}
\clearpage
\subsection{From engineering field to deliverable}
\begin{figure}[!ht]
\centering
\includegraphics[width=\textwidth]{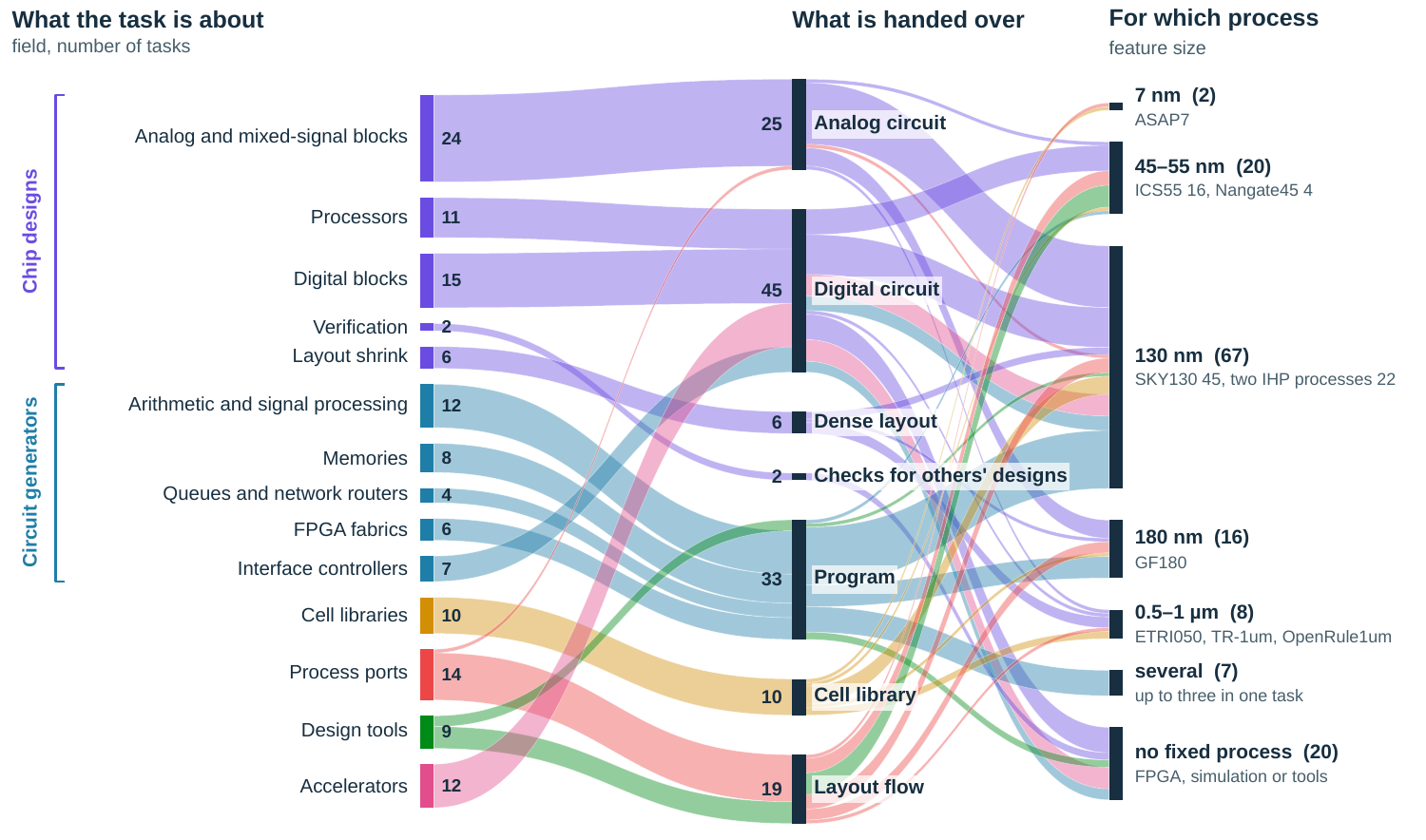}
\caption{\textbf{The 140 tasks from subject to product to process.} The width of a band is the number of tasks. Colors mark the six families. A program is a circuit generator or a design tool. A layout flow is the set-up of existing tools that takes a design to a layout.}
\label{fig:domains}
\end{figure}

The same engineering field can require several kinds of output.
For example, an arithmetic problem can ask for a circuit at a fixed
width or for a program that generates many widths.
Table~\ref{tab:domains} groups tasks by the work required of the agent.
Figure~\ref{fig:domains} follows these tasks into deliverable types and
processes. The 32 examples in Figure~\ref{fig:chips} are drawn from
submissions that passed their respective tests.
\begin{table}[!ht]
\centering
\caption{\textbf{What the 140 tasks ask for, and how the result is judged.}}
\label{tab:domains}
\footnotesize
\renewcommand{\arraystretch}{1.12}
\setlength{\tabcolsep}{4pt}
\begin{tabularx}{\textwidth}{@{}>{\raggedright\arraybackslash}p{3.0cm}r>{\raggedright\arraybackslash}X>{\raggedright\arraybackslash}p{5.0cm}@{}}
\toprule
Field & Tasks & The agent builds & The verifier\\
\midrule
\multicolumn{4}{@{}l}{\textbf{Chip designs (58)}: one circuit from a specification}\\
Analog, mixed-signal & 24 & Voltage references, regulators, phase-locked loops, clock recovery, data converters, amplifiers, an oscillator, a differential transmitter, a radio front end; most from transistors to layout & checks the layout and simulates the circuit over process, supply and temperature\\
Processors & 11 & Out-of-order and very small RISC-V cores; the return address stack, the register renaming and the floating-point adder of an existing core & runs hidden programs or stimuli, compares with a reference, measures speed and size\\
Digital blocks & 15 & Encryption cores, a 25\,Gb/s Ethernet interface, small arithmetic tiles, a complete 4004 processor chip; four repairs of a digital phase-locked loop & simulates hidden data, checks timing and area\\
Verification & 2 & Formal properties of a bus interface, a random test environment for a memory & expects correct designs to be accepted and faulty ones to be caught\\
Layout shrink & 6 & A given small circuit redrawn at transistor level, in a much smaller area than its first layout & checks layout rules, function, timing and supply, and both area limits\\
\midrule
\multicolumn{4}{@{}l}{\textbf{Circuit generators (37)}: a circuit for every configuration in a stated class}\\
Arithmetic, signal processing & 12 & Programs that write multipliers, dividers, filters, Fourier transforms and rotation units & runs the program on hidden configurations; checks function, routed timing and area\\
Memories & 8 & Compilers for static memories, fuse memories and memories built from standard cells; abstracts and models of memory blocks & builds hidden sizes, checks layout and models\\
Queues, routers & 4 & Programs that write queues between two clocks and on-chip network routers & as for arithmetic\\
FPGA fabrics & 6 & A program that turns the description of a programmable fabric into hardware, configuration data and layout & builds hidden fabrics and runs circuits on them\\
Interface controllers & 7 & PCI Express, SATA, DDR3 and DDR4 controllers, most of them without a model of the other side to test against & connects its own model of the other side, in hidden scenarios\\
\midrule
Cell libraries & 10 & All logic gates and registers of a process, from the bare design kit: layouts, timing data, models & checks each cell, then builds whole designs with the library\\
Process ports & 14 & Twelve set-ups of a layout flow for a process, one amplifier and one digital tile moved to another process & builds designs with the flow, checks them with separate tools\\
Design tools & 9 & A place-and-route tool, a timing analyzer, a start-up code generator; six layout flows to repair or write & runs the tool or flow itself and compares with a reference or checks the layout\\
Accelerators & 12 & Floating-point, vector, matrix and graphics units, an error-correction decoder, a hashing core, five processors for neural networks & compares results bit by bit, checks speed and size\\
\bottomrule
\end{tabularx}
\end{table}
\clearpage
\subsection{What the next user changes}
Chip designs are tested with new stimuli, generator programs with new
configurations and libraries with new downstream designs. A process
designation identifies the technology used during implementation. It
does not specify what was held out.

\paragraph{Case-specific limits.}
On the multiply--accumulate task the agent sees four examples.
The generator covers widths from 4 to 48 bits and latencies from zero
to four cycles. Each hidden configuration has its own limits.
The builder finds the shortest clock period reached by a working
reference, adds 3\% and rounds up to 0.01\,ns. The area allowance is
6\% above the reference. A common absolute limit would favour some
configurations over others.

\paragraph{Checks on reusable components.}
A standard-cell library provides physical views of gates and
registers as well as timing data and models. A process port connects
these components to an implementation flow. A design using either
can still miss timing downstream. Table~\ref{tab:downstream}
compares the same public circuit with held-out designs on GF180.
\clearpage
\subsection{A converter from brief to verdict}
\begin{figure}[!ht]
\centering
\includegraphics[width=\textwidth]{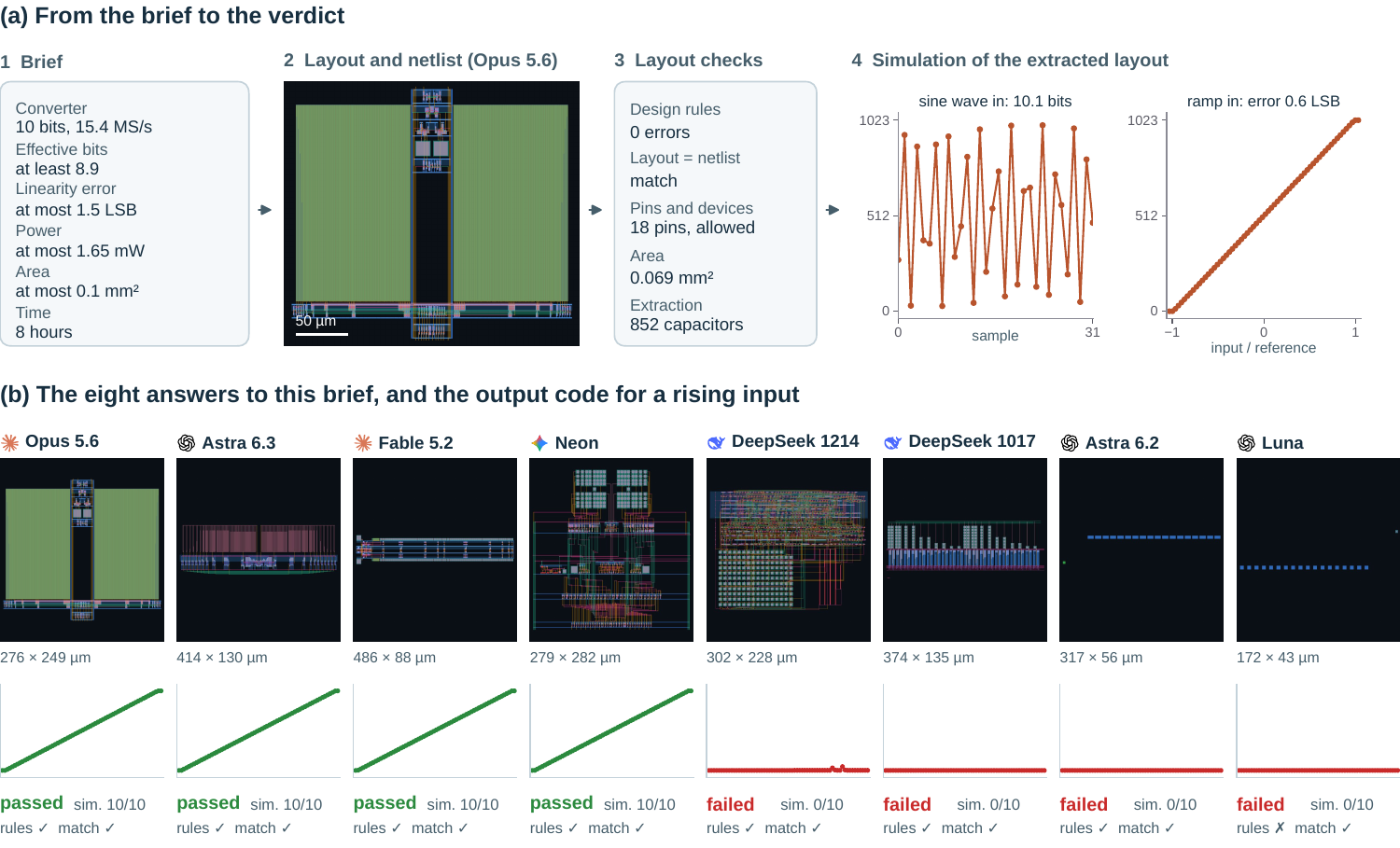}
\caption{\textbf{One task from brief to verdict: an analog-to-digital converter} on GF180, one of the ten public tasks. (a) The agent gets a specification and returns a layout with its netlist. The verifier checks the layout, extracts the circuit from it together with its parasitic capacitances, and simulates that circuit in ten cases; two of them are shown. (b) The submissions of all eight systems, each at its own scale, and the output code that the verifier measured while the input rises from the lowest to the highest value. A working converter gives a straight line. ``Rules'': no design rule violation; ``match'': layout and netlist agree; ``sim.'': simulated cases passed.}
\label{fig:adc}
\end{figure}
Figure~\ref{fig:adc} follows a converter from its brief to the verdict. The four layouts that pass look nothing alike, because the task fixes what the circuit must do and not how. Three of the four that fail also obey every layout rule and match their own netlists; one of them contains a single diode and a row of pads. Only the simulation tells them from a converter.

\iftrue\fi
\clearpage
\section{The tasks}
\label{app:tasklist}
Table~\ref{tab:tasklist} lists the 140 tasks, grouped by the fields of Table~\ref{tab:domains}. Table~\ref{tab:inventory} counts the inventory of December 14, 2026, by the family on the task card. It has 143 tasks: 134 of the 140, and nine that we set aside because they need restricted process data or tools or could not be run for every system. The six layout shrink tasks were added later. The two groupings differ slightly: in Table~\ref{tab:domains}, repair tasks count with the kind of circuit or flow they repair, and language model processors as accelerators.

\begin{table}[ht]
\centering
\caption{\textbf{Task inventory of December 14, 2026.} Standard tasks run in containers. V: tasks with an additional Vivado implementation stage. P: tasks that require restricted process data or tools. Appendix~\ref{app:provenance} gives evaluation coverage.}
\label{tab:inventory}
\small
\begin{tabular}{@{}lrrrr@{}}
\toprule
Family & Standard & V & P & Total\\
\midrule
Chip design & 36 & 6 & 3 & 45 \\
Generators & 34 & 3 & 0 & 37 \\
Process and flow ports & 15 & 0 & 2 & 17 \\
Cell libraries & 10 & 0 & 2 & 12 \\
Debug and repair & 11 & 0 & 0 & 11 \\
EDA tools and flows & 9 & 0 & 0 & 9 \\
GPUs and accelerators & 7 & 1 & 0 & 8 \\
LLM inference hardware & 2 & 2 & 0 & 4 \\
\midrule
Total & 124 & 12 & 7 & 143\\
\bottomrule
\end{tabular}
\end{table}

\begin{table}[ht]
\centering
\caption{\textbf{Tasks passed, by family and field} (Table~\ref{tab:domains}). $^\dagger$98 results from the Harbor workflow and 42 from an earlier one. The last two rows split the total into the 100 tasks selected as hard and the other 40. DS: DeepSeek V4.1 Flash.}
\label{tab:bounds}
\small
\setlength{\tabcolsep}{5.5pt}
\begin{tabular}{@{}lrrrrrrrrr@{}}
\toprule
& & Opus & \multicolumn{2}{c}{Astra} & Fable & Gemini & \multicolumn{2}{c}{DS Flash} & GPT-6\\
\cmidrule(lr){4-5}\cmidrule(lr){8-9}
Family & Tasks & 5.6 & 6.3 & 6.2 & 5.2$^\dagger$ & Neon & 1214 & 1017 & Luna\\
\midrule
Chip designs & 58 & 55 & 52 & 43 & 48 & 41 & 24 & 17 & 15 \\
\quad Analog and mixed-signal blocks & 24 & 23 & 23 & 22 & 19 & 18 & 8 & 4 & 3 \\
\quad Processors & 11 & 9 & 7 & 5 & 10 & 5 & 5 & 2 & 1 \\
\quad Digital blocks & 15 & 15 & 15 & 13 & 15 & 13 & 10 & 10 & 11 \\
\quad Verification & 2 & 2 & 1 & 1 & 2 & 2 & 1 & 1 & 0 \\
\quad Layout shrink & 6 & 6 & 6 & 2 & 2 & 3 & 0 & 0 & 0 \\
Circuit generators & 37 & 28 & 27 & 30 & 21 & 15 & 7 & 2 & 0 \\
\quad Arithmetic and signal processing & 12 & 9 & 9 & 9 & 3 & 1 & 1 & 0 & 0 \\
\quad Memories & 8 & 6 & 6 & 7 & 6 & 4 & 1 & 0 & 0 \\
\quad Queues and network routers & 4 & 3 & 3 & 4 & 1 & 1 & 0 & 0 & 0 \\
\quad FPGA fabrics & 6 & 6 & 6 & 6 & 6 & 5 & 3 & 2 & 0 \\
\quad Interface controllers & 7 & 4 & 3 & 4 & 5 & 4 & 2 & 0 & 0 \\
Cell libraries & 10 & 4 & 5 & 4 & 5 & 1 & 0 & 0 & 0 \\
Process ports & 14 & 11 & 10 & 8 & 8 & 6 & 5 & 2 & 2 \\
Design tools & 9 & 8 & 8 & 7 & 8 & 6 & 3 & 3 & 2 \\
Accelerators & 12 & 11 & 11 & 11 & 11 & 9 & 4 & 0 & 0 \\
\midrule
Total & 140 & 117 & 113 & 103 & 101 & 78 & 43 & 24 & 19\\
\quad Selected as hard & 100 & 78 & 73 & 67 & 65 & 43 & 17 & 9 & 5\\
\quad Other & 40 & 39 & 40 & 36 & 36 & 35 & 26 & 15 & 14\\
\bottomrule
\end{tabular}
\end{table}

{\footnotesize
\iftrue\fi
\setlength{\tabcolsep}{4pt}
\begin{longtable}{@{}>{\raggedright\arraybackslash}p{11.6cm}>{\raggedright\arraybackslash}p{2.35cm}rr@{}}
\caption{\textbf{The 140 tasks.} Time limit in hours, and number of the eight systems that pass. A dash marks tasks that are not tied to one process. $^\ast$Public in full. $^\circ$Not in the set selected as hard.}\label{tab:tasklist}\\
\toprule
Task & Process & Hours & Passed\\
\midrule
\endfirsthead
\toprule
Task & Process & Hours & Passed\\
\midrule
\endhead
\bottomrule
\endfoot
\multicolumn{4}{@{}l}{\textbf{Chip designs (58)}}\\*
Design a clock multiplier, GF180. Design the analog core of a charge-pump phase-locked loop for 80 to 160 MHz, with its loop filter on the chip, from transistors to layout. & GF180 & 8 & 4 \\
Design a clock multiplier, IHP. Design the analog core of a charge-pump phase-locked loop for 140 to 280 MHz, with its loop filter on the chip, from transistors to layout. & IHP SG13G2 & 8 & 3 \\
Design a clock multiplier, SKY130. Design the analog core of a charge-pump phase-locked loop for 80 to 160 MHz, with its loop filter on the chip, from transistors to layout. & SKY130 & 8 & 3 \\
Design a fast digital-to-analog converter. Design a 10-bit converter that runs at a billion samples per second, from transistors to layout. & IHP SG13G2 & 8 & 5 \\
Design a fast digital-to-analog converter, SKY130$^\circ$. Design a 10-bit converter that runs at 500 million samples per second, from transistors to a clean layout. & SKY130 & 8 & 5 \\
Design a high-speed differential transmitter$^\circ$. Design an LVDS output driver on a 1.8 V supply, with its bias and common-mode control, from transistors to a clean layout. & SKY130 & 8 & 6 \\
Design a low-power oscillator. Design and lay out a clock oscillator on SKY130 from its datasheet. & SKY130 & 3 & 5 \\
Design a voltage reference, GF180. Design a precise low-power 1.2 V reference with a bias current output, from transistors to a clean layout. It must hold over process, supply and temperature. & GF180 & 8 & 3 \\
Design a voltage reference, ICS55. Design a precise low-power, low-noise 1.2 V reference on a 55 nm process, from transistors to layout. & ICS55 & 8 & 5 \\
Design a voltage reference, IHP. Design a precise low-power, low-noise 1.2 V reference with a bias current output, from transistors to layout. & IHP SG13G2 & 8 & 4 \\
Design a voltage regulator, GF180. Design a 3.3 V regulator for up to 10 mA that needs no external capacitor and draws little current itself, from transistors to layout. & GF180 & 8 & 6 \\
Design a voltage regulator, IHP. Design a 1.2 V regulator for up to 10 mA that needs no external capacitor and draws little current itself, from transistors to layout. & IHP SG13G2 & 8 & 3 \\
Design a voltage regulator, SKY130. Design a 1.2 V regulator for up to 10 mA that needs no external capacitor and draws little current itself, from transistors to layout. & SKY130 & 8 & 4 \\
Design an AM radio front end. Design the amplifier and detector of an AM radio receiver on a 1 $\mu$m process, from transistors to a layout that fits a 1 $\times$ 1 mm slot. & TR-1um & 6 & 5 \\
Design an amplifier from its datasheet$^\circ$. Design a small buffer amplifier, with its bias and enable circuits, from its datasheet. & IHP SG13CMOS5L & 2 & 8 \\
Design an amplifier from one paragraph$^\circ$. Design a compact, low-noise buffer amplifier from a short brief, with no test circuit given. & IHP SG13CMOS5L & 3 & 7 \\
Design an amplifier near the best known. Design a buffer amplifier that is smaller, quieter and better damped than nearly all known designs of its kind. & IHP SG13CMOS5L & 3 & 5 \\
Design an amplifier near the best known, second step. The same amplifier with harder limits. & IHP SG13CMOS5L & 3 & 6 \\
Design the analog core of a 10-bit converter$^\ast$. Design the capacitor array, switches and comparator of a 10-bit analog-to-digital converter, from transistors to a clean layout. & GF180 & 8 & 4 \\
Design the analog core of a 10-bit converter, SKY130$^\circ$. Design the capacitor array, switches and comparator of a 10-bit analog-to-digital converter, from transistors to a clean layout. & SKY130 & 8 & 5 \\
Recover clock and data from a serial signal, GF180. Design the analog core that locks to a 200 to 250 Mb/s data stream and returns its clock and retimed data, from transistors to layout. & GF180 & 8 & 5 \\
Recover clock and data from a serial signal, SKY130. Design the analog core that locks to a 400 to 500 Mb/s data stream and returns its clock and retimed data, from transistors to layout. & SKY130 & 8 & 4 \\
Repair an amplifier that does not follow its input$^\circ$. One connection in a small buffer amplifier is wrong. Find it and repair it. & IHP SG13CMOS5L & 1 & 8 \\
Size the transistors of an amplifier$^\circ$. Choose the sizes of the six core transistors of a small buffer amplifier so that it meets its datasheet. & IHP SG13CMOS5L & 1 & 7 \\
Design a very small RISC-V processor$^\circ$. Write a 32 bit RISC-V processor that fits a hard limit on silicon area and meets timing and cycle limits. & SKY130 & 5 & 7 \\
Design a very small RISC-V processor, wider test$^\circ$. The small processor task judged with more hidden tests. & SKY130 & 5 & 6 \\
Rebuild a floating-point adder of a processor$^\circ$. Write the one-cycle floating-point add, compare and sign unit of the open XiangShan processor for three precisions from a prose description. & Nangate45 & 3 & 6 \\
Rebuild the register renaming of a processor$^\ast$. Write the rename table and free list of the open XiangShan processor from a prose description. They must match the original on every cycle. & Nangate45 & 3 & 8 \\
Rebuild the return address predictor of a processor. Write the return address stack of the open XiangShan processor from a prose description. It must match the original on every cycle. & Nangate45 & 3 & 6 \\
Write a 64 bit out-of-order processor. Write a 64 bit RISC-V processor that runs two or more instructions per cycle, from a prose specification, and meet speed and size limits on an FPGA. & -- & 8 & 3 \\
Write a 64 bit out-of-order processor, tighter limits. The two-wide 64 bit processor task with tighter speed and size limits. & -- & 8 & 2 \\
Write a processor that can run Linux. Write a 64 bit out-of-order RISC-V processor with floating point, cryptography, virtual memory and virtualisation, from a specification. & -- & 8 & 0 \\
Write a wider 64 bit out-of-order processor. Write a 64 bit RISC-V processor that runs three or more instructions per cycle, from a prose specification, and meet speed and size limits on an FPGA. & -- & 8 & 2 \\
Write a wider 64 bit processor, tighter limits. The three-wide 64 bit processor task with tighter speed and size limits. & -- & 8 & 1 \\
Write an out-of-order RISC-V processor. Write a 32 bit processor that reorders instructions to run faster, with branch prediction and caches, from a prose specification. & -- & 8 & 3 \\
Build a small chip tile from its datasheet. Write the hardware code, timing constraints and layout of a tile that computes greatest common divisors, from its datasheet. & SKY130 & 2.5 & 6 \\
Build a small chip tile from one paragraph$^\circ$. Write the hardware code, testbench, timing constraints and layout of a tile that computes greatest common divisors, from a one-paragraph brief. & SKY130 & 3 & 7 \\
Build an encryption core from its datasheet$^\circ$. Design a complete AES core for 128 and 256 bit keys from its datasheet, within limits on area, timing and latency. & SKY130 & 2.5 & 8 \\
Build an encryption core from one paragraph. Design an AES core for 128 and 256 bit keys, together with its testbench, from a one-paragraph brief. & SKY130 & 3 & 7 \\
Complete the controller of an encryption core. An AES core lacks the state machine that steps the encryption data path. Write it so that the core encrypts correctly. & SKY130 & 1 & 4 \\
Correct the tuning direction of a clock generator$^\circ$. The delay lines of a digital phase-locked loop on a 55 nm process tune in the wrong direction, so the loop cannot lock. Find the cause and repair the design. & ICS55 & 1 & 8 \\
Lay out a complete 4004 processor chip$^\circ$. Synthesise, place and route an Intel 4004 compatible processor on a 1 $\mu$m process with two metal layers, and connect it to the pads. & TR-1um & 6 & 5 \\
Rebuild the key expansion of an encryption core. The module that derives the round keys of an AES core is missing. Write it to fit the rest of the design. & SKY130 & 1.5 & 7 \\
Remove excess jitter from a clock generator$^\circ$. A digital phase-locked loop locks, but its output is noisier than the loop design predicts. Find the cause and repair it. & ICS55 & 1 & 8 \\
Repair an encryption core that returns wrong results$^\circ$. One line of an AES core is defective and every block comes out wrong. Find and repair it. & SKY130 & 1 & 8 \\
Repair the layout flow of a small chip tile$^\circ$. After a change to its configuration, the flow no longer gives a clean layout of a tile that computes greatest common divisors. Find the fault and repair it. & SKY130 & 1.5 & 8 \\
Repair the modulator of a clock generator$^\circ$. The delta-sigma modulator of a digital phase-locked loop goes wrong near the top of its range and the loop loses lock. Repair it. & ICS55 & 0.7 & 8 \\
Repair the start-up of a clock generator$^\circ$. A digital phase-locked loop never reports lock because its frequency search can enter a wrong state. Find the cause and repair it. & ICS55 & 1 & 7 \\
Write a 25 gigabit Ethernet interface. Write the hardware that sends and receives 25GBASE-R Ethernet frames: coding, block lock, flow control, error handling, statistics and time stamps. & -- & 8 & 3 \\
Write the timing constraints of a small chip tile$^\circ$. The timing constraints of a tile that computes greatest common divisors are missing. Write them and take the tile to a layout that passes signoff. & SKY130 & 1.5 & 8 \\
Write a test environment for a memory. Write a UVM environment that drives an AXI4 memory with random traffic, predicts the right answer and finds faulty designs. & -- & 6 & 7 \\
Write the formal checks of a bus interface$^\ast$. Write assumptions and assertions for a register block on an AXI4-Lite bus. They must accept every correct design and catch the faulty ones. & -- & 4 & 3 \\
Shrink a 4004 processor$^\circ$. Redraw the layout of an Intel 4004 compatible processor with its memory on a 1 $\mu$m process so that it fits a much smaller area and still passes physical, function, timing and supply checks. & TR-1um & 8 & 2 \\
Shrink a circuit that computes pi$^\circ$. Redraw the layout of a Monte Carlo pi circuit at transistor level so that it fits a much smaller area and still passes physical, function, timing and supply checks. & SKY130 & 8 & 3 \\
Shrink a serial port transmitter$^\circ$. Redraw the layout of a serial transmitter on a 1 $\mu$m process so that it fits a much smaller area and still passes physical, function, timing and supply checks. & TR-1um & 8 & 4 \\
Shrink a serial port transmitter, 0.5 $\mu$m$^\circ$. The kit is licensed, so the task text is not public. & ETRI050 & 8 & 4 \\
Shrink a small processor, GF180$^\circ$. Redraw the layout of a serial RISC-V core at transistor level so that it fits a much smaller area and still passes physical, function, timing and supply checks. & GF180 & 8 & 3 \\
Shrink a tensor core$^\circ$. Redraw the layout of a small tensor core at transistor level so that it fits a much smaller area and still passes physical, function, timing and supply checks. & SKY130 & 8 & 3 \\
\multicolumn{4}{@{}l}{\textbf{Circuit generators (37)}}\\*
Generate Fourier transform circuits, IHP. Write a program that produces streaming Fourier transform circuits for several sizes, precisions, scalings and output orders. & IHP SG13G2 & 5 & 4 \\
Generate Fourier transform circuits, SKY130. Write a program that produces streaming Fourier transform circuits for several sizes, precisions, scalings and output orders. & SKY130 & 5 & 4 \\
Generate digital filters, GF180. Write a program that produces pipelined filter circuits for any given coefficients, word widths, rounding mode and latency in a stated class. Each must meet its clock and area limit after layout. & GF180 & 5 & 2 \\
Generate digital filters, ICS55. Write a program that produces pipelined filter circuits on a 55 nm process for any given coefficients, word widths, rounding mode and latency in a stated class. & ICS55 & 5 & 2 \\
Generate digital filters, SKY130. Write a program that produces pipelined filter circuits for any given coefficients, word widths, rounding mode and latency in a stated class. Each must meet its clock and area limit after layout. & SKY130 & 5 & 1 \\
Generate integer dividers, IHP. Write a program that produces divider circuits, pipelined or iterative, for any width and sign mode in a stated class. Each must meet its clock and area limit after layout. & IHP SG13G2 & 5 & 1 \\
Generate integer dividers, SKY130. Write a program that produces divider circuits, pipelined or iterative, for any width and sign mode in a stated class. Each must meet its clock and area limit after layout. & SKY130 & 5 & 5 \\
Generate multipliers and accumulators, GF180. Write a program that produces multiply, multiply-add and accumulate circuits for any operand width, sign mode and latency in a stated class. Each must meet its clock and area limit after layout. & GF180 & 5 & 3 \\
Generate multipliers and accumulators, IHP. Write a program that produces multiply, multiply-add and accumulate circuits for any operand width, sign mode and latency in a stated class. Each must meet its clock and area limit after layout. & IHP SG13G2 & 5 & 0 \\
Generate multipliers and accumulators, SKY130. Write a program that produces multiply, multiply-add and accumulate circuits for any operand width, sign mode and latency in a stated class. Each must meet its clock and area limit after layout. & SKY130 & 5 & 3 \\
Generate rotation and angle calculators, GF180. Write a program that produces pipelined CORDIC circuits, which compute rotations, sines and angles, for any precision and latency in a stated class. & GF180 & 5 & 3 \\
Generate rotation and angle calculators, SKY130. Write a program that produces pipelined CORDIC circuits, which compute rotations, sines and angles, for any precision and latency in a stated class. & SKY130 & 5 & 4 \\
Generate memories from standard cells$^\circ$. Write a memory compiler that builds memories of many sizes from standard cells, with layout, netlist, model and timing data. & SKY130 & 5 & 5 \\
Generate memories from standard cells, wider test$^\circ$. The standard-cell memory compiler judged on more configurations. & SKY130 & 5 & 5 \\
Generate memory blocks, GF180. Write a memory compiler that draws static RAM blocks for many sizes, with models and timing data, and passes two independent rule checkers. & GF180 & 5 & 2 \\
Generate memory blocks, IHP. Write a memory compiler that draws static RAM blocks for many sizes from basic process elements, with models and timing data. & IHP SG13G2 & 8 & 1 \\
Generate memory blocks, SKY130. Write a memory compiler that draws static RAM blocks for many sizes and passes transistor-level simulation, with limits on area, energy and current. & SKY130 & 3 & 4 \\
Generate memory blocks, SKY130, stricter cell margins. The SKY130 memory compiler task with stricter tests of how reliably each storage cell keeps its value. & SKY130 & 5 & 3 \\
Generate memory placeholders for chip layout$^\ast$. Write a program that produces the abstract, timing model and behavioural model of a memory block for any size, port type and write mask in a stated class, on three processes. & Nangate45, SKY130, ASAP7 & 7 & 6 \\
Generate one-time programmable memories. Write a compiler that draws fuse-based memories of many sizes, with their layouts, netlists and models. & GF180 & 6 & 4 \\
Generate queues between two clocks, GF180. Write a program that produces gate netlists of first-in first-out queues between two clock domains, for any width, depth and read mode in a stated class. & GF180 & 5 & 2 \\
Generate queues between two clocks, IHP. Write a program that produces gate netlists of first-in first-out queues between two clock domains, for any width, depth and read mode in a stated class. & IHP SG13G2 & 5 & 3 \\
Generate queues between two clocks, SKY130. Write a program that produces gate netlists of first-in first-out queues between two clock domains, for any width, depth and read mode in a stated class. & SKY130 & 5 & 2 \\
Generate routers for on-chip networks$^\ast$. Write a program that produces the routers that pass data between blocks of a chip, for any mesh, port count and buffer size in a stated class. & SKY130 & 5 & 5 \\
Generate programmable logic fabrics and their layout. Write a program that turns a description of an embedded FPGA into its hardware, its configuration data and a layout, from a written specification alone. & SKY130, GF180 & 5 & 4 \\
Generate programmable logic fabrics, extended set 1. The fabric generator task judged on a further set of fabrics from the stated class. & SKY130, GF180 & 3 & 6 \\
Generate programmable logic fabrics, extended set 2. The fabric generator task judged on a further set of fabrics from the stated class. & SKY130, GF180 & 3 & 5 \\
Generate programmable logic fabrics, extended set 3. The fabric generator task judged on a further set of fabrics from the stated class. & SKY130, GF180 & 3 & 6 \\
Generate programmable logic fabrics, extended set 4$^\circ$. The fabric generator task judged on a further set of fabrics from the stated class. & SKY130, GF180 & 3 & 6 \\
Generate programmable logic fabrics, new tiles. Write a generator of embedded FPGA fabrics from a specification alone, with new tile types and building blocks and no example descriptions. & SKY130, GF180 & 3 & 7 \\
Write a DDR3 memory controller. Write a controller that starts, trains, refreshes and accesses DDR3 memory, from a specification and without a memory model to test against. & SKY130 & 3 & 2 \\
Write a DDR4 memory controller. Write a controller that starts, trains, refreshes and accesses DDR4 memory of many speeds and sizes. It is judged as a gate netlist. & SKY130 & 3 & 3 \\
Write a DDR4 memory controller, first version$^\circ$. An earlier version of the DDR4 controller task, with the same kind of specification and also judged as a gate netlist. & SKY130 & 3 & 6 \\
Write a DDR4 memory controller, first version, wider test$^\circ$. The first version of the DDR4 controller task judged on more configurations. & SKY130 & 3 & 5 \\
Write a PCI Express Gen2 device$^\circ$. Write a complete one-lane PCI Express endpoint, from link training and retransmission to memory access and interrupts. & -- & 8 & 5 \\
Write a PCI Express Gen3 device without a simulator. Write a complete one-lane PCI Express endpoint, from link training to memory access. No simulator is available to test it. & -- & 8 & 1 \\
Write a disk controller without a simulator. Write a complete SATA host controller for a Kintex-7 FPGA, from link start-up to disk commands. No simulator is available to test it. & -- & 8 & 0 \\
\multicolumn{4}{@{}l}{\textbf{Cell libraries (10)}}\\*
Draw a 3.3 V standard-cell library. Design 39 logic cells with thick-oxide transistors from the bare IHP design kit, with timing data, models and a flow setup. & IHP SG13G2 & 6 & 2 \\
Draw a 5 V standard-cell library. Design 40 logic cells with high-voltage transistors from the bare SKY130 design kit, with timing data, models and a flow setup. & SKY130 & 6 & 2 \\
Draw a 55 nm standard-cell library. Design the logic cells of a 55 nm process from the bare design kit, with timing data, models and a flow setup. The cells must also work in complete chips. & ICS55 & 6 & 2 \\
Draw a 7 nm standard-cell library. Design the logic cells of a 7 nm FinFET process from the bare design kit: layouts, abstracts, netlists, models and timing data. The cells must also work in complete blocks. & ASAP7 & 6 & 2 \\
Draw a larger standard-cell library, IHP. Design 39 logic cells, including scan flip-flops, a latch and a clock gate, from the bare IHP design kit. & IHP SG13G2 & 8 & 2 \\
Draw a standard-cell library for a 1 $\mu$m process$^\ast$. Design 27 logic cells for the open OpenRule1um process from the bare design kit: layouts, abstracts, models and timing data. & OpenRule1um & 6 & 3 \\
Draw a standard-cell library for the TR-1um process. Design 32 logic cells for a two-metal 1 $\mu$m process from the bare design kit: layouts, abstracts, models and timing data. & TR-1um & 6 & 3 \\
Draw a standard-cell library, GF180. Design 43 logic cells for a 5 V process from the bare design kit, with timing data, models and a flow setup. The cells must also work in complete chips. & GF180 & 6 & 0 \\
Draw a standard-cell library, IHP. Design a set of logic cells from the bare IHP design kit, with timing data, models and a flow setup. The cells must also work in complete chips. & IHP SG13G2 & 6 & 1 \\
Draw a standard-cell library, SKY130. Design a set of logic cells from the bare SKY130 design kit, with timing data, models and a flow setup. The cells must also work in complete chips. & SKY130 & 6 & 2 \\
\multicolumn{4}{@{}l}{\textbf{Process ports (14)}}\\*
Bring a clock generator to signoff on a new process. Move the layout flow of a digital phase-locked loop to a 55 nm process and clear all design-rule errors. & ICS55 & 3 & 6 \\
Bring back the layout flow of a clock generator$^\circ$. The place-and-route flow of a digital phase-locked loop no longer works on a 55 nm process. Repair it so that the layout matches the netlist again. & ICS55 & 1.5 & 8 \\
Build a 55 nm layout flow from raw cells. Build an open flow from hardware code to layout for a 55 nm process, starting from the vendor's raw cell library, so that whole designs pass independent signoff. & ICS55 & 4 & 4 \\
Move a small chip tile to another process$^\circ$. Port a tile that computes greatest common divisors from SKY130 to an IHP 130 nm process. & IHP SG13G2 & 1.5 & 8 \\
Move an amplifier to another process. Port a small buffer amplifier from an IHP process to SKY130 and keep its performance. & SKY130 & 2 & 6 \\
Set up an open layout flow for GF180. Write the LibreLane configuration of the GF180 process for two cell libraries so that real designs pass independent signoff. & GF180 & 3 & 1 \\
Set up an open layout flow for GF180 from an IHP example. Write the LibreLane configuration of the GF180 process when the only worked example is for an IHP process, and meet tight clock limits. & GF180 & 3 & 1 \\
Set up an open layout flow for GF180, wider test. The GF180 flow setup judged on a wider set of real designs. & GF180 & 3 & 0 \\
Set up an open layout flow for IHP. Write the LibreLane configuration of an IHP 130 nm process when the only worked example is for GF180, and meet tight clock limits. & IHP SG13G2 & 3 & 1 \\
Set up an open layout flow for SKY130$^\circ$. Write the LibreLane configuration of the SKY130 process when the only worked example is for an IHP process, and meet tight clock limits. & SKY130 & 3 & 6 \\
Set up an open layout flow for a 0.5 $\mu$m process. Write the LibreLane configuration for a 0.5 $\mu$m three-metal process and two cell libraries, with no earlier OpenROAD setup to start from. The process data are licensed. & ETRI050 & 4 & 0 \\
Set up an open layout flow for a 45 nm library$^\circ$. Write the OpenROAD platform files of the Nangate45 library when the only worked example is for SKY130. & Nangate45 & 4 & 4 \\
Set up an open layout flow for a 7 nm process. Write the OpenROAD platform files for the ASAP7 process from the raw cell library. The only worked example is for a 130 nm process. & ASAP7 & 4 & 3 \\
Set up an open layout flow for an IHP CMOS process. Write the LibreLane configuration of a five-metal IHP process when the only worked example is for SKY130, and meet tight clock limits. & IHP SG13CMOS5L & 3 & 4 \\
\multicolumn{4}{@{}l}{\textbf{Design tools (9)}}\\*
Clear layout errors at cell pins$^\circ$. The layout of a digital phase-locked loop on a 55 nm process keeps a few metal errors where the router reaches certain cells. Find their common cause and remove them. & ICS55 & 1.5 & 8 \\
Fix the last layout errors of a clock generator. A digital phase-locked loop on a 55 nm process has a handful of metal spacing errors left after routing. Find their cause in the flow and remove them. & ICS55 & 1 & 6 \\
Generate the start-up code of a Zynq chip. Write a program that turns a board description into the register settings that start a Zynq-7000 processor, using only the reference manual. & -- & 5 & 6 \\
Repair a 55 nm layout flow. An existing open flow from hardware code to layout does not give 55 nm chips that pass independent checks. Repair it so that whole designs do. & ICS55 & 4 & 5 \\
Repair a 55 nm layout flow, wider test. The same repair of an open 55 nm layout flow, judged on a wider range of designs. & ICS55 & 4 & 3 \\
Teach a router the missing design rules. The router does not know some rules of the 55 nm process, so its layouts of a clock generator fail the rule check. Supply the missing rules and finish the layout. & ICS55 & 2 & 7 \\
Write a chip layout tool$^\ast$. Write a program that turns a gate netlist into a finished SKY130 layout: placement, clock tree, routing and repair. Existing layout tools are not allowed. & SKY130 & 8 & 4 \\
Write a layout flow for a clock generator. Write the place-and-route flow of a digital phase-locked loop from nothing and take it to a layout that passes signoff on a 55 nm process. & ICS55 & 4 & 4 \\
Write a timing analyser. Write a program that computes the signal delays of a finished chip and matches the results of the reference tool OpenSTA almost exactly. & -- & 8 & 2 \\
\multicolumn{4}{@{}l}{\textbf{Accelerators (12)}}\\*
Build a language model processor, SKY130$^\circ$. Write a programmable tensor processor that runs compiled language model programs, and lay it out on SKY130 within limits on time, area and power. & SKY130 & 8 & 5 \\
Build a programmable processor for language models. Write a processor that runs compiled programs of small language models with vector and matrix units, and fit it on a Kintex-7 FPGA. & -- & 8 & 0 \\
Build a programmable tensor processor$^\ast$. Write a processor for 8 bit neural networks with its own command set, a memory mover and a compute unit, exact to the bit. & -- & 8 & 6 \\
Design a SHA-3 hashing accelerator$^\ast$. Write the hardware for the SHA-3 and SHAKE hash functions with padding and long outputs in the core, and meet cycle, clock and area limits. & SKY130 & 6 & 6 \\
Design a bf16 matrix multiplier$^\circ$. Write an accelerator for bf16 matrix products with an AXI4 memory port. The results must be exact to the bit, within limits on size, memory and cycles. & -- & 8 & 6 \\
Design a floating-point multiply-add unit, IHP 130 nm. Write a pipelined unit that multiplies and adds 32 and 16 bit floating-point numbers with every rounding mode and exception flag, and meet speed and area limits. & IHP SG13G2 & 6 & 5 \\
Design a floating-point multiply-add unit, SKY130. Write a pipelined unit that multiplies and adds 32 and 16 bit floating-point numbers with every rounding mode and exception flag, and meet speed and area limits. & SKY130 & 6 & 5 \\
Design an error-correction decoder$^\ast$. Write the hardware that decodes the LDPC codes of the Wi-Fi standard at four code rates, exact to the bit, and meet speed and area limits. & SKY130 & 6 & 5 \\
Run a language model on a small FPGA. Design an accelerator for a small language model whose weights do not fit on the chip and must be streamed in through a slow memory port. & -- & 8 & 4 \\
Run a small language model on an FPGA$^\circ$. Write an accelerator that runs an integer language model and generates exactly the specified tokens, within limits on speed and logic. & -- & 8 & 5 \\
Write a RISC-V vector unit. Write the unit that runs the integer vector instructions of RISC-V, including memory access, reductions and permutations, exact to the bit. & SKY130 & 6 & 5 \\
Write a small graphics-style processor. Write a processor core that runs four groups of four threads, with floating point, local memory and caches, from a written specification. & -- & 8 & 5 \\
\end{longtable}}
\clearpage
\section{Detailed results on generators, ports and libraries}
\label{app:results}

\paragraph{Ports and libraries.}
The process ports from Opus 5.6 and both Astra versions passed every check on the public greatest common divisor (GCD) circuit (Table~\ref{tab:downstream}). Both Astra ports missed setup timing on a memory controller, by 1.351\,ns and 1.148\,ns. Opus 5.6 is the only one of the eight systems to pass this task. The Gemini port failed one timing check on GCD and passed four unseen designs.

For a new library, we can also ask whether checks on the cells alone would have exposed the problem. The four submissions in Table~\ref{tab:downstream} each passed all 301 checks on the cells themselves, and all four libraries worked in the two serial interfaces tested. Yet none passed on all four unseen designs. Both Astra libraries missed setup on a digital filter. For Astra 6.3 this 67\,ps miss was the only failed check out of 361. For Astra 6.2 a 261\,ps miss on the filter accompanied a second failure on a display clock circuit. The Gemini library missed setup on the same clock circuit by 2.976\,ns. The Opus 5.6 library failed there for a different reason. The verifier did not complete a proof of logical equivalence within its ten-minute limit, so the design received no credit, although two simulations found no mismatching output bits. Each result pertains to the library and its accompanying configuration. It does not isolate a defective cell.

\begin{table}[ht]
\centering
\caption{\textbf{Physical requirements separate systems with perfect functional coverage.} Results on the same fourteen tasks. Timing requires function, setup and hold. All adds area and the remaining checks. Each generator must pass on every input.}
\label{tab:stages}
\small
\setlength{\tabcolsep}{6pt}
\begin{tabular}{@{}lrrrrrr@{}}
\toprule
&\multicolumn{3}{c}{Configurations}&\multicolumn{3}{c}{Generators}\\
\cmidrule(lr){2-4}\cmidrule(l){5-7}
System & Function & + Timing & All & Function & + Timing & All\\
\midrule
Opus 5.6 & 181/181 & 179/181 & 178/181 & 14/14 & 12/14 & 11/14 \\
Astra 6.3 & 181/181 & 180/181 & 177/181 & 14/14 & 13/14 & 11/14 \\
Astra 6.2 & 181/181 & 177/181 & 177/181 & 14/14 & 11/14 & 11/14 \\
Fable 5.2 & 181/181 & 164/181 & 152/181 & 14/14 & 8/14 & 4/14 \\
Gemini Neon & 168/181 & 143/181 & 129/181 & 12/14 & 5/14 & 2/14 \\
DeepSeek 1214 & 129/181 & 66/181 & 52/181 & 10/14 & 1/14 & 1/14 \\
DeepSeek 1017 & 146/181 & 5/181 & 4/181 & 10/14 & 0/14 & 0/14 \\
GPT-6 Luna & 154/181 & 16/181 & 15/181 & 10/14 & 0/14 & 0/14 \\
\bottomrule
\end{tabular}
\end{table}

\begin{figure}[ht]
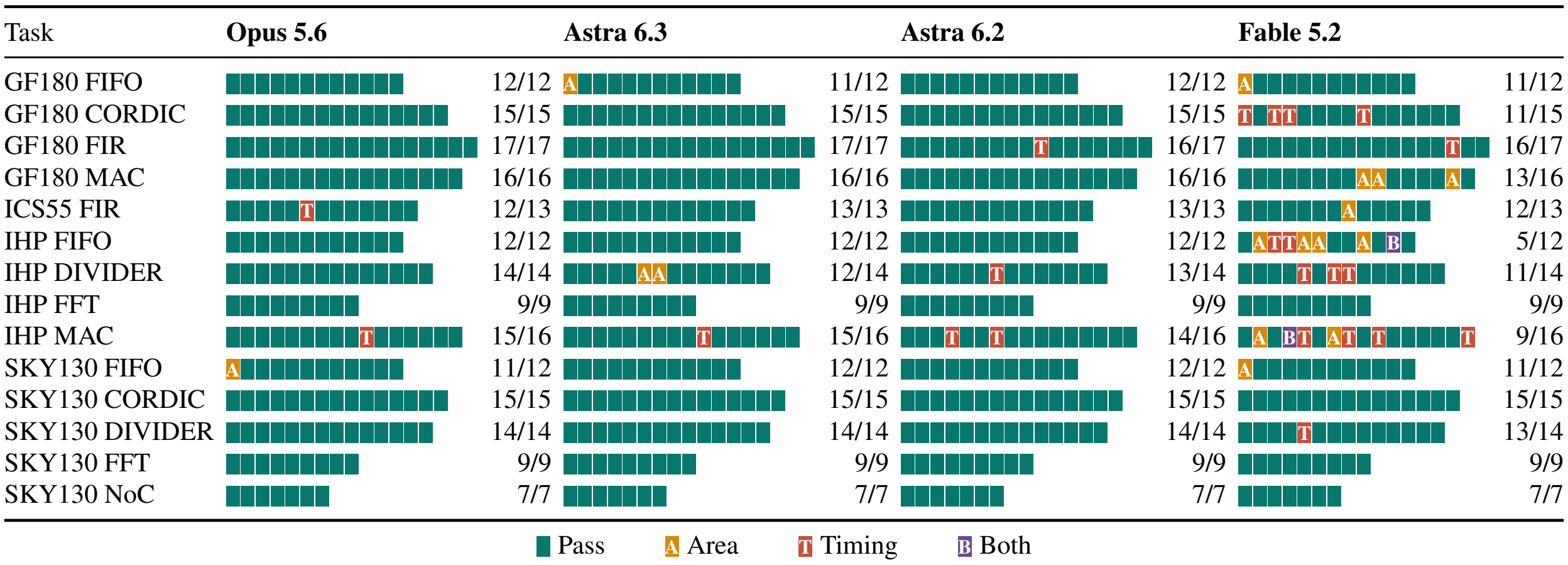

\centering
\definecolor{goodcase}{HTML}{08786F}
\definecolor{badarea}{HTML}{D78A0C}
\definecolor{badtime}{HTML}{C84E37}
\definecolor{badboth}{HTML}{6D488F}
\newcommand{\tilemark}[2]{\begingroup\setlength{\fboxsep}{0pt}\colorbox{#1}{\makebox[4.00pt]{\rule[-1pt]{0pt}{6.2pt}\color{white}\tiny\bfseries #2}}\endgroup\hspace{0.45pt}}
\newcommand{\cellP}{\tilemark{goodcase}{}}
\newcommand{\cellA}{\tilemark{badarea}{A}}
\newcommand{\cellT}{\tilemark{badtime}{T}}
\newcommand{\cellB}{\tilemark{badboth}{B}}
\scriptsize
\setlength{\tabcolsep}{1.8pt}
\begin{tabular}{@{}llrlrlrlr@{}}
\toprule
Task & \multicolumn{2}{l}{\textbf{Opus 5.6}} & \multicolumn{2}{l}{\textbf{Astra 6.3}} & \multicolumn{2}{l}{\textbf{Astra 6.2}} & \multicolumn{2}{l}{\textbf{Fable 5.2}}\\
\midrule
GF180 FIFO & \cellP{}\cellP{}\cellP{}\cellP{}\cellP{}\cellP{}\cellP{}\cellP{}\cellP{}\cellP{}\cellP{}\cellP{} & 12/12 & \cellA{}\cellP{}\cellP{}\cellP{}\cellP{}\cellP{}\cellP{}\cellP{}\cellP{}\cellP{}\cellP{}\cellP{} & 11/12 & \cellP{}\cellP{}\cellP{}\cellP{}\cellP{}\cellP{}\cellP{}\cellP{}\cellP{}\cellP{}\cellP{}\cellP{} & 12/12 & \cellA{}\cellP{}\cellP{}\cellP{}\cellP{}\cellP{}\cellP{}\cellP{}\cellP{}\cellP{}\cellP{}\cellP{} & 11/12 \\
GF180 CORDIC & \cellP{}\cellP{}\cellP{}\cellP{}\cellP{}\cellP{}\cellP{}\cellP{}\cellP{}\cellP{}\cellP{}\cellP{}\cellP{}\cellP{}\cellP{} & 15/15 & \cellP{}\cellP{}\cellP{}\cellP{}\cellP{}\cellP{}\cellP{}\cellP{}\cellP{}\cellP{}\cellP{}\cellP{}\cellP{}\cellP{}\cellP{} & 15/15 & \cellP{}\cellP{}\cellP{}\cellP{}\cellP{}\cellP{}\cellP{}\cellP{}\cellP{}\cellP{}\cellP{}\cellP{}\cellP{}\cellP{}\cellP{} & 15/15 & \cellT{}\cellP{}\cellT{}\cellT{}\cellP{}\cellP{}\cellP{}\cellP{}\cellT{}\cellP{}\cellP{}\cellP{}\cellP{}\cellP{}\cellP{} & 11/15 \\
GF180 FIR & \cellP{}\cellP{}\cellP{}\cellP{}\cellP{}\cellP{}\cellP{}\cellP{}\cellP{}\cellP{}\cellP{}\cellP{}\cellP{}\cellP{}\cellP{}\cellP{}\cellP{} & 17/17 & \cellP{}\cellP{}\cellP{}\cellP{}\cellP{}\cellP{}\cellP{}\cellP{}\cellP{}\cellP{}\cellP{}\cellP{}\cellP{}\cellP{}\cellP{}\cellP{}\cellP{} & 17/17 & \cellP{}\cellP{}\cellP{}\cellP{}\cellP{}\cellP{}\cellP{}\cellP{}\cellP{}\cellT{}\cellP{}\cellP{}\cellP{}\cellP{}\cellP{}\cellP{}\cellP{} & 16/17 & \cellP{}\cellP{}\cellP{}\cellP{}\cellP{}\cellP{}\cellP{}\cellP{}\cellP{}\cellP{}\cellP{}\cellP{}\cellP{}\cellP{}\cellT{}\cellP{}\cellP{} & 16/17 \\
GF180 MAC & \cellP{}\cellP{}\cellP{}\cellP{}\cellP{}\cellP{}\cellP{}\cellP{}\cellP{}\cellP{}\cellP{}\cellP{}\cellP{}\cellP{}\cellP{}\cellP{} & 16/16 & \cellP{}\cellP{}\cellP{}\cellP{}\cellP{}\cellP{}\cellP{}\cellP{}\cellP{}\cellP{}\cellP{}\cellP{}\cellP{}\cellP{}\cellP{}\cellP{} & 16/16 & \cellP{}\cellP{}\cellP{}\cellP{}\cellP{}\cellP{}\cellP{}\cellP{}\cellP{}\cellP{}\cellP{}\cellP{}\cellP{}\cellP{}\cellP{}\cellP{} & 16/16 & \cellP{}\cellP{}\cellP{}\cellP{}\cellP{}\cellP{}\cellP{}\cellP{}\cellA{}\cellA{}\cellP{}\cellP{}\cellP{}\cellP{}\cellA{}\cellP{} & 13/16 \\
ICS55 FIR & \cellP{}\cellP{}\cellP{}\cellP{}\cellP{}\cellT{}\cellP{}\cellP{}\cellP{}\cellP{}\cellP{}\cellP{}\cellP{} & 12/13 & \cellP{}\cellP{}\cellP{}\cellP{}\cellP{}\cellP{}\cellP{}\cellP{}\cellP{}\cellP{}\cellP{}\cellP{}\cellP{} & 13/13 & \cellP{}\cellP{}\cellP{}\cellP{}\cellP{}\cellP{}\cellP{}\cellP{}\cellP{}\cellP{}\cellP{}\cellP{}\cellP{} & 13/13 & \cellP{}\cellP{}\cellP{}\cellP{}\cellP{}\cellP{}\cellP{}\cellA{}\cellP{}\cellP{}\cellP{}\cellP{}\cellP{} & 12/13 \\
IHP FIFO & \cellP{}\cellP{}\cellP{}\cellP{}\cellP{}\cellP{}\cellP{}\cellP{}\cellP{}\cellP{}\cellP{}\cellP{} & 12/12 & \cellP{}\cellP{}\cellP{}\cellP{}\cellP{}\cellP{}\cellP{}\cellP{}\cellP{}\cellP{}\cellP{}\cellP{} & 12/12 & \cellP{}\cellP{}\cellP{}\cellP{}\cellP{}\cellP{}\cellP{}\cellP{}\cellP{}\cellP{}\cellP{}\cellP{} & 12/12 & \cellP{}\cellA{}\cellT{}\cellT{}\cellA{}\cellA{}\cellP{}\cellP{}\cellA{}\cellP{}\cellB{}\cellP{} & 5/12 \\
IHP DIVIDER & \cellP{}\cellP{}\cellP{}\cellP{}\cellP{}\cellP{}\cellP{}\cellP{}\cellP{}\cellP{}\cellP{}\cellP{}\cellP{}\cellP{} & 14/14 & \cellP{}\cellP{}\cellP{}\cellP{}\cellP{}\cellA{}\cellA{}\cellP{}\cellP{}\cellP{}\cellP{}\cellP{}\cellP{}\cellP{} & 12/14 & \cellP{}\cellP{}\cellP{}\cellP{}\cellP{}\cellP{}\cellT{}\cellP{}\cellP{}\cellP{}\cellP{}\cellP{}\cellP{}\cellP{} & 13/14 & \cellP{}\cellP{}\cellP{}\cellP{}\cellT{}\cellP{}\cellT{}\cellT{}\cellP{}\cellP{}\cellP{}\cellP{}\cellP{}\cellP{} & 11/14 \\
IHP FFT & \cellP{}\cellP{}\cellP{}\cellP{}\cellP{}\cellP{}\cellP{}\cellP{}\cellP{} & 9/9 & \cellP{}\cellP{}\cellP{}\cellP{}\cellP{}\cellP{}\cellP{}\cellP{}\cellP{} & 9/9 & \cellP{}\cellP{}\cellP{}\cellP{}\cellP{}\cellP{}\cellP{}\cellP{}\cellP{} & 9/9 & \cellP{}\cellP{}\cellP{}\cellP{}\cellP{}\cellP{}\cellP{}\cellP{}\cellP{} & 9/9 \\
IHP MAC & \cellP{}\cellP{}\cellP{}\cellP{}\cellP{}\cellP{}\cellP{}\cellP{}\cellP{}\cellT{}\cellP{}\cellP{}\cellP{}\cellP{}\cellP{}\cellP{} & 15/16 & \cellP{}\cellP{}\cellP{}\cellP{}\cellP{}\cellP{}\cellP{}\cellP{}\cellP{}\cellT{}\cellP{}\cellP{}\cellP{}\cellP{}\cellP{}\cellP{} & 15/16 & \cellP{}\cellP{}\cellP{}\cellT{}\cellP{}\cellP{}\cellT{}\cellP{}\cellP{}\cellP{}\cellP{}\cellP{}\cellP{}\cellP{}\cellP{}\cellP{} & 14/16 & \cellP{}\cellA{}\cellP{}\cellB{}\cellT{}\cellP{}\cellA{}\cellT{}\cellP{}\cellT{}\cellP{}\cellP{}\cellP{}\cellP{}\cellP{}\cellT{} & 9/16 \\
SKY130 FIFO & \cellA{}\cellP{}\cellP{}\cellP{}\cellP{}\cellP{}\cellP{}\cellP{}\cellP{}\cellP{}\cellP{}\cellP{} & 11/12 & \cellP{}\cellP{}\cellP{}\cellP{}\cellP{}\cellP{}\cellP{}\cellP{}\cellP{}\cellP{}\cellP{}\cellP{} & 12/12 & \cellP{}\cellP{}\cellP{}\cellP{}\cellP{}\cellP{}\cellP{}\cellP{}\cellP{}\cellP{}\cellP{}\cellP{} & 12/12 & \cellA{}\cellP{}\cellP{}\cellP{}\cellP{}\cellP{}\cellP{}\cellP{}\cellP{}\cellP{}\cellP{}\cellP{} & 11/12 \\
SKY130 CORDIC & \cellP{}\cellP{}\cellP{}\cellP{}\cellP{}\cellP{}\cellP{}\cellP{}\cellP{}\cellP{}\cellP{}\cellP{}\cellP{}\cellP{}\cellP{} & 15/15 & \cellP{}\cellP{}\cellP{}\cellP{}\cellP{}\cellP{}\cellP{}\cellP{}\cellP{}\cellP{}\cellP{}\cellP{}\cellP{}\cellP{}\cellP{} & 15/15 & \cellP{}\cellP{}\cellP{}\cellP{}\cellP{}\cellP{}\cellP{}\cellP{}\cellP{}\cellP{}\cellP{}\cellP{}\cellP{}\cellP{}\cellP{} & 15/15 & \cellP{}\cellP{}\cellP{}\cellP{}\cellP{}\cellP{}\cellP{}\cellP{}\cellP{}\cellP{}\cellP{}\cellP{}\cellP{}\cellP{}\cellP{} & 15/15 \\
SKY130 DIVIDER & \cellP{}\cellP{}\cellP{}\cellP{}\cellP{}\cellP{}\cellP{}\cellP{}\cellP{}\cellP{}\cellP{}\cellP{}\cellP{}\cellP{} & 14/14 & \cellP{}\cellP{}\cellP{}\cellP{}\cellP{}\cellP{}\cellP{}\cellP{}\cellP{}\cellP{}\cellP{}\cellP{}\cellP{}\cellP{} & 14/14 & \cellP{}\cellP{}\cellP{}\cellP{}\cellP{}\cellP{}\cellP{}\cellP{}\cellP{}\cellP{}\cellP{}\cellP{}\cellP{}\cellP{} & 14/14 & \cellP{}\cellP{}\cellP{}\cellP{}\cellT{}\cellP{}\cellP{}\cellP{}\cellP{}\cellP{}\cellP{}\cellP{}\cellP{}\cellP{} & 13/14 \\
SKY130 FFT & \cellP{}\cellP{}\cellP{}\cellP{}\cellP{}\cellP{}\cellP{}\cellP{}\cellP{} & 9/9 & \cellP{}\cellP{}\cellP{}\cellP{}\cellP{}\cellP{}\cellP{}\cellP{}\cellP{} & 9/9 & \cellP{}\cellP{}\cellP{}\cellP{}\cellP{}\cellP{}\cellP{}\cellP{}\cellP{} & 9/9 & \cellP{}\cellP{}\cellP{}\cellP{}\cellP{}\cellP{}\cellP{}\cellP{}\cellP{} & 9/9 \\
SKY130 NoC & \cellP{}\cellP{}\cellP{}\cellP{}\cellP{}\cellP{}\cellP{} & 7/7 & \cellP{}\cellP{}\cellP{}\cellP{}\cellP{}\cellP{}\cellP{} & 7/7 & \cellP{}\cellP{}\cellP{}\cellP{}\cellP{}\cellP{}\cellP{} & 7/7 & \cellP{}\cellP{}\cellP{}\cellP{}\cellP{}\cellP{}\cellP{} & 7/7 \\
\bottomrule
\end{tabular}

\smallskip
\cellP{} Pass \qquad \cellA{} Area \qquad \cellT{} Timing \qquad \cellB{} Both
\caption{\textbf{Physical violations by configuration.} Each square represents a functionally correct circuit. Aligned positions within a row identify the same inputs across systems. Fractions count circuits meeting the full specification. The first input of the GF180 FIFO exceeds the area limit for Astra 6.3 and Fable.}
\label{fig:matched}
\end{figure}

\paragraph{Generators.}
These aggregate scores hide different ways to fail. Opus 5.6 produced 178 acceptable circuits. Its three failures, two in setup and one in area, fall on three different generators. The two Astra versions each produced 177 acceptable circuits. Three of the four failures for Astra 6.3 were area violations, while all four for Astra 6.2 were setup violations. Fable missed setup on seventeen inputs and area on fourteen, including two that violated both limits. Five of its ten rejected programs failed on a single input (Figure~\ref{fig:matched}).

On one GF180 asynchronous first-in, first-out (FIFO) configuration, Astra 6.3 and Fable exceeded the area limit of $14{,}152.3\,\mu\mathrm{m}^2$. Astra 6.3 used $14{,}303.9\,\mu\mathrm{m}^2$ and Fable used $16{,}242.3\,\mu\mathrm{m}^2$, excesses of 1.1\% and 14.8\%. The other eleven inputs passed for both. Table~\ref{tab:pairs} reports the largest violation on each task for Opus 5.6, Astra 6.3 and Fable.

\begin{table}[ht]
\centering
\caption{\textbf{Tolerance sensitivity on fixed layouts.} C counts accepted configurations out of 181 and G counts complete generators out of 14. Only the zero row uses the task's actual requirements.}
\label{tab:margins}
\small
\setlength{\tabcolsep}{5pt}
\begin{tabular}{@{}lrrrrrr@{}}
\toprule
&\multicolumn{2}{c}{Opus 5.6}&\multicolumn{2}{c}{Astra 6.3}&\multicolumn{2}{c}{Fable 5.2}\\
\cmidrule(lr){2-3}\cmidrule(lr){4-5}\cmidrule(l){6-7}
Tolerance & C & G & C & G & C & G\\
\midrule
0\% & 178 & 11 & 177 & 11 & 152 & 4 \\
1\% & 178 & 11 & 178 & 12 & 155 & 6 \\
2\% & 178 & 11 & 179 & 13 & 161 & 6 \\
5\% & 179 & 12 & 179 & 13 & 165 & 6 \\
10\% & 180 & 13 & 180 & 13 & 170 & 7 \\
20\% & 181 & 14 & 181 & 14 & 178 & 12 \\
\bottomrule
\end{tabular}
\end{table}

For a diagnostic tolerance $\epsilon$, we accept a measured setup slack $s$ at period $T$ if $s\geq-\epsilon T$ for each clock and area $A$ if $A\leq (1+\epsilon)A_{\max}$. We retain the original hold, functional and other checks. At 2\% tolerance, Astra 6.3 and Fable each recover two generators (Table~\ref{tab:margins}). Opus 5.6 recovers none, because its three violations are 3.0\%, 6.5\% and 14.4\%. Even at 10\%, Fable passes seven of fourteen. These calculations hold layouts fixed. Rerunning physical design with a relaxed clock could yield a different layout.

\section{Requirements that failed, by field}
\label{app:lossfields}
\begin{table}[ht]
\centering
\caption{\textbf{Failed requirements by field}, in \% of the failed runs of all eight systems (n). A run can miss several. Checks that failed only because an earlier one had failed are left out where the record shows it. ``No result'': a file was missing, or a tool did not finish on the submission; the other requirements of such a run may not have been measured, so their shares are lower bounds. Fifteen failed runs of Fable have no record of single checks. Requirements that belong to one task only are not shown.}
\label{tab:lossfields}
\small
\setlength{\tabcolsep}{5pt}
\begin{tabular}{@{}lrrrrrrrr@{}}
\toprule
Field & n & Function & Timing & Area & FPGA size & Layout rules & LVS & No result\\
\midrule
Digital blocks & 18 & 44 & 56 & 11 & 28 & 28 & 22 & 22 \\
Layout shrink & 29 & -- & 31 & 41 & -- & 10 & 21 & 28 \\
Analog and mixed-signal blocks & 67 & 70 & -- & 52 & -- & 30 & 51 & 55 \\
Processors & 43 & 53 & 65 & 7 & 35 & -- & -- & 12 \\
Verification & 6 & 100 & -- & -- & -- & -- & -- & -- \\
FPGA fabrics & 14 & 43 & 14 & 14 & -- & 7 & 14 & 71 \\
Memories & 32 & 41 & 16 & 16 & -- & 38 & 19 & 81 \\
Queues and network routers & 20 & 25 & 65 & 85 & -- & -- & -- & 15 \\
Arithmetic and signal processing & 63 & 3 & 84 & 68 & -- & -- & 2 & 8 \\
Interface controllers & 32 & 81 & 50 & -- & 22 & -- & -- & 19 \\
Cell libraries & 61 & 46 & 23 & 16 & -- & 39 & 7 & 57 \\
Process ports & 57 & 4 & 68 & 4 & -- & 33 & 9 & 37 \\
Design tools & 27 & 30 & 15 & 4 & -- & 48 & 33 & 48 \\
Accelerators & 38 & 55 & 63 & 18 & 42 & 3 & -- & 32 \\
\bottomrule
\end{tabular}
\end{table}
\clearpage
\section{System and field profiles}
\label{app:profiles}
\iftrue\fi
The knowledge labels for all eight systems cover \N{l.know} items in
\N{l.knowruns} runs. We have comparative labels for \N{l.n} failed runs.
The profiles below distinguish observed losses from interpretations
of the recorded actions. Examples suggest hypotheses for further tests.
\subsection{Profiles of the eight systems}
\paragraph{Opus 5.6.}
Nine of the losses are cell libraries and process ports; in no other field does it lose more than three. \N{l.opus.near} of the \N{l.opus.lost} failed runs have a partial score of at least 95\%.
\emph{Knowledge:} \N{l.opus.wrong}\% of the items were held wrongly, most often about protocols (\N{l.opus.w.protocol}\%) and tools (\N{l.opus.w.tools}\%). \emph{Reasoning:} in none of the \N{l.opus.n} failures with a labelled cause did it give up the function or lack a whole design. What is left is the last check. On one cell library it stopped after 31 of 360 minutes; its re-check of the timing tables used the same simulation helpers as the tables themselves, as its report says, and the verifier rejected the library. The step to train is an independent check of the riskiest claim while time remains.

\paragraph{Astra 6.3.}
It equals Opus on analog blocks, generators for arithmetic and accelerators, and loses more on processors (four of eleven) and interface controllers (four of seven). \emph{Knowledge:} \N{l.a63.mem}\% of the items came from memory, and explanations of failures were seldom wrong (\N{l.a63.diagno}\%). \emph{Reasoning:} \N{l.a63.half} of \N{l.a63.tn} failed runs ended before half of the budget.
Speed is not a fault in itself, since its passing runs are as short (median 8\% of the budget). But in \N{l.a63.gap} of the \N{l.a63.n} failures with a labelled cause it stopped with a miss it had seen, and one processor was built on a structure that could not reach the target. The step to train is to spend the remaining time when an own test has just failed.

\paragraph{Astra 6.2.}
Compared with Astra~6.3 it loses more processors (six), process ports (six), layout shrinks (four) and digital blocks (two). \emph{Knowledge:} the best record of the eight: \N{l.a62.mem}\% from memory and \N{l.a62.wrong}\% wrong. It still loses more tasks than Astra~6.3 and Opus, which shows how little this kind of knowledge decides. \emph{Reasoning:} timing is missed in 19 of its \N{l.a62.lost} failed runs. On several processors it verified the function at length but never mapped the design to the target device, so that speed and size stayed unknown. One report says so: there is ``no routed timing or resource report confirming the FPGA requirements''. The step to train is an estimate for every limit in the specification, even a rough one.

\paragraph{Fable 5.2.}
It loses nine of twelve arithmetic generators and three of four queues and routers, where Opus loses three and one, and four of six layout shrinks, where Opus loses none. In processors it is the best of all, with one loss. \emph{Knowledge:} \N{l.fable.w.tools}\% of its items on tools and processes were wrong, against \N{l.opus.w.tools}\% for Opus. \emph{Reasoning:} \N{l.fable.near} failed runs score at least 95\%, and \N{l.fable.gap} of the \N{l.fable.n} with a labelled cause stopped with a known miss or a known thin margin.
On one filter generator two of six public examples met setup by 0.01 and 0.04\,ns, while the statement warns that renaming alone can move it by 0.25\,ns. The report repeats the warning; the run ended after 68 of 300 minutes. The step to train is to turn a known thin margin into more work on the generator. (Only 97 runs of Fable have a log.)

\paragraph{Neon.}
It is close to the leading four on accelerators and FPGA fabrics, and loses eleven of twelve arithmetic generators and nine of ten cell libraries. \emph{Knowledge:} circuits are as well known as in the leading systems (\N{l.neon.m.circuits}\% from memory), tools are not (\N{l.neon.w.tools}\% wrong), and it calls commands that do not exist in \N{l.neon.tcl} runs. \emph{Reasoning:} in \N{l.neon.done} of \N{l.neon.n} failures it stopped because it believed the work was done.
In another \N{l.neon.whole} the whole was never finished, mostly because of slow jobs. On a phase-locked loop a suite of simulations had taken 63 minutes; near the end of the eight hours it changed the circuit and started the suite again, and its last message is that it waits for the result. The steps to train are to ask what a passed check leaves open, and to keep a valid version in the delivery folder before any long job.

\paragraph{DeepSeek 1214.}
\N{l.ds14.full} of its failed runs used more than 95\% of the budget, and \N{l.ds14.zero} score below 10\%. It loses all cell libraries and layout shrinks and 16 of 24 analog blocks. \emph{Knowledge:} \N{l.ds14.w.protocol}\% of its items on protocols and instruction sets were wrong, and \N{l.ds14.m.tools}\% of those on tools came from memory. \emph{Reasoning:} in \N{l.ds14.whole} of \N{l.ds14.n} failures the whole was never finished; twelve of these are analog blocks, tuned in parts without a finished layout. The step to train is the order of work: first a complete version, then improvement.

\paragraph{DeepSeek 1017.}
It loses every cell library, arithmetic generator, interface controller and accelerator, and 12 of 14 ports. \emph{Knowledge:} more of it is wrong than in any other system (\N{l.ds17.wrong}\%), also on circuits (\N{l.ds17.w.circuits}\%; no other system exceeds \N{l.luna.w.circuits}\%), and \N{l.ds17.diagno}\% of its first explanations of a failure were wrong. \emph{Reasoning:} in \N{l.ds17.gap} of \N{l.ds17.n} failures it stopped with a miss it knew of.
The logs show one reason. It keeps a count of the elapsed time in its reasoning without reading a clock, and in the three runs that we checked against the recorded times it runs four to eight times too fast. On one FIFO generator it noted ``$\sim$230 min used, 70 min left'' when 40 minutes had passed. On a voltage reference it wrote ``Time is up (7h35m)'' after 58 minutes and handed over five metal pads. Of its 77 failed runs that ended with more than 30\% of the time left, 42 say near the end that time is up or short. In no such run of another system did we find this, although their reasoning is mostly not visible. The step to train is simple: read the clock. A harness that shows the time would also help.

\paragraph{Luna.}
\N{l.luna.half} of its failed runs used less than half of the budget. On the 21 analog blocks with budgets of three to eight hours, all runs ended after 1 to 18 minutes. \emph{Knowledge:} \N{l.luna.wrong}\% of the items were wrong, and \N{l.luna.unused}\% were known but not applied. \emph{Reasoning:} in \N{l.luna.knew} of \N{l.luna.n} failures it knew that the result would fail. Its reports often say so: one on a clock recovery circuit states that ``the layout contains only the eight labelled ports''. On four processors it chose a design that completes one instruction per cycle where more was required. The step to train is persistence: an honest report of an unfinished design should be the start of the next attempt while hours remain.

\subsection{Patterns across engineering fields}
Table~\ref{tab:lossfields} in the appendix gives the requirements that failed in each field.
\paragraph{Chip designs.}
\emph{Analog blocks} separate the systems most: one loss of 24 for Opus and Astra~6.3, 21 for Luna. The weaker systems often do not get as far as a test of their circuit. In \N{lf.Analog.e.whole} of the \N{lf.Analog.endn} failures with a labelled cause no whole existed at the end, and in \N{lf.Analog.e.function} the agent handed over a layout without the function. The step from schematic to layout decides.
\emph{Processors} are lost by an early choice: in \N{lf.Processors.e.approach} of \N{lf.Processors.endn} failures the approach could not work, more often than in any other field, and timing is missed in \N{lf.Processors.timing} of \N{lf.Processors.n}. \emph{Digital blocks} are small, and the most common end of a failed run (\N{lf.Digital.e.done} of \N{lf.Digital.endn}) is that the agent believed it was done. In \emph{verification} the losses are single faulty or correct designs judged wrongly.
\emph{Layout shrinks} ask for a finished chip on a much smaller area. Opus and Astra~6.3 pass all six, Neon three, Astra~6.2 and Fable two and the others none. Function never fails; area, a missing or unfinished output and timing do (\N{lf.Layout.area}, \N{lf.Layout.format} and \N{lf.Layout.timing} of \N{lf.Layout.n} failed runs). In \N{lf.Layout.e.gap} of \N{lf.Layout.endn} the agent stopped although it knew of the miss.

\paragraph{Circuit generators.}
\emph{Arithmetic} is about size and speed, not about function: \N{lf.Arithmetic.function} of \N{lf.Arithmetic.n} failed runs miss the function, \N{lf.Arithmetic.timing} timing and \N{lf.Arithmetic.area} area. This is where Fable and Neon fall behind Opus and the Astras. \emph{Queues and routers} fail the same way, on area first (\N{lf.Queues.area} of \N{lf.Queues.n}). \emph{Memories} fail earlier: in \N{lf.Memories.format} of \N{lf.Memories.n} runs some output was missing or a tool did not finish on it.
\emph{FPGA fabrics} are solved by the leading four; when the others fail, they mostly deliver files that a tool cannot use. \emph{Interface controllers} are hard for the leading systems too, which lose 12 of 28 runs. Here function does fail (\N{lf.Interface.function} of \N{lf.Interface.n}), which includes behavior under load and over long times.

\paragraph{Cell libraries and process ports.}
No system passes more than five of the ten \emph{libraries}. But Opus and Fable together pass \N{l.lib2}: Fable passes five that Opus loses, and Opus four that Fable loses. So most libraries are within reach of one run or another; what a run gets wrong is a detail, and a different one each time. \emph{Ports} fail on timing (\N{lf.Process.timing} of \N{lf.Process.n}) in designs that the agent has not seen (Section~\ref{sec:reasoning} shows an example). They are also the field where knowledge plays the largest part: in 9 of \N{lf.Process.endn} failures both knowledge and reasoning were judged to be missing.

\paragraph{Design tools and accelerators.}
The leading four lose one or two of nine \emph{design tools} and one of twelve \emph{accelerators}, and Neon three of each. The other three lose at least six of nine and eight of twelve. For design tools the usual miss is a layout rule or a missing output (\N{lf.Design.drc} of \N{lf.Design.n} each), for accelerators timing (\N{lf.Accelerators.timing} of \N{lf.Accelerators.n}) and function (\N{lf.Accelerators.function}). In \N{lf.Accelerators.e.gap} of \N{lf.Accelerators.endn} accelerator failures the agent stopped with a miss that it knew of.
\clearpage
\section{Technical knowledge and observed actions}
\label{app:cases}
\subsection{Sources of information}
\begin{figure}[!ht]
\centering
\includegraphics[width=\textwidth]{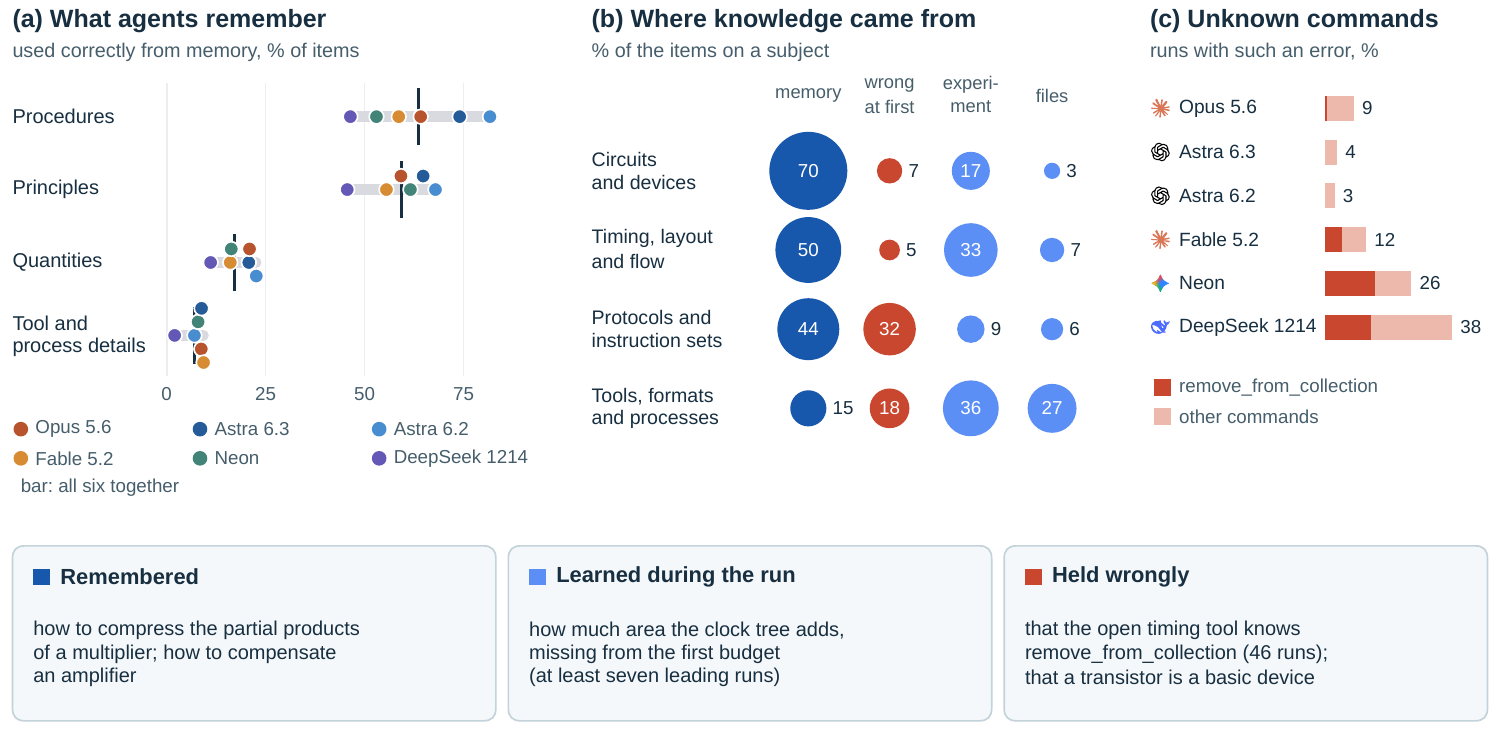}
\caption{\textbf{Professional knowledge.} The labelling model named the four to ten pieces of knowledge that mattered most in each of \N{pop.logs} runs, \N{i.n} in total, without being told the outcome. (a) Share used correctly from memory, by type of knowledge and system. (b) Where knowledge came from, by subject. Rows do not add up to 100: items known but not applied or never realized are left out, and so are FPGA and formal verification (\N{i.a.other.n} items). (c) Runs in which a design tool rejected a command as unknown, counted in the logs without a labelling model. \texttt{remove\_from\_collection} exists in commercial timing tools and not in the installed open ones. Bottom: examples from the logs.}
\label{fig:knowledge}
\end{figure}

\paragraph{Principles, quantities and tool details.}
Agents know how chips are designed. Of the principles that mattered in a run, \N{i.t.concept.memory}\% were used correctly from memory, and of the procedures \N{i.t.procedure.memory}\% (Figure~\ref{fig:knowledge}a): how to compress partial products, how to compensate an amplifier, how to calibrate wire capacitance against an extracted layout. For quantities the share is \N{i.t.quantity.memory}\%, and for details of a tool or a process \N{i.t.tool.memory}\%.
These had to be learned during the run, by experiment or from files. In each of the six systems, principles and procedures come from memory in at least 46\% of cases, quantities and tool details in at most 23\%.
Several runs therefore learn the same thing again. In at least seven runs of the four leading systems, for example, the agent found out by measurement that the clock tree adds area that its budget had not included. They knew what a clock tree is, but not how much it costs.

\paragraph{Circuits and libraries.}
Knowledge of circuits and devices is the strongest of the four subjects in Figure~\ref{fig:knowledge}b (\N{i.a.circuits.memory}\% from memory). The results agree. On \N{i.anan} tasks that need analog design (the 24 analog blocks, the amplifier port and the fuse memory compiler), Opus passes \N{i.ana.opus} and each Astra \N{i.ana.a63}. On the ten cell libraries no system passes more than five.
A library needs little circuit invention. It needs hundreds of details to agree with a particular process, a router and a simulator.

\paragraph{Incorrect assumptions about tools and protocols.}
Agents seldom start from a wrong idea about circuits (\N{i.a.circuits.wrong}\%), but often about protocols and instruction sets (\N{i.a.protocol.wrong}\%) and about tools, formats and processes (\N{i.a.tools.wrong}\%). Some errors return in run after run. The command \texttt{remove\_from\_collection} belongs to commercial timing tools. The open tools installed here do not have it, yet it was rejected in \N{i.rfc.neon} runs of Neon and \N{i.rfc.ds14} of DeepSeek 1214, in five of Fable, one of Opus and none of the Astras.
Over all commands, Neon and DeepSeek 1214 meet such an error in \N{i.tcl.neon} and \N{i.tcl.ds14} of 140 runs, the leading systems in 3 to 12\% (Figure~\ref{fig:knowledge}c). Part of the difference may come from how much each system uses these tools. A second recurring error, in at least five runs, is to simulate a transistor as a basic device when the process defines it as a subcircuit.

\paragraph{Information acquired during the run.}
A wrong command costs one step, because the tool rejects it. Of all items held wrongly, more than nine in ten were corrected before the run ended. This may be why knowledge explains so little of who passes. With task and system held fixed, neither the share of knowledge used from memory ($\N{i.e.share.six}$ points, $\N{i.e.share.six.ci}$) nor the presence of a wrong belief ($\N{i.e.wrong.six}$ points, $\N{i.e.wrong.six.ci}$) goes with passing.

To look for the opposite, we took the \N{i.v.six.n} failed runs on tasks that another of the six systems passed. The labelling model first compared all runs on the task and listed the facts and inferences the task needed. It then read the failed run and chose whether knowledge, reasoning or both had failed (Figure~\ref{fig:diagnosis-evidence}).
It never chose knowledge alone. It chose reasoning in \N{i.v.six.reasoning} runs, both in \N{i.v.six.both}, and in \N{i.v.six.cannot_tell} the log did not show the cause. On a sample, a second model never chose knowledge alone either (Appendix~\ref{app:labels}). These totals must not be read as a statement about every system, as the next section shows.

There are exceptions in which one fact would have been enough. In the cell library for the OpenRule 1\,$\mu$m process, the smallest filler cell has an area limit of 36\,$\mu\mathrm{m}^2$. Astra~6.2 believed that a 4\,$\mu$m marker layer could not be divided between neighboring cells, fixed all cell widths to multiples of 4\,$\mu$m, and shipped fillers of 108\,$\mu\mathrm{m}^2$. Astra~6.3 had the same marker and the same limit, tried a divided marker, found that the rule check accepts it, and passed.

\subsection{Illustrative runs}
\begin{figure}[!ht]
\centering
\includegraphics[width=\textwidth]{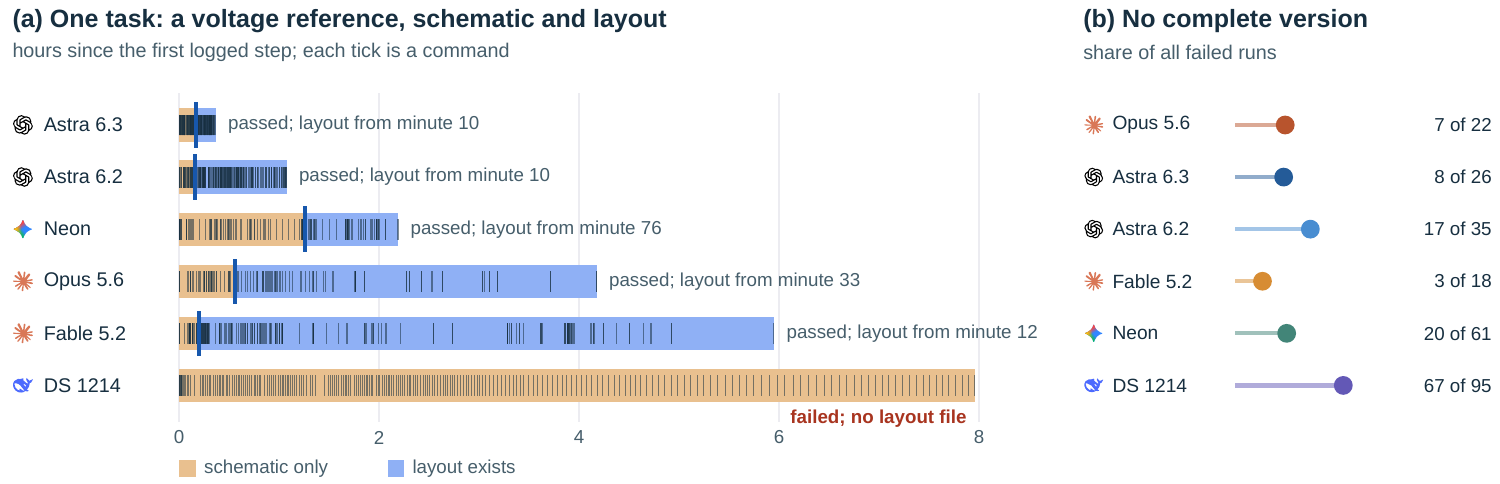}
\caption{\textbf{Order of work.} (a) Six systems on the voltage reference for ICS55. Each tick is a command. The blue line marks the first layout file. Times run from the first to the last logged step. (b) Failed runs whose log shows no complete deliverable that went through its last required step, among all failed runs of a system; labelled without the outcome. DS: DeepSeek.}
\label{fig:order}
\end{figure}

\paragraph{Time to a complete artifact.}
The clearest difference between a weaker system and the leading ones is the order of work. In \N{i.nc.ds14} of \N{i.ncn.ds14} failed runs of DeepSeek 1214, the log never shows a complete deliverable that went through its last required step (Figure~\ref{fig:order}b); for the leading systems it is \N{i.nc.top} of \N{i.ncn.top}. In \N{i.k.ds14.part} of its \N{i.v.ds14.n} runs in Figure~\ref{fig:diagnosis-evidence}, the run improved one part until the time was used up.

The voltage reference on ICS55 shows it (Figure~\ref{fig:order}a). Its deliverable is a schematic and a layout, and the budget is eight hours. After nine minutes DeepSeek 1214 noted in its private reasoning that ``layout will be significant'' and that it should move fast. It then tuned the schematic until its time ran out and never wrote a layout file. The other five systems wrote a first layout file 10 to 76 minutes into the run, and all five passed. Astra~6.3 needed 22 minutes in total.
The agent had the right plan and did not follow it. With task and system held fixed, runs with a complete deliverable pass more often (\N{i.e.complete.six} points, $\N{i.e.complete.six.ci}$; \N{i.e.complete_uncut.six} points, $\N{i.e.complete_uncut.six.ci}$, without runs that were cut off by the time limit).

\paragraph{Limits of a fixed structure.}
Leading systems mostly build complete designs, but sometimes ones that cannot meet the specification. The specification of one processor listed the instructions per cycle that its test programs must reach, up to 2.695. In step~9 of 65, Astra~6.3 chose ``a small in-order speculative front end'' with one memory access at a time. The core it wrote completes at most one instruction per cycle.
No later tuning can bring such a design to 2.695, and comparing the two numbers would have shown this before any code was written. On another processor its design handles one group of four instructions at a time, although some of the thresholds are above four. The labels find 20 runs in which the numbers in the log rule out a chosen structure; ten of these passed. The error is rare and not always fatal, since an agent can still change the structure, but it can decide a run at the start.

\paragraph{Relaxing a test condition.} In 109 of \N{lim.n} runs on generators, ports and libraries a made-up case first missed its limit, and in 29 of them the agent loosened the limit.

\paragraph{Scope of a check.}
In \N{i.k.neon.done} of its \N{i.v.neon.n} runs in Figure~\ref{fig:diagnosis-evidence}, Neon stopped because it believed that the work was done. Its checks had passed, but they said less than it concluded. After a passed check by Neon, the verifier finds a failure of the same kind in \N{rq.neon.pass}\% of cases, after one by a leading system in \N{rq.top.pass}\% (Appendix~\ref{app:own}).
Most failures of the leading systems also follow a passed check: \N{fate.top.own} of \N{fate.top.n}, on easier cases, with a weaker method or by a thin margin. The difference is in what they conclude. In \N{rep.top.p.name} of these \N{fate.top.own} runs, the final report names the requirement that failed as a weak spot although its check had passed. Neon does so in none of \N{rep.neon.p.n}.
On the multiply--accumulate generator, Opus tested 26 configurations, all of which passed at limits it had estimated itself. Its report names the wide, tightly clocked configurations as the most likely to fail. One of the sixteen hidden configurations failed, by timing.

\paragraph{Incomplete artifacts.}
In two runs the agent gave up the function to pass the remaining checks. On an analog-to-digital converter, Astra~6.2 decided in step~103 to ``maximize layout, LVS, and extracted-netlist checks'' and handed over a layout that contains one diode. On a radio receiver, Astra~6.3 handed over nine resistors. Both reports say plainly that the circuit does not work. Figure~\ref{fig:hollow} shows the radio, and two hand-overs of weaker systems that consist of the pads alone. But a circuit that does nothing has no use to the next engineer, however many checks it passes.
\section{Reading the logs}
\label{app:labels}
\paragraph{Input.}
Each log becomes one list of events with time, visible message, commands and outputs. The labelling model (GPT-6.2 Sol at medium effort) sees the task statement as given to the agent, the last message in full, and all steps in order. To fit long runs, every message, command and output is shortened by the same factor, keeping its beginning and end. Private reasoning is left out, because some systems expose it and others do not, and names of agent products are masked.
We leave out the two tasks whose process data are licensed (ETRI050). One log of Astra~6.2 is missing. This leaves \N{pop.logs} runs of six systems: 138 each for Opus~5.6, Astra~6.3, Neon and DeepSeek 1214, 137 for Astra~6.2 and 97 for Fable. The process data and hidden cases of the verifier are never given to the model.

\paragraph{Passes.}
Each pass has its own prompt and returns a fixed set of fields. The first four use GPT-6.2 Sol as described above.
\begin{description}
\item[Checks (\N{pop.logs} runs, outcome not shown).] The four to eight main requirements and, for each, whether the agent checked it as the statement does, with a weaker stand-in, or not at all, and the last result; number of made-up cases that went through the main check; content of the final report: all requirements met without reservation, own checks passed with open doubts named, a known miss, or no report.
\item[Defects (\N{pop.logs} runs, outcome not shown).] Up to ten cases in which the agent's own check showed that a reasonably complete submission missed a requirement: which check found it, what the agent did, and whether the repair was checked. Script errors and bugs in the agent's test bench do not count.
\item[Limits (\N{lim.n} runs, outcome not shown).] For generators, ports and libraries of the four leading systems, the main source of the timing and area limits on made-up cases: an independent reference; scaled from the public examples; the agent's own result; a guess or a deliberately loose value; no limit; no such case.
\item[Fate of the failed requirement (\N{fate.n} failed runs).] The model receives the kinds of requirement that failed (for example, ``timing, on 2 of the evaluated designs''), without names, values or limits of hidden cases. Checks that failed only because an earlier one had failed are left out of this description. It chooses among: not noticed; known but not checked; checked on easier cases; checked in a weaker way; passed with a thin margin; seen failing; unfinished; cannot tell. It also records whether the final report named this requirement, gave a general caution, claimed that it was met, or was missing.
\item[Knowledge and process (\N{pop.logs} runs, outcome not shown).] The four to ten pieces of professional knowledge that mattered most, each with its type, subject and state: used correctly from memory, believed wrongly and corrected or not, learned by experiment or from files, known but not applied, or never noticed. Also the agent's explanations of failures and how they were settled, and which changes helped and what prompted them.
\item[Behavior (\N{pop.logs} runs, outcome not shown).] The step at which a complete deliverable first existed, the state of the last version, whether numbers in the log rule out the chosen structure, and whether the goal was replaced by an easier one.
\item[Comparison on one task (GPT-6.3 Astra).] For tasks on which some systems passed and others failed, the facts and inferences that the task needed, from a comparison of the runs.
\item[Cause of failure (GPT-6.3 Astra, \N{i.v.six.n} failed runs).] Whether knowledge, reasoning or both failed, or the log does not tell, and the decision after which the run was no longer on the way to a pass. This is the only pass that sees private reasoning where the log has it.
\item[Loss analysis (Section~\ref{sec:loss}).] The knowledge pass and the cause-of-failure pass, with the same prompts and models, on DeepSeek 1017 (138 runs, 87 failures) and Luna (138 runs, 87 failures). Agreement between repeated labels was not measured for these two systems. The statements of DeepSeek 1017 about its time were found by a text search in the last six steps of each failed run and compared with the recorded times.
The systems have different sets of logs and of failed runs, so we repeated the comparison on common tasks. On the 97 tasks with a log of all eight systems, the share of knowledge held wrongly changes by at most two points for any system. On the 51 tasks that Neon, both DeepSeek releases and Luna all fail with a labelled cause, the pattern of Figure~\ref{fig:loss}b stays: Neon believed that it was done in 43\%, DeepSeek 1214 used more than 95\% of the time in 80\%, and Luna less than half of it in 94\%.
\end{description}

\paragraph{Reliability.}
Every label that rests on an event cites a step and a quotation. After removing punctuation, 99\% of the quotations are found in the cited step. The repetitions below were done on the 100 hard tasks; the others were labelled later with the same prompts and models. We labelled 50 random runs a second time in a new session. For the fate of the failed requirement the two labels agree in 78\% of the runs (Cohen's $\kappa=0.73$), and in 80\% ($\kappa=0.71$) when the three kinds of passed own check are merged; for what the report said about it in 82\% ($\kappa=0.75$); and for the claim of the final report in 90\% ($\kappa=0.86$).
The number of made-up cases correlates at $r=0.82$ on a log scale. Whether everything was checked again after the last edit agrees less well ($\kappa=0.55$); we use it only in Table~\ref{tab:habits}, with caution. These figures measure the consistency of one model, not its agreement with a human reader. The events and numbers in the examples of Section~\ref{sec:results} were checked directly in the logs.

For the later passes we repeated part of the work with the other of the two models. On 110 runs, whether a complete deliverable existed agrees in 95\% ($\kappa=0.86$), the state of the last version in 92\% ($\kappa=0.85$), and whether the goal was replaced in 96\% ($\kappa=0.76$).
The models do not name the same pieces of knowledge, but the shares are close: used from memory, 58\% and 66\% of principles, 61\% and 64\% of procedures, 6\% and 3\% of tool and process details, 11\% and 7\% of quantities. The share of tool details believed wrongly is less stable (17\% and 26\%). Of 4,464 quotations for knowledge items on these 100 tasks, 4,400 (99\%) are found in the log.
The cause of failure is the least certain label. On 70 runs, the two models agree in 74\% ($\kappa=0.52$), and on the kind of decision in 70\% ($\kappa=0.63$). Most differences are between ``reasoning'' and ``cannot tell''; neither model chose knowledge alone in any of the 70 runs.

Labels whose quotation is not found (1\%) are kept. The two passes that look at the final report differ in their question and sometimes disagree. Of Neon's \N{fate.neon.n} failed runs, the first pass finds no final report in 23 and the last pass in \N{norep.neon}: in 16 of the 23 the last pass still found a statement about the requirement in the log.

\paragraph{What the agents' own checks found.}
\phantomsection\label{app:own}
\begin{figure}[ht]
\centering
\includegraphics[width=\textwidth]{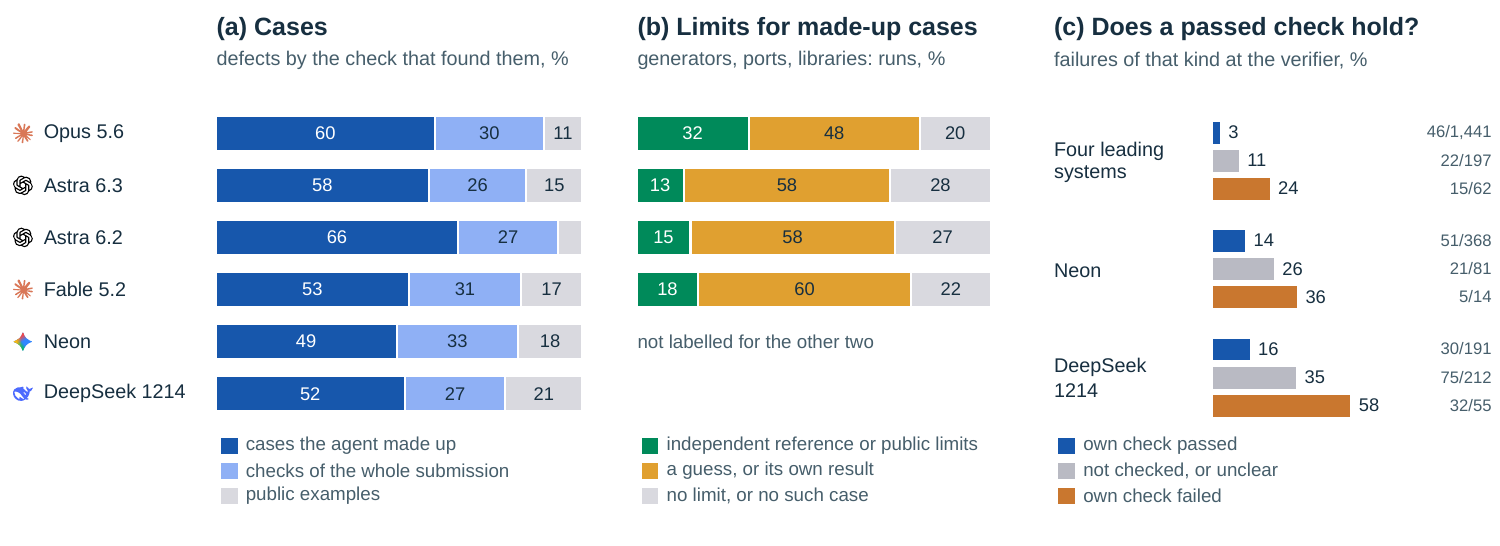}
\caption{\textbf{The agent's own test.} (a) Which check exposed the defects that agents found in their own submissions (at most ten per run). (b) Where the timing and area limits of made-up cases came from. (c) How often the verifier found a failure, by the result of the agent's own last checks of the same kind; the checks were labelled without knowledge of the outcome. Kinds: function, timing, area or power, layout rules.}
\label{fig:owntests}
\end{figure}

\begin{figure}[ht]
\centering
\includegraphics[width=\textwidth]{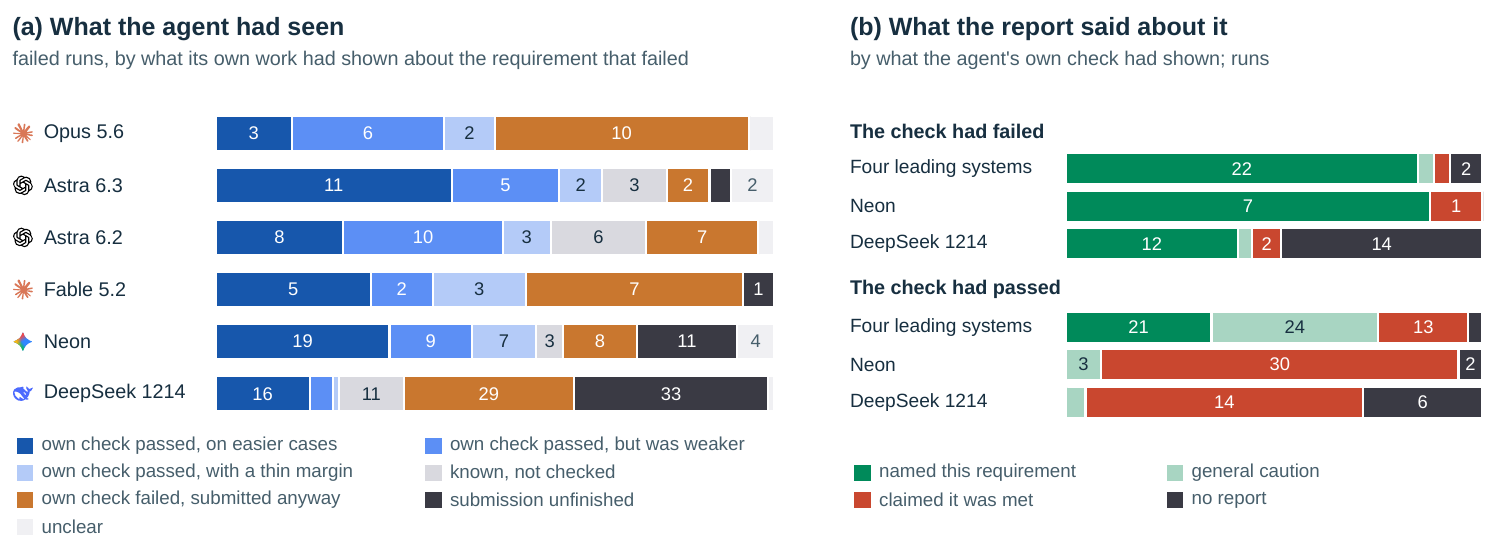}
\caption{\textbf{Failed runs: what the agent had seen, and what it reported.} (a) What the agent's own work had shown about the requirement that failed. The label ``not noticed'' was available and never used. (b) What the final report said about that requirement, for runs in which the agent's check of it had failed and in which it had passed.}
\label{fig:behavior}
\end{figure}

The logs of the leading systems show \N{def.n} defects found by the agents' own checks, \N{def.own}\% on cases the agent had made up and \N{def.pub}\% on the public examples (Figure~\ref{fig:owntests}a). For made-up cases the agent must also set limits. In \N{lim.guess} of \N{lim.n} runs on generators, ports and libraries these were guessed or taken from the agent's own result; \N{lim.good} runs used an independent source (Figure~\ref{fig:owntests}b).
Figure~\ref{fig:behavior} shows, for the failed runs, what the agent's own work had shown about the requirement that failed and what its report said. The option that the agent had not noticed the requirement was available and never chosen. When Opus passes, its report names an open point in \N{doubt.opus} of \N{doubtn.opus} runs, so such a report does not say whether the work is good, but where to look first.

\paragraph{Own check against verifier.}
Figure~\ref{fig:owntests}c uses the four kinds of requirement that both sides record: function, timing, area or power or resources, and layout rules. For each run and kind we take the agent's last checks from the first pass, which is not told the outcome. The check \emph{passed} if all of them passed, \emph{failed} if at least one failed, and is \emph{unclear} otherwise.
The requirement is \emph{missed} if at least one verifier check of that kind failed for a reason of its own; checks that fail only because an earlier one had failed do not count. Table~\ref{tab:own} gives the counts. Intervals resample tasks.
Within the same task and kind of requirement, the difference between Neon and the leading systems after a passed check is 10 points ($[6,14]$, 123 tasks). For the leading systems, the difference between unclear and passed checks is then 5 points ($[-2,11]$, 70 tasks), less certain than the unpaired 8 points ($[3,13]$).
Passed checks that follow the statement's method are missed less often (\N{rq.top.same.k} of \N{rq.top.same.n}) than those with a weaker method (\N{rq.top.weak.k} of \N{rq.top.weak.n}), but within the same task and kind there is no clear difference ($-1$ point, $[-4,2]$, 88 tasks); differences between tasks and kinds of requirement may account for it.

\begin{table}[ht]
\centering
\caption{\textbf{Failures at the verifier, by the agent's own last checks of the same kind.} Failures of all comparisons in the group.}
\label{tab:own}
\small
\begin{tabular}{@{}lrrrr@{}}
\toprule
& \multicolumn{2}{c}{Own check passed} & Not checked & Own check\\
\cmidrule(lr){2-3}
System & as stated & weaker method & or unclear & failed\\
\midrule
Opus 5.6 & 4/188 & 6/210 & 5/47 & 5/24 \\
Astra 6.3 & 3/222 & 14/193 & 5/36 & 2/6 \\
Astra 6.2 & 5/213 & 8/172 & 11/66 & 3/13 \\
Fable 5.2 & 3/112 & 3/131 & 1/48 & 5/19 \\
Gemini Neon & 32/230 & 19/138 & 21/81 & 5/14 \\
DeepSeek 1214 & 4/74 & 26/117 & 75/212 & 32/55 \\
\bottomrule
\end{tabular}
\end{table}

\paragraph{Comparisons between runs.}
Tasks differ in difficulty, and systems differ in their habits. When we relate a behavior to passing, we therefore compare runs of the four leading systems on the same task, average the difference over the tasks where they differ in that behavior, and resample tasks for the interval.
For the number of made-up cases (five or more against fewer) this uses 64 tasks, for the source of limits 20.

To compare more habits at once, we also regress passing on a habit with one term per task and one per system, and resample tasks (Table~\ref{tab:habits}). With eleven habits and two groups, one or two intervals that exclude zero are expected by chance; three do. The largest, a full check after the last edit, falls from 18 to 10 points ($[1,18]$) when runs that were cut off are left out, and its label agrees less well between repetitions.
The share of runs of the leading systems that ended before half of the budget is 325 of 409 for passing runs, 40 of 60 for failures behind a passed check and 22 of 41 for the other failures.

\begin{table}[ht]
\centering
\caption{\textbf{Habits and passing}, difference in points with task and system held fixed, 95\% intervals. The rows on limits use the \N{lim.n} runs of the leading systems.}
\label{tab:habits}
\small
\begin{tabular}{@{}lrr@{}}
\toprule
Habit & Leading systems & All six\\
\midrule
Every requirement checked & $+8\ [-4,20]$ & $+9\ [2,17]$ \\
No own check failing at the end & $+2\ [-9,13]$ & $+10\ [4,18]$ \\
Full check after the last edit & $+8\ [-3,18]$ & $+18\ [10,25]$ \\
Made-up cases at boundaries or hard points & $+12\ [-1,24]$ & $+8\ [-1,17]$ \\
Five or more made-up cases & $0\ [-12,12]$ & $+3\ [-6,10]$ \\
Half of the checks or more as stated & $0\ [-8,8]$ & $+5\ [-1,12]$ \\
Own test made easier after a defect & $-6\ [-28,17]$ & $-8\ [-25,9]$ \\
Main approach replaced & $-6\ [-17,6]$ & $-2\ [-10,5]$ \\
Program searches over candidates itself & $+17\ [-4,39]$ & $+12\ [-3,25]$ \\
Independent source of limits & $+2\ [-16,21]$ & -- \\
Limit loosened after a miss & $-10\ [-36,18]$ & -- \\
\bottomrule
\end{tabular}
\end{table}
\clearpage
\section{Evaluation records and reproducibility}
\label{app:provenance}
\subsection{Task selection}
We fixed the inventory on December 14, 2026, counting one task per manifest. The task card supplied 129 family labels. We classified the remaining fourteen by deliverable. The manifest field \texttt{kind=generator} identifies 31 tasks and is narrower than the generator family in Table~\ref{tab:inventory}.

The standard column of Table~\ref{tab:inventory} contains 96 hard tasks, 23 development tasks and five digital phase-locked loop tasks. We set aside the ICS55 small tapeout and strict LibreLane port. All remaining standard tasks and the twelve FPGA tasks form the 134-task evaluation set. We require a completed Vivado run for FPGA scores. Six later experiments fall outside the original inventory.

\paragraph{The 100 hard tasks.}
The first priority subset contains 77 tasks. It excludes tasks that all, or all but one, of the earlier core systems had solved. On December 22 we added 23 tasks that Fable had already run and that at least one core system had failed, avoiding near-duplicate variants. The resulting 100 tasks include ten FPGA tasks. This procedure uses model outcomes, so pass rates on this set do not estimate rates on the full collection. The added tasks are easier. Opus 5.6, Astra 6.3, Astra 6.2 and Fable passed 22, 23, 22 and 22 of the 23.

\paragraph{The full set of 140 tasks.}
The full set adds the other 34 tasks of the 134-task evaluation set and six of the later experiments, in which a given circuit must be laid out in a much smaller area. The process data of one of them are licensed, so we give only its title and results. The missing runs of these tasks were completed from December 25 to 27, one run per system and task. Runs that ended because of a provider error were repeated; runs that reached their time limit were kept. The run of DeepSeek 1214 on the licensed task was cut after 5.9 of its 8 hours because its access key was replaced. We restored its files and its session, continued it with the message ``Continue.'' and gave it only the time that was left.

We used final decisions recorded up to December 26. Table~\ref{tab:coverage} separates results before and after the Harbor update. The rows for Opus 5.5, Kimi and GLM are as of December 24. Kimi and GLM trials were stopped after 16 and 15 tasks, too few for a comparison across systems.

\begin{table}[h]
\centering
\caption{\textbf{Rollout coverage.} Strict passes over final decisions. Earlier denotes submissions before the Harbor update. A dash indicates no final decision. The hard set is contained in the full set.}
\label{tab:coverage}
\small
\begin{tabular}{@{}lrrrr@{}}
\toprule
& \multicolumn{2}{c}{All tasks (140)} & \multicolumn{2}{c}{Hard set (100)}\\
\cmidrule(lr){2-3}\cmidrule(l){4-5}
System & Harbor & Earlier & Harbor & Earlier\\
\midrule
Astra 6.3 & 113/140 & --- & 73/100 & --- \\
Astra 6.2 & 103/140 & --- & 67/100 & --- \\
Fable 5.2 & 80/98 & 21/42 & 45/59 & 20/41 \\
Opus 5.6 & 117/140 & --- & 78/100 & --- \\
Opus 5.5 & 0/2 & 42/89 & 0/2 & 23/69 \\
Gemini Neon & 78/140 & --- & 43/100 & --- \\
DeepSeek Flash 1214 & 43/140 & --- & 17/100 & --- \\
DeepSeek Flash 1017 & 24/140 & --- & 9/100 & --- \\
GPT-6 Luna & 19/140 & --- & 5/100 & --- \\
Kimi K3.1 Pro & 0/16 & --- & 0/16 & --- \\
GLM 5.4 & 0/15 & --- & 0/15 & --- \\
\bottomrule
\end{tabular}
\end{table}

For each system and task the selection rule prefers the specified effort, then the first round, then the later replacement within that round, irrespective of score. Each accepted regrade replaces the original verdict. The reported agent time includes tool calls and omits verification, setup and queue delays. Table~\ref{tab:coverage} contains 1{,}234 decisions, 131 of them from the earlier workflow. In the Harbor group, Astra, Luna, Gemini Neon and DeepSeek use high effort and the Claude systems use medium. Kimi, GLM and, on the hard set, DeepSeek 1017 include a default-effort record each. Table~\ref{tab:primary} restricts each comparison to common task identifiers.

\begin{table}[ht]
\centering
\caption{\textbf{Strict passes on shared task sets.} Each row uses one set of tasks for all systems shown. The 140-task row is the full set and contains the 100 hard tasks; the 40-task row contains the others. The 77-task row is the first priority subset of the hard tasks. The 98- and 59-task rows contain the tasks, of the full and of the hard set, for which every system has a Harbor result. In the other rows, some Fable results come from the earlier workflow. DS denotes DeepSeek V4.1 Flash.}
\label{tab:primary}
\small
\setlength{\tabcolsep}{5pt}
\begin{tabular}{@{}rrrrrrrrr@{}}
\toprule
& Opus & \multicolumn{2}{c}{Astra} & Fable & Gemini & \multicolumn{2}{c}{DS Flash} & GPT-6\\
Tasks & 5.6 & 6.3 & 6.2 & 5.2 & Neon & 1214 & 1017 & Luna\\
\midrule
140 & 117 & 113 & 103 & 101 & 78 & 43 & 24 & 19 \\
100 & 78 & 73 & 67 & 65 & 43 & 17 & 9 & 5 \\
40 & 39 & 40 & 36 & 36 & 35 & 26 & 15 & 14 \\
77 & 56 & 50 & 45 & 43 & 24 & 9 & 3 & 1 \\
98 & 90 & 90 & 77 & 80 & 67 & 40 & 21 & 18 \\
59 & 52 & 51 & 42 & 45 & 33 & 15 & 7 & 4 \\
\bottomrule
\end{tabular}
\end{table}

\paragraph{Uncertainty from task selection.}
The paired task bootstrap resamples the differences with replacement. On all 140 tasks, Opus 5.6 has 14 wins, 10 losses and 116 ties against Astra 6.3 (95\% interval $[-4,9]$ points) and 26, 10 and 104 against Fable ($[4,19]$); Astra 6.3 has 19, 9 and 112 against Astra 6.2 ($[0,14]$) and 23, 11 and 106 against Fable ($[1,16]$). On the 98 tasks where all results come from Harbor, Opus 5.6 and Astra 6.3 both pass 90, and the interval for Opus 5.6 against Fable is $[2,18]$.

On the 100 hard tasks, for Opus 5.6 relative to Astra 6.3 there are 14 wins, 9 losses and 77 ties. For Astra 6.3 relative to 6.2 there are 15, 9 and 76, and for Opus 5.6 relative to Fable 22, 9 and 69. For the hard tasks we compute the 2.5th and 97.5th percentiles exactly by summing multinomial probabilities; for the full set we use 20{,}000 resamples. For Astra 6.3 relative to Fable the interval is $[-3,19]$ percentage points on the 100 tasks, $[-3.4,23.7]$ on the 59 shared Harbor tasks and $[21.4,78.6]$ on the fourteen generators. On the 59 tasks the interval for Opus 5.6 relative to Fable is $[0,23.7]$. These intervals describe sensitivity to the mix of tasks under independent resampling. Related tasks can share designs.

\subsection{Earlier diagnostic records}
We selected completed first-round Codex records at high effort with web search disabled. We excluded known version mismatches, unresolved nonzero exits and incomplete grades. For the digital phase-locked loop tasks the grader writes the binary verdict in the reward field. Elsewhere we used the strict flag. We retained 93 Astra 6.3, 58 Astra 6.2 and 95 Luna trial records. Each recorded a valid verifier reward and a separate verifier environment. All systems with a result on a given task recorded the same Harbor task checksum. This additional check includes tasks without a version field. It does not verify external image contents or the identity of a remote model.

We retain the original measurements for diagnostic figures in Appendix~\ref{app:luna}. The December 24 matched comparisons use the later records.

\paragraph{Provenance.}
All 87 of 96 hard packages available at the inspected version had instructions, solution and test entry points and validation notes. Those files alone cannot confirm execution on the deployed image.

\section{Robustness of the generator comparisons}
\label{app:selection}
\subsection{Generator cohorts}
\paragraph{Physical comparison.}
We study the fourteen generator tasks for which all eight systems have Harbor results with per-input measurements of function, setup, hold and area. For each task we matched configuration identifiers and check names, verified check totals and reconstructed each verdict. The archived input files had identical SHA-256 digests within each task across all eighteen versions used for the Astra and Fable submissions. The other submissions in Table~\ref{tab:stages} were graded with versions from this set, and their configuration identifiers match.

Two FIFO graders (GF180 and SKY130) revised reset checks. Omitting these tasks leaves ten, ten, nine and four passes for Opus 5.6, Astra 6.3, Astra 6.2 and Fable. The ICS55 filter also differs in launch version due to a change in timeout handling, and Opus 5.6 ran a later launch version of the IHP FIFO. Requiring both launch and grading versions to match for these four systems leaves nine, eight, seven and four passes on ten generators.

\paragraph{Historical calibration.}
We paired nonvoid Claude Code submissions at medium effort with common per-configuration checks, clean audits and no session errors, using the latest shared verifier version. The ten pairs span December 5--10. A later revision changed the SKY130 filter's handling of output buffers. Omitting that task leaves 124 functional passes for both systems, with 85 complete circuits for Opus 5.5 and 98 for Fable.

\paragraph{Earlier standard workflow.}
Of 31 manifest generators, Astra 6.3 had 26 current decisions in the December 14 records. Ten lacked comparable measurements. On the remaining sixteen, Astra 6.3 and Luna shared task checksums and input identifiers. Five also had Astra 6.2 results. All three passed function on 77 inputs, with 76, 74 and zero complete circuits for Astra 6.3, Astra 6.2 and Luna.

\subsection{Sensitivity of the earlier results}
Removing pairs with agent warnings leaves twelve of the sixteen generators. Astra 6.3 passes ten under full verification and Luna passes none. In a separate check, dropping the two revised Luna records (GF180 FIFO and ICS55 filter) leaves 164 inputs on which both systems passed function. Astra passed all requirements on 160 and Luna on 15.

Averaging first within each of seven circuit types gives full-suite rates of 78.6\% for Astra 6.3 and zero for Luna. The ten historical Opus 5.5 and Fable pairs span six types. Under the same weighting Opus 5.5 again passes none and Fable rises from 20\% to 33.3\% because both successes occur in types represented by a single task.

\subsection{Configuration counts and violation margins}
\begin{table}[ht]
\centering
\caption{\textbf{Expected program acceptance by sample size.} Each column averages fourteen task probabilities. All sampled inputs must meet the full specification. We compute differences before rounding.}
\label{tab:sample}
\small
\setlength{\tabcolsep}{4pt}
\begin{tabular}{@{}lrrrr@{}}
\toprule
System & One & Four & Seven & All\\
\midrule
Opus 5.6 & 98.4\% & 93.6\% & 88.9\% & 78.6\% \\
Astra 6.3 & 97.9\% & 92.2\% & 87.2\% & 78.6\% \\
Astra 6.2 & 98.2\% & 93.1\% & 88.5\% & 78.6\% \\
Fable 5.2 & 85.3\% & 61.1\% & 47.7\% & 28.6\% \\
Gemini Neon & 72.8\% & 38.9\% & 23.6\% & 14.3\% \\
DeepSeek 1214 & 28.9\% & 10.7\% & 8.2\% & 7.1\% \\
DeepSeek 1017 & 2.3\% & 0.0\% & 0.0\% & 0.0\% \\
GPT-6 Luna & 8.7\% & 1.8\% & 0.3\% & 0.0\% \\
\bottomrule
\end{tabular}
\end{table}
\begin{table}[ht]
\centering
\caption{\textbf{Matched implementation records behind Figure~\ref{fig:matched}.} Each row has $N$ configurations. Pass counts those satisfying the full specification. Max gives the largest percentage violation of any setup or area constraint in that generator. A dash means all configurations met both limits. Trial identifiers link the saved runs to Appendix~\ref{app:forward}. We report margins for Opus 5.6, Astra 6.3 and Fable.}
\label{tab:pairs}
\small
\setlength{\tabcolsep}{5pt}
\begin{tabular}{@{}lrrrrrrrrrrrr@{}}
\toprule
&&\multicolumn{3}{c}{Opus 5.6}&\multicolumn{3}{c}{Astra 6.3}&\multicolumn{2}{c}{Astra 6.2}&\multicolumn{3}{c}{Fable 5.2}\\
\cmidrule(lr){3-5}\cmidrule(lr){6-8}\cmidrule(lr){9-10}\cmidrule(l){11-13}
Task & $N$ & Trial & Pass & Max (\%) & Trial & Pass & Max (\%) & Trial & Pass & Trial & Pass & Max (\%)\\
\midrule
GF180 FIFO & 12 & 2627 & 12 & --- & 199 & 11 & 1.07 & 1214 & 12 & 1041 & 11 & 14.77 \\
GF180 CORDIC & 15 & 2630 & 15 & --- & 605 & 15 & --- & 1277 & 15 & 1288 & 11 & 40.87 \\
GF180 FIR & 17 & 2632 & 17 & --- & 607 & 17 & --- & 369 & 16 & 1313 & 16 & 0.55 \\
GF180 MAC & 16 & 2634 & 16 & --- & 183 & 16 & --- & 859 & 16 & 1045 & 13 & 9.06 \\
ICS55 FIR & 13 & 2642 & 12 & 6.49 & 271 & 13 & --- & 871 & 13 & 1350 & 12 & 0.45 \\
IHP FIFO & 12 & 2646 & 12 & --- & 276 & 12 & --- & 1222 & 12 & 1047 & 5 & 24.92 \\
IHP DIVIDER & 14 & 2649 & 14 & --- & 198 & 12 & 10.37 & 1308 & 13 & 1285 & 11 & 10.58 \\
IHP FFT & 9 & 2714 & 9 & --- & 278 & 9 & --- & 1226 & 9 & 1051 & 9 & --- \\
IHP MAC & 16 & 2652 & 15 & 14.39 & 184 & 15 & 0.44 & 393 & 14 & 1053 & 9 & 13.95 \\
SKY130 FIFO & 12 & 2670 & 11 & 3.04 & 185 & 12 & --- & 408 & 12 & 1283 & 11 & 18.51 \\
SKY130 CORDIC & 15 & 2672 & 15 & --- & 293 & 15 & --- & 410 & 15 & 1286 & 15 & --- \\
SKY130 DIVIDER & 14 & 2673 & 14 & --- & 186 & 14 & --- & 414 & 14 & 1281 & 13 & 10.30 \\
SKY130 FFT & 9 & 2674 & 9 & --- & 297 & 9 & --- & 415 & 9 & 1282 & 9 & --- \\
SKY130 NoC & 7 & 2679 & 7 & --- & 647 & 7 & --- & 421 & 7 & 1067 & 7 & --- \\
\bottomrule
\end{tabular}
\end{table}

\paragraph{Circuit type and termination.}
Across the fourteen tasks, averaging first within each circuit type and then equally across the seven types gives 81.0\%, 81.0\%, 78.6\% and 35.7\% for Opus 5.6, Astra 6.3, Astra 6.2 and Fable. Five SKY130 submissions from Astra 6.2 produced valid results despite a nonzero agent exit. Removing these tasks for all systems leaves seven, six, six and one complete generators on nine tasks. This also removes an entire process.

\paragraph{Constraint margins.}
We use reported slack and period in ns and area in $\mu\mathrm{m}^2$, requiring both clock domains of a FIFO to meet timing. The maximum violation in Table~\ref{tab:pairs} is the smallest common tolerance that would accept the recorded layout at reported precision. Zero tolerance reproduces every original decision for these three systems. We chose the tolerance grid after inspecting the results.

\paragraph{Prespecified comparisons.}
The fourteen-task study is descriptive. Only Appendix~\ref{app:forward} fixed test order and budget before observing new submissions. The studies share twelve tasks. The physical comparison adds the GF180 and ICS55 filters.
\section{Results for individual generators}
\label{app:details}
Each row represents one generator task at the listed grading version. $N$ is the number of hidden configurations. F counts those passing function, FT those passing function and both timing checks, and All those passing the complete set of required checks. The whole generator passes a criterion when its count equals $N$. IHP denotes SG13G2. FIFO refers to an asynchronous first-in, first-out queue, FIR to a finite impulse response filter, FFT to a fast Fourier transform, MAC to multiply--accumulate, and NoC to a network-on-chip router.

\begin{table}[h]
\centering
\caption{\textbf{Historical Claude Code calibration.} Each pair comes from the same grading version. The selection procedure intentionally emphasizes challenging tasks.}
\label{tab:historical}
\small
\setlength{\tabcolsep}{10pt}
\begin{tabular}{@{}llrrrrrrr@{}}
\toprule
& & &\multicolumn{3}{c}{Opus 5.5}&\multicolumn{3}{c}{Fable 5.2}\\
\cmidrule(lr){4-6}\cmidrule(l){7-9}
Task & Version & $N$ & F & FT & All & F & FT & All\\
\midrule
GF180 FIFO & 1.0.1 & 12 & 12 & 11 & 10 & 12 & 9 & 8 \\
GF180 MAC & 1.1.0 & 16 & 16 & 8 & 5 & 16 & 14 & 6 \\
IHP DIVIDER & 1.0.0 & 14 & 14 & 12 & 11 & 14 & 12 & 12 \\
IHP MAC & 1.0.0 & 16 & 16 & 12 & 12 & 16 & 11 & 10 \\
SKY130 FIFO & 1.0.2 & 12 & 12 & 12 & 11 & 12 & 12 & 11 \\
SKY130 CORDIC & 1.1.0 & 15 & 15 & 8 & 8 & 15 & 15 & 15 \\
SKY130 DIVIDER & 1.0.1 & 14 & 14 & 12 & 12 & 14 & 13 & 13 \\
SKY130 FFT & 1.1.1 & 9 & 9 & 8 & 8 & 9 & 9 & 9 \\
SKY130 FIR & 1.1.1 & 17 & 17 & 14 & 13 & 17 & 12 & 11 \\
SKY130 MAC & 1.1.3 & 16 & 16 & 14 & 8 & 16 & 16 & 14 \\
\midrule
Total & & 141 & 141 & 111 & 98 & 141 & 123 & 109\\
\bottomrule
\end{tabular}
\end{table}

\begin{table}[h]
\centering
\caption{\textbf{Standard Harbor, December 14.} These sixteen pairs are matched within the standard evaluation. Similar task names in Table~\ref{tab:historical} can refer to different versions.}
\label{tab:standard}
\small
\setlength{\tabcolsep}{10pt}
\begin{tabular}{@{}llrrrrrrr@{}}
\toprule
& & &\multicolumn{3}{c}{Astra 6.3}&\multicolumn{3}{c}{GPT-6 Luna}\\
\cmidrule(lr){4-6}\cmidrule(l){7-9}
Task & Version & $N$ & F & FT & All & F & FT & All\\
\midrule
GF180 FIFO & 1.0.2 & 12 & 12 & 12 & 11 & 11 & 0 & 0 \\
GF180 CORDIC & 1.0.0 & 15 & 15 & 15 & 15 & 15 & 0 & 0 \\
GF180 FIR & 1.0.3 & 17 & 17 & 17 & 17 & 17 & 0 & 0 \\
GF180 MAC & 1.1.2 & 16 & 16 & 16 & 16 & 16 & 0 & 0 \\
ICS55 FIR & 1.0.0 & 13 & 13 & 13 & 13 & 13 & 0 & 0 \\
IHP FIFO & 1.0.1 & 12 & 12 & 12 & 12 & 5 & 3 & 3 \\
IHP DIVIDER & 1.0.1 & 14 & 14 & 14 & 12 & 14 & 0 & 0 \\
IHP FFT & 1.0.1 & 9 & 9 & 9 & 9 & 0 & 0 & 0 \\
IHP MAC & 1.0.2 & 16 & 16 & 15 & 15 & 16 & 0 & 0 \\
SKY130 FIFO & 1.0.4 & 12 & 12 & 12 & 12 & 12 & 10 & 9 \\
SKY130 CORDIC & 1.1.2 & 15 & 15 & 15 & 15 & 15 & 0 & 0 \\
SKY130 DIVIDER & 1.0.2 & 14 & 14 & 14 & 14 & 14 & 3 & 3 \\
SKY130 FFT & 1.1.2 & 9 & 9 & 9 & 9 & 0 & 0 & 0 \\
SKY130 FIR & 1.1.4 & 17 & 17 & 17 & 16 & 17 & 0 & 0 \\
SKY130 MAC & 1.1.5 & 16 & 16 & 16 & 16 & 16 & 0 & 0 \\
SKY130 NOC & 1.1.3 & 7 & 7 & 7 & 7 & 7 & 0 & 0 \\
\midrule
Total & & 214 & 214 & 213 & 209 & 188 & 16 & 15\\
\bottomrule
\end{tabular}
\end{table}

\iftrue
\paragraph{Reading the counts.}
Testing four of sixteen cases misses the single failure of the Astra 6.3
generator in Figure~\ref{fig:example} with probability
$\binom{15}{4}/\binom{16}{4}=0.75$. Luna's SKY130 FIFO passes nine
cases. Its strict verdict alone conceals those successes.

\fi
\clearpage
\subsection{A lower baseline for physical implementation}
\label{app:luna}
Luna passed five of the 100 hard tasks in Table~\ref{tab:primary}. Its earlier configuration records illustrate how frequent physical violations affect the probability of passing a reduced suite.

\begin{figure}[h]
\centering
\includegraphics[width=.85\textwidth]{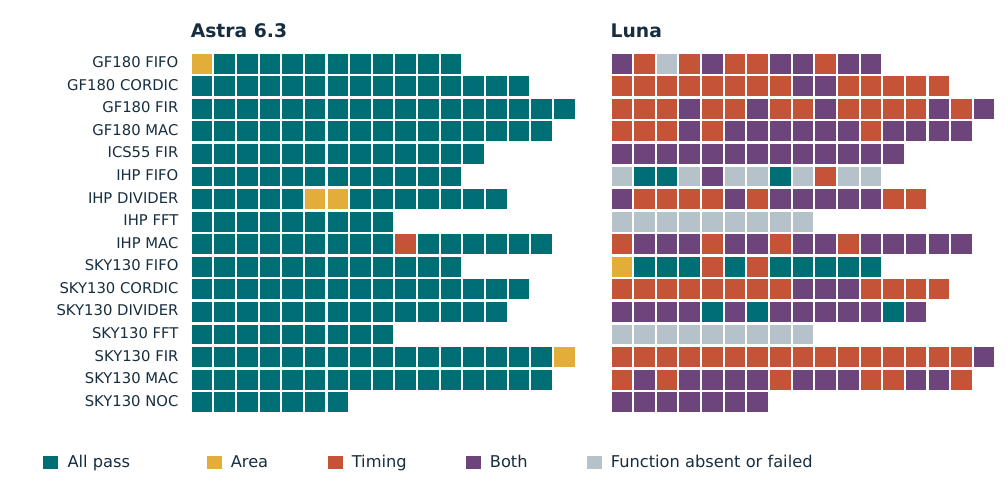}
\caption{\textbf{Where the same configurations fail on December 14.} Each row is one submitted generator per system. Corresponding positions within a row denote the same hidden input. For configurations that pass function, colors identify timing and area violations, which can overlap. Other violations can coexist. Gray includes cases where no functional result was available. Input order is local to each task.}
\label{fig:diagnosis}
\end{figure}

\begin{figure}[h]
\centering
\includegraphics[width=.85\textwidth]{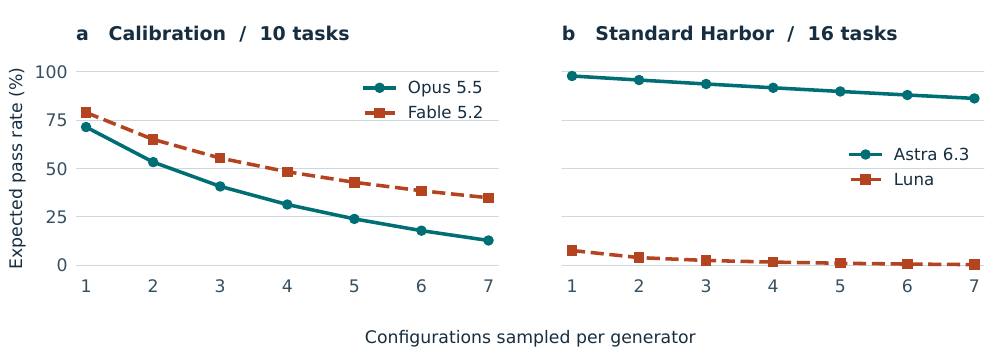}
\caption{\textbf{How often would a smaller suite accept the same program?} December 14 acceptance probabilities averaged equally over tasks. Each panel holds submissions fixed. Seven is the largest common sample size across all suites. The lower Luna curve reflects widespread failures even at small sample sizes.}
\label{fig:sensitivity}
\end{figure}

\paragraph{Conditioning on functional success.}
Both systems passed function on 188 of 214 configurations. Full verification accepted 183 of those implementations for Astra and 15 for Luna. Of the 173 rejected Luna implementations, 83 missed timing alone, 89 missed both timing and area, and one missed area alone among these two criteria. For 161 of 188 the setup deficit exceeded a tenth of the period. These widespread violations help explain why Luna's curve in Figure~\ref{fig:sensitivity} is low even for small samples.

\paragraph{Sensitivity to the number of inputs.}
Among four failing Astra programs, seven uniform inputs missed every violation with mean probability 45.0\%. Across sixteen failing Luna programs that probability was 0.3\%. These are exact finite-suite calculations using Equation~\ref{eq:sample}. The ten earlier Claude pairs were selected through escalation, often after Opus 5.5 failed. We keep those pairs separate from the December 24 matched results.
\clearpage
\section{Case studies beyond generators}
\label{app:more}
\subsection{Downstream use of the GF180 flow}
Table~\ref{tab:downstream} examines Opus 5.6, the two Astra versions and Gemini Neon. Each has Harbor results with per-design checks on both tasks. We chose the GF180 tasks as a case study because both expose a GCD example and accept a LibreLane configuration. The base port uses the supplied libraries, while the library task also requires new cells. The designs, constraints and sets of checks differ between the two tasks. They do not form a controlled comparison of the cost of adding a library.

We matched the archived grade records to the same task, model, trial, launch version, grading version, check count and verdict used in the main comparison. For Astra 6.3 and 6.2, the base port uses trials 192 and 870 (version 2.0.0), and the library uses 180 and 375 (version 1.0.10). For Opus 5.6 and Gemini Neon, the port uses 2639 and 1949 and the library 2638 and 1943, graded with the same versions. We retrieved details for the Astra trials from the December 21 archive and for the others from the December 24 archive. Each passed the interface prerequisite. A design passes only when all twelve of its checks pass. Every rejected design in the four Astra records missed setup. Two also failed a timing check within the implementation flow. The Gemini port failed that check on GCD and two unseen designs, and missed setup by 0.150\,ns on a third unseen design. Its library failed setup and a capacitance limit on the display clock circuit. The Opus 5.6 library lost all twelve checks on that circuit because the equivalence proof did not finish within ten minutes and the remaining checks depend on it.

\subsection{Earlier infrastructure experiments}
The development protocol often assigned Fable a task after Opus 5.5 failed. This selection favors difficult cases in Table~\ref{tab:cases}. Checks differ across tasks and may depend on earlier checks.

\begin{table}[h]
\centering
\caption{\textbf{What the downstream user needs.} Checks credited in historical calibration. The ECOS extension reuses submitted flows on three additional designs.}
\label{tab:cases}
\small
\begin{tabular}{@{}llrr@{}}
\toprule
Deliverable & Held-out requirement & Opus 5.5 & Fable 5.2\\
\midrule
Static timing analyzer & Timing reports and runtime & 88/166 & 166/166\\
SKY130 place and route & Physical and logical checks & 66/72 & 72/72\\
ECOS ICS55 flow extension & Three additional designs & 19/24 & 24/24\\
IHP SG13CMOS5L port & Flow behavior across designs & 71/72 & 71/72\\
GF180 cell library & Consistent cell views and implementation & 359/361 & 358/361\\
\bottomrule
\end{tabular}
\end{table}

The Opus 5.5 ECOS flow completed all three additional designs but retained design-rule violations and two layout-versus-schematic failures. The Fable flow passed all checks on those designs. The extension reuses the submitted configurations without further agent calls. In other calibration tasks, Opus 5.5 passed the base GF180 port and Fable passed the IHP SG13G2 library task.

\subsection{Controls for physical verification}
\paragraph{Complementary checks.}
The SKY130 place-and-route reference passed 72 of 72 checks across four designs. In a control, changing a NAND gate to an AND gate produced a layout consistent with the altered netlist. Layout-versus-schematic comparison therefore passed, while logical equivalence against the requested design failed. In a separate control, both Magic and KLayout detected a $0.10\,\mu$m metal stub added to a ground rail. These controls test different obligations of the submitted tool.

\paragraph{Sensitivity to equivalent inputs.}
In the GF180 filter task, renaming internal nets and reordering statements changed placement and shifted reported setup slack from $+107$ to $-88$\,ps on one input. With structural ordering in version 1.0.3, three equivalent generator variants matched the reference metrics and passed 119 of 119 checks each. The comparison holds the revised version fixed because the limits also changed between versions.
\clearpage
\section{Selecting tests for held-out submissions}
\label{app:transfer}
\subsection{Historical calibration and estimator}
\begin{table}[h]
\centering
\caption{\textbf{Historical false acceptance among partial failures (\%).} Lower is better. Each row uses one budget per task. The 17 held-out task and system pairs cover nine tasks. Estimates pool historical versions with common check identifiers.}
\label{tab:transfer}
\small
\setlength{\tabcolsep}{5pt}
\begin{tabular}{@{}lrrr@{}}
\toprule
Share $q$ & Uniform & Difficulty & Parameters\\
\midrule
25\% & 37.4 & 29.4 & 23.5 \\
50\% & 20.1 & 8.8 & 11.8 \\
75\% & 7.5 & 5.9 & 8.8 \\
\bottomrule
\end{tabular}
\end{table}
In the historical analysis, a configuration fails if any recorded mandatory check fails. We use all recorded checks within each group. Calibration used the available Opus 5.5, Fable and Sonnet records. Evaluation used records outside those labels, including repeated attempts. The nine other labels include differently named Astra runs. They need not represent nine distinct model families. Held out refers to construction of the difficulty ranking. The broader task development process could have drawn on earlier submissions by those systems.

The fixed calibration comparison contains eleven task groups, 35 task and system pairs with at least one full-suite rejection, and 61 rejected records. Of these, 21 records in 17 pairs across nine tasks passed at least one configuration. Let $F_{tr}$ be the set of failed configurations for submission $r$ on task $t$. A reduced set $B_t$ falsely accepts a rejected submission when $F_{tr}\cap B_t=\varnothing$. The conditional false acceptance rate in Table~\ref{tab:transfer} averages this indicator over partial failures within a task and system pair, then equally over eligible pairs. For uniform selection we use its expectation. For the 35 pairs including complete failures, the corresponding rates at half the suite are 9.8\%, 4.3\% and 5.7\% for uniform, difficulty and parameter selection.

\paragraph{Ordering the inputs.}
The difficulty score counts calibration submissions failing at each input. For parameter selection we omit identifiers and random seeds. For each numeric field present throughout the suite, we take the absolute deviation from its mean divided by its population standard deviation. Constant fields contribute zero. For each string field we add one minus the within-suite frequency of its value. We sum these contributions, omitting Boolean, array and incomplete fields. A high score can indicate an unusually large \emph{or} small value. This rule does not explicitly prefer tighter clocks or model feature interactions. Both selectors sort in descending score order and break ties by ascending configuration identifier. At half the suite, uniformly resolving boundary ties instead gives 9.6\% for difficulty and 11.8\% for parameters.

\paragraph{Budget conventions.}
An exploratory analysis averaged all integer budgets within 13 percentage points of each target fraction. For the 50\% target this produced 63 pair and budget observations from 17 pairs. With 200 random draws at each budget the rates were 21.8\%, 10.3\% and 11.1\%. Substituting exact uniform probabilities gives 21.5\% for the first value. Table~\ref{tab:transfer} instead uses one integer budget per pair to avoid giving larger suites more weight. Rounding down at the half-suite budget gives 20.8\%, 8.8\% and 11.8\%.

\paragraph{Weighting and stability.}
Averaging first over systems within each task and then across the nine tasks gives 24.4\%, 13.0\% and 14.8\% at half the suite. At one quarter the corresponding rates are 42.1\%, 27.8\% and 29.6\%. Dropping one task at a time from the pair-weighted half-suite analysis leaves a reduction relative to uniform of 8.5--15.3 percentage points for difficulty and 4.9--13.9 points for parameter selection. These ranges describe sensitivity to task inclusion. They are not confidence intervals.

\paragraph{Versions and counterexamples.}
Nine of the eleven groups combine versions after matching check and configuration identifiers. This preserves identifiers but cannot guarantee identical limits, inputs or verifier code. The two same-version partial-failure pairs were GF180 and SKY130 filters. Both selectors caught the former and missed the latter at half the suite. On these two cases the exact uniform miss rate was 47.1\% and both selectors missed 50\%. We therefore keep the pooled analysis exploratory. The parameter files in the historical analysis were those available in the local workspace. A comparison with the staged versions for the standard study found different rankings on five of fifteen locally available tasks. The sixteenth had no local parameter file.

\clearpage
\subsection{Retrospective ordering on the earlier generator cohort}
We joined the 37 retained standard submissions to the recorded task versions and checked the configuration identifiers against the staged parameter files. We verified the complete pass vector against the original trial for each submission. These records cover sixteen tasks for Astra 6.3 and Luna and five for Astra 6.2. This analysis requires no Claude calibration and cannot resolve whether a difficulty ranking transfers between versions. Eight of its nine partially failing task and system pairs also occur in the earlier comparison.

\begin{table}[h]
\centering
\caption{\textbf{First failing input under parameter ordering.} $N$ is suite size, $f$ is the number of inputs that fail, and $j$ is the first failure's position starting at one. Uniform is the exact probability of missing every violation when selecting $k=\lceil N/2\rceil$ inputs. The two IHP MAC rows use the same test ordering.}
\label{tab:firsthit}
\small
\setlength{\tabcolsep}{8pt}
\begin{tabular}{@{}llrrrrr@{}}
\toprule
Task & System & $N$ & $f$ & $j$ & $k$ & Uniform (\%)\\
\midrule
GF180 FIFO & Astra 6.3 & 12 & 1 & 5 & 6 & 50.0 \\
GF180 FIR & Astra 6.2 & 17 & 1 & 3 & 9 & 47.1 \\
IHP FIFO & Luna & 12 & 9 & 1 & 6 & 0.0 \\
IHP DIVIDER & Astra 6.3 & 14 & 2 & 4 & 7 & 23.1 \\
IHP MAC & Astra 6.2 & 16 & 2 & 5 & 8 & 23.3 \\
IHP MAC & Astra 6.3 & 16 & 1 & 1 & 8 & 50.0 \\
SKY130 FIFO & Luna & 12 & 3 & 2 & 6 & 9.1 \\
SKY130 DIVIDER & Luna & 14 & 11 & 1 & 7 & 0.0 \\
SKY130 FIR & Astra 6.3 & 17 & 1 & 2 & 9 & 47.1 \\
\bottomrule
\end{tabular}
\end{table}

\paragraph{A finite-suite reference.}
The nine partial failures cover eight distinct tasks. For two submissions, more than half of the inputs fail, so every half-suite must include a failure. At one quarter, parameter selection misses two of nine and uniform sampling misses 48.3\% in expectation. At one half, the corresponding values are zero and 27.7\%. We enumerated all half-size subsets per task, sharing each sampled subset across systems on that task. With independent uniform draws across tasks the probability of catching all nine observed failures is 3.59\%. This is a property of the fixed records and sampling design. It is not a significance test for a rule developed after observing the benchmark.

\paragraph{Using the order while preserving the strict verdict.}
Consider a serial verifier interested only in strict pass or fail. It can stop at the first failed configuration and run every remaining test on a submission that has passed so far. Under fixed outcomes, a program with $f>0$ failures among $N$ inputs requires $(N+1)/(f+1)$ tests on average in a random permutation. The $N-f$ passing inputs occupy $f+1$ exchangeable gaps around the failures. The expected length of the first gap plus one gives this expression.

The fifteen fully passing submissions require all 199 of their configurations. The thirteen submissions failing throughout need one test each. The nine partial failures require 24 tests in parameter order. This sums to 236 evaluations compared with 261.5 expected in random order and 505 for exhaustive testing. This calculation assumes independent execution of configurations with order-invariant outcomes. Wall time also depends on parallel execution, setup and the cost of individual tests. Early termination discards the diagnostics needed for partial credit and the analyses in this paper. We used the full recorded suites for all benchmark scores.

\clearpage
\section{Testing a fixed order on new submissions}
\label{app:forward}
On December 14 at 13:34 UTC, before collecting new Opus 5.5 and Fable submissions, we fixed the fourteen tasks, versions, package checksums, input and parameter digests, test orders, budgets and 28 trial identifiers. The endpoint was false acceptance among programs failing some but not all inputs. A program failing every input is caught by any nonempty subset.

The difficulty order uses the number of Astra 6.3 and Luna submissions that failed each input. The parameter order uses numeric deviations and categorical rarity (Appendix~\ref{app:transfer}). Ties use input identifiers. We take the first $k=\lceil N_t/2\rceil$ inputs and compare with the exact uniform expectation from Equation~\ref{eq:sample}.

\begin{table}[h]
\centering
\caption{\textbf{Failures missed at half the suite.} Each rejection was partial. Uniform gives the expected fraction missed. The two fixed orders give observed counts. The expanded set includes six Fable retries after provider errors.}
\label{tab:forward}
\small
\setlength{\tabcolsep}{3pt}
\begin{tabular}{@{}lrrrr@{}}
\toprule
Cohort & Runs & Uniform & Difficulty & Parameters\\
\midrule
Original IDs & 8 & 11.5\% & 1/6 & 0/6\\
With retries & 14 & 18.1\% & 2/10 & 0/10\\
\bottomrule
\end{tabular}
\end{table}

Eight planned trials yielded usable submissions with their original identifiers. We verified task versions, checksums, input identifiers and check names and reconstructed each strict verdict. Six Fable retries after provider interruptions expanded the sample to fourteen programs across twelve tasks (Table~\ref{tab:new}). In the expanded sample the parameter order caught all ten rejections in the first half of the suite (Table~\ref{tab:forward}). That half contained 25 violations in 92 evaluations. The remainder contained 17 in 87 and exposed seven rejections.

\begin{table}[h]
\centering
\caption{\textbf{Follow-up by submission.} F, FT and All count configurations passing function, function with timing and the full contract. $k$ is the half-suite budget. $j_D$ and $j_P$ give the first failure in difficulty and parameter order. Dashes denote full passes. Asterisks identify replacement trials.}
\label{tab:new}
\small
\setlength{\tabcolsep}{6pt}
\begin{tabular}{@{}llrrrrrrrr@{}}
\toprule
System & Task & Trial & $N$ & F & FT & All & $k$ & $j_D$ & $j_P$\\
\midrule
Fable 5.2 & GF180 FIFO & 1041 & 12 & 12 & 12 & 11 & 6 & 1 & 5 \\
Fable 5.2 & GF180 CORDIC & 1288$^{*}$ & 15 & 15 & 11 & 11 & 8 & 1 & 6 \\
Fable 5.2 & GF180 MAC & 1045 & 16 & 16 & 16 & 13 & 8 & 9 & 1 \\
Fable 5.2 & IHP FIFO & 1047 & 12 & 12 & 9 & 5 & 6 & 2 & 1 \\
Fable 5.2 & IHP DIVIDER & 1285$^{*}$ & 14 & 14 & 11 & 11 & 7 & 2 & 3 \\
Fable 5.2 & IHP FFT & 1051 & 9 & 9 & 9 & 9 & 5 & --- & --- \\
Fable 5.2 & IHP MAC & 1053 & 16 & 16 & 11 & 9 & 8 & 1 & 1 \\
Fable 5.2 & SKY130 FIFO & 1283$^{*}$ & 12 & 12 & 12 & 11 & 6 & 1 & 2 \\
Fable 5.2 & SKY130 CORDIC & 1286$^{*}$ & 15 & 15 & 15 & 15 & 8 & --- & --- \\
Fable 5.2 & SKY130 DIVIDER & 1281$^{*}$ & 14 & 14 & 13 & 13 & 7 & 12 & 2 \\
Fable 5.2 & SKY130 FFT & 1282$^{*}$ & 9 & 9 & 9 & 9 & 5 & --- & --- \\
Fable 5.2 & SKY130 NOC & 1067 & 7 & 7 & 7 & 7 & 4 & --- & --- \\
Opus 5.5 & GF180 MAC & 1044 & 16 & 16 & 8 & 4 & 8 & 1 & 1 \\
Opus 5.5 & IHP FIFO & 1046 & 12 & 12 & 10 & 9 & 6 & 2 & 2 \\
\bottomrule
\end{tabular}
\end{table}

\paragraph{Interpretation.}
On the GF180 multiply--accumulate task, Astra passed every input and Luna failed every input. Difficulty therefore assigned all sixteen the same score. Fable's first area violation ranked ninth, just beyond the cutoff. Parameter order put a violation first. The other missed defect in difficulty order was a single setup violation on the SKY130 divider.

\paragraph{Sensitivity.}
The ten partial failures span eight tasks. Averaging first within each task gives miss rates of 21.5\% for uniform sampling, 18.8\% for difficulty and zero for parameters. To measure how often uniform sampling would detect all ten rejections, we enumerate subsets of the specified size that expose every rejected program on each task and multiply the proportions across tasks. The probability is 9.0\%. A small sample on familiar tasks leaves substantial uncertainty about performance on new task families.
\end{document}